\documentclass[10pt]{article}
\usepackage[preprint]{tmlr}
\usepackage[T1]{fontenc}
\usepackage[utf8]{inputenc}
\usepackage{microtype}
\usepackage{graphicx}
\usepackage{booktabs,needspace,multirow,placeins}
\usepackage[hidelinks]{hyperref}
\usepackage{xurl}
\usepackage{amsmath,amssymb,url}
\usepackage{longtable,array,enumitem}
\usepackage{xcolor}
\usepackage{colortbl}
\usepackage{caption}
\usepackage{subcaption}
\makeatletter
\def\fps@figure{!tp}
\def\fps@table{!tp}
\makeatother
\usepackage{tikz}
\usetikzlibrary{arrows.meta,calc}
\definecolor{findingblue}{HTML}{176B91}
\newcommand{\rqanswer}[1]{%
  \par\nobreak\noindent
  \hbox{%
    \textcolor{findingblue}{\vrule width 2pt}\hspace{10pt}%
    \parbox{\dimexpr.92\linewidth-12pt\relax}{%
      \normalfont\fontsize{10.5}{13}\selectfont\raggedright
      \strut #1\strut}}%
  \par\nobreak
}
\usepackage[capitalize,noabbrev]{cleveref}
\newcommand{\cmix}{\textnormal{\textsc{CausalMix}}}
\newcommand{\Dobs}{\mathcal D_{\mathrm{obs}}}
\newcommand{\Dint}{\mathcal D_{\mathrm{int}}}

\newcommand{\ProjectURL}{https://chenyuen0103.github.io/causalmix/}
\newcommand{\CodeURL}{https://github.com/chenyuen0103/causalmix-benchmark}
\newcommand{\DataURL}{https://huggingface.co/datasets/chenyuen0103/causalmixv1}
\title{\centering CAUSALMIX: Benchmarking Hybrid\\
  Causal Discovery with Language Models}
\author{\centering
  {\large\bfseries Yuen Chen \qquad Hari Sundaram \qquad Han Zhao}\\[4pt]
  {\normalfont\normalsize Siebel School of Computing and Data Science\\
  University of Illinois Urbana-Champaign}\\[2pt]
  {\normalfont\small\texttt{\{yuenc2, hs1, hanzhao\}@illinois.edu}}\\[6pt]
  {\normalfont\small\sffamily
    \href{\ProjectURL}{\raisebox{-.22em}{\includegraphics[height=1.12em]{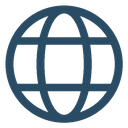}}\enspace Project Page}%
    \qquad
    \href{\CodeURL}{\raisebox{-.22em}{\includegraphics[height=1.12em]{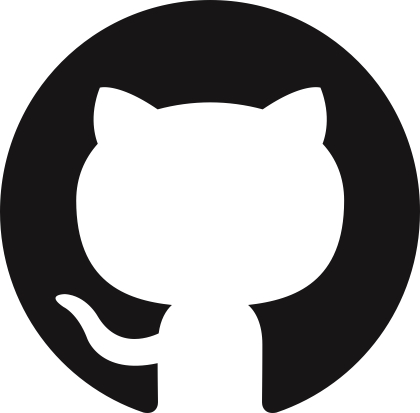}}\enspace Code}%
    \qquad
    \href{\DataURL}{\raisebox{-.22em}{\includegraphics[height=1.12em]{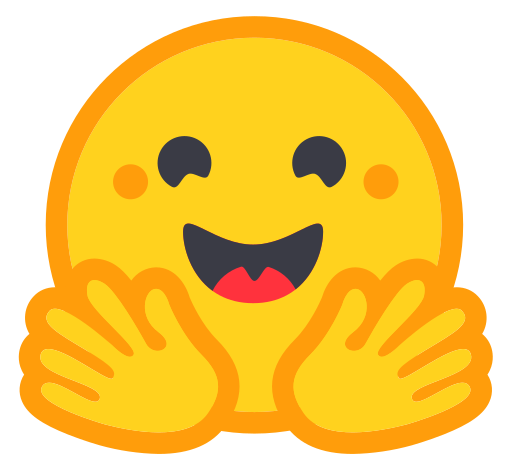}}\enspace Dataset}}}
\date{}
\renewcommand{\headrulewidth}{0pt}
\hypersetup{
  pdftitle={CAUSALMIX: Benchmarking Hybrid Causal Discovery with Language Models},
  pdfauthor={Yuen Chen, Hari Sundaram, Han Zhao},
  pdfsubject={Research preprint},
  pdfkeywords={causal discovery, foundation models, large language models}
}

\begin{document}
\maketitle
\begin{abstract}
Classical causal discovery methods infer structure from numerical data.
Large language models (LLMs) can also draw on prior knowledge about
variables and causal mechanisms. Does combining these sources improve
graph recovery? When variable names and samples suggest the same graph, a
correct prediction alone cannot reveal which source the model used. We
formalize \emph{hybrid causal discovery} as graph recovery from semantic
information, numerical evidence, or both. To measure the contribution of
each source, we introduce \cmix{}, a simulation and evaluation suite that
lets us vary one source while holding the other fixed.

We benchmark seven LLMs on 31 causal graphs. Adding samples to metadata
raises GPT-6-Astra's mean directed-edge $F_1$ from 53.32\% to 62.63\%,
above the 59.48\% achieved by GIES, the strongest data-only method
evaluated on every graph. On the 21 graphs where both methods use the same
full sample budget, GPT-6-Astra trails GIES with metadata alone (59.18\%
versus 69.61\%) but outperforms it with samples (74.65\%). GPT-6-Astra
leads on small graphs and rivals classical methods on mid-sized graphs.
Its accuracy drops sharply on large graphs, where only one of 11
full-budget prompts fits its context window.

To understand how GPT-6-Astra uses numerical evidence, we examine its
predictions when labels are hidden or misleading. With anonymous labels,
interventional samples help GPT-6-Astra distinguish cause from effect.
When we change causal relationships but keep variable names fixed,
GPT-6-Astra rejects most obsolete edges yet recovers only 52.13\% of new
edges. These findings motivate four open problems in building models that
can reason over large datasets and recognize when numerical evidence
warrants revising prior knowledge.
\end{abstract}

\begin{figure}[!t]
\centering
\includegraphics[width=\linewidth]{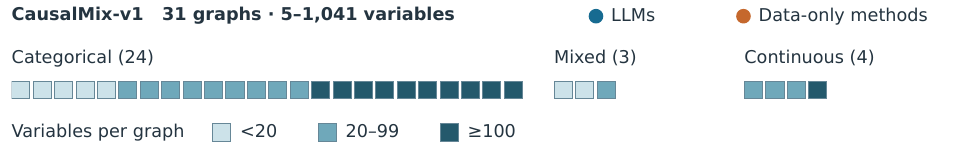}\par
\smallskip
\includegraphics[width=\linewidth]{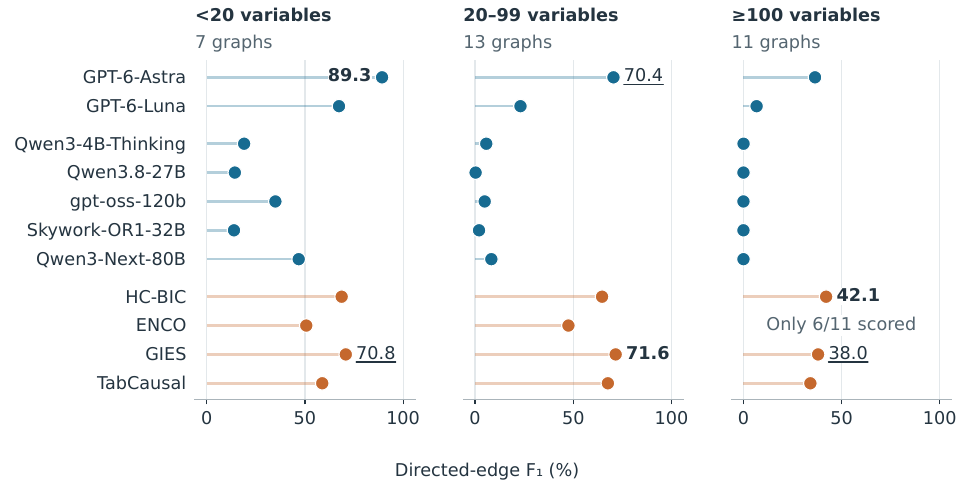}
\caption{\textbf{GPT-6-Astra leads on small graphs, rivals classical
methods on mid-sized graphs, and struggles on large graphs.}
Each dot shows mean directed-edge $F_1$ across a size group.
Bold and underlined values mark the highest and second-highest means.
Data-only methods use 500 observations and 32 interventional samples
per target. LLM budgets depend on their context windows (\Cref{tab:inventory}).
Invalid LLM responses and diverged ENCO runs score zero.
ENCO diverged on three mid-sized graphs and one large graph.
We omit ENCO's large-graph mean because only six of 11 graphs
fit the compute budget.}
\label{fig:recovery-by-size}
\end{figure}

\section{Introduction}
\label{sec:introduction}

Can large language models (LLMs) combine domain knowledge
with numerical evidence to outperform classical causal discovery
methods? Scientists use causal graphs to decide which experiments
to run next. Knowledge acquired during pretraining could help LLMs
identify plausible relationships from limited data. Yet the same
knowledge may cause them to overlook unexpected relationships
that the data support.

Existing methods use LLMs to predict graphs from variable
meanings~\citep{long_build_causal_graphs_2022,kiciman_causal_2024},
guide statistical search~\citep{Banetal2023,takayama_integrating_2025},
or analyze numerical samples directly or with
tools~\citep{susanti2025llmsleverageobservationaldata,peng_causcientist_2026}.
Evaluating the contribution of each source of evidence is difficult when
domain knowledge and data agree. For example, an LLM may predict that
bronchitis causes shortness of breath from the variable names alone.
Prior studies have varied sample availability and variable
names~\citep{cai_knowledge_2023,Dongetal2025,zhou_causalbnbench_2026}
and reversed familiar causal directions while keeping variable
names fixed~\citep{cai_knowledge_2023}. What remains unclear is
whether LLMs can detect local changes within a larger causal
graph. A model that reproduces the
original graph may achieve high overall accuracy while missing
every changed relationship.

We formalize \emph{hybrid causal discovery} (Hybrid-CD) as
the recovery of a causal graph from semantic information, numerical
evidence, or both (\Cref{sec:problem}). We introduce \cmix{}, a simulation
and evaluation suite that lets researchers vary each source independently.
For example, researchers can add observational and interventional samples
to a prompt while holding its metadata fixed, or anonymize variable names
and state labels while preserving the samples. To test how models respond to conflicting
evidence, we edit a small subset of edges, keep variable names fixed,
and generate fresh observational and interventional samples from both
graphs. We score newly introduced and removed edges separately.

We use \cmix{} to investigate six research questions. Our evaluation
spans seven LLMs and 31 reference causal graphs (\Cref{fig:recovery-by-size}).
We first compare direct prompting with data-only methods (RQ1).
We then isolate the contributions of sample rows (RQ2) and semantic information
from labels (RQ3). We ask whether LLMs follow numerical
evidence when it conflicts with familiar relationships (RQ4) and whether they can improve graphs
estimated by classical methods (RQ5). Finally, we test whether compact
table encodings preserve recovery under context limits (RQ6).

Across 31 graphs, adding samples to metadata raises GPT-6-Astra's
mean directed-edge $F_1$ from 53.32\% to 62.63\%, above the 59.48\%
achieved by greedy interventional equivalence search
(GIES)~\citep{hauser2012gies}, the strongest data-only method with
complete coverage (\Cref{tab:rq1-recovery}).
GPT-6-Astra leads on small graphs and rivals classical methods
on mid-sized graphs. Its accuracy drops sharply on large graphs, where
ten of the 11 full datasets exceed its context window (\Cref{fig:recovery-by-size}).

Controlled experiments on five graph structures reveal how
GPT-6-Astra benefits from both sources of evidence. With anonymous
labels, adding interventions to observations raises its orientation
accuracy on true connections identified in both conditions from
49.13\% to 73.93\%. In a separate comparison on the reference graphs,
restoring the original labels improves graph recovery. Yet
when relationships change under familiar names, GPT-6-Astra recovers
only 52.13\% of new edges and GPT-6-Luna just 2.48\%.

\paragraph{Contributions.}
\begin{itemize}
\item \textbf{A simulation and evaluation suite for hybrid causal discovery.}
We introduce \cmix{}-v1, comprising 31 reference causal graphs.
By independently varying semantic information, numerical evidence,
and causal structure, \cmix{} enables researchers to distinguish
recovery of familiar relationships from discovery of new ones
(\Cref{sec:design}).

\item \textbf{Empirical findings on the capabilities and limitations of LLMs.}
Across six research questions, we show that a frontier LLM can
rival classical causal discovery methods and exploit interventions
to infer causal direction. We also demonstrate that high
whole-graph accuracy can conceal failures to discover new
relationships, motivating evaluation of individual causal changes
alongside aggregate recovery (\Cref{sec:results}).

\item \interlinepenalty=10000 \textbf{A research agenda for reliable hybrid causal discovery.}
Our findings highlight two challenges: reasoning over large
datasets and recognizing when numerical evidence warrants
revising prior knowledge. We formulate four open problems
and show how \cmix{} enables researchers to measure progress
on each (\Cref{sec:discussion}).
\end{itemize}

\section{Related Work}
\label{sec:related-work}

Research on hybrid causal discovery spans benchmarks that evaluate
how models use different sources of evidence and methods that combine
semantic knowledge with numerical data. We review related benchmarks
(\Cref{tab:benchmark-controls}), LLM-based approaches, and data-only
discovery methods. Appendix~\ref{app:extended_related_work} discusses
additional benchmarks, methods, and tabular representations.

\paragraph{Related benchmarks.}
Benchmarks differ in whether they vary the evidence available
to a model or the causal relationships it must recover.
CausalGraphBench tests prediction from variable meanings
\citep{babakov_causalgraphbench_2025}. Single-cell CausalBench evaluates
network inference from observational and perturbation samples
\citep{chevalley_large-scale_2025}. CausalBN-Bench brings names and
observational data together while keeping the generating graph fixed
\citep{zhou_causalbnbench_2026}.

CausalArena examines how overlap between pretraining environments
and test causal models affects discovery~\citep{li-causalarena-2026}.
Changing the generating mechanism can also put numerical evidence
in conflict with familiar names. \citet{cai_knowledge_2023} reversed
causal directions while keeping variable names fixed. \cmix{} extends
this idea to local edits in larger graphs. We simulate observational
and interventional data before and after each edit, then score recovery
of added edges and rejection of removed edges separately.

\begin{table}[!tp]
\centering
\caption{\textbf{Among the evaluations compared, only \cmix{} tests
both table encodings and graph edits under fixed labels.}
Graph recovery covers edges across a network. Inputs include variable
names, state labels or descriptions (semantic), observations (Obs.),
and interventional samples (Int.). The last two columns indicate whether
a study re-encodes identical samples or draws fresh observational and
interventional samples from paired original and edited graphs with the
same labels. A dash marks an absent or unreported feature.}
\label{tab:benchmark-controls}
\small
\setlength{\tabcolsep}{3pt}
\begin{tabular*}{\linewidth}{@{}l@{\extracolsep{\fill}}cccccc@{}}
\toprule
 & Task & \multicolumn{3}{c}{Inputs supplied}
 & \multicolumn{2}{c}{Controlled comparisons} \\
\cmidrule(lr){2-2}\cmidrule(lr){3-5}\cmidrule(l){6-7}
Benchmark or study & \shortstack{Graph\\recovery} & \shortstack{Semantic\\input}
& Obs. & Int. & \shortstack{Re-encode\\same samples} & \shortstack{Edit graph,\\keep labels} \\
\midrule
CLadder~\citep{jin_cladder_2023} & -- & $\checkmark$ & -- & -- & -- & -- \\
T\"ubingen pairs~\citep{mooij_distinguishing_2016} & -- & -- & $\checkmark$ & -- & -- & -- \\
CausalGraphBench~\citep{babakov_causalgraphbench_2025} & $\checkmark$ & $\checkmark$ & -- & -- & -- & -- \\
Single-cell CausalBench~\citep{chevalley_large-scale_2025} & $\checkmark$ & -- & $\checkmark$ & $\checkmark$ & -- & -- \\
CausalBN-Bench~\citep{zhou_causalbnbench_2026} & $\checkmark$ & $\checkmark$ & $\checkmark$ & -- & -- & -- \\
\citet{cai_knowledge_2023} & $\checkmark$ & $\checkmark$ & $\checkmark$ & -- & -- & -- \\
CARE~\citep{Dongetal2025} & $\checkmark$ & $\checkmark$ & $\checkmark$ & -- & -- & -- \\
CausalArena~\citep{li-causalarena-2026} & $\checkmark$ & -- & $\checkmark$ & $\checkmark$ & -- & -- \\
\midrule
\textbf{\cmix{}} & $\checkmark$ & $\checkmark$ & $\checkmark$ & $\checkmark$ & $\checkmark$ & $\checkmark$ \\
\bottomrule
\end{tabular*}
\end{table}

\paragraph{LLM-based causal discovery.}
In semantic graph prediction, an LLM uses variable meanings to
propose edges or a causal ordering
\citep{long_build_causal_graphs_2022,kiciman_causal_2024,Vashishthaetal2023,jiralerspong_efficient_2024}.
LLMs can also supply priors or edge constraints to guide
statistical search~\citep{Banetal2023,takayama_integrating_2025}.
To incorporate numerical evidence, LLMs can read observations directly
\citep{susanti2025llmsleverageobservationaldata}, use tools to evaluate
candidate graphs \citep{abdulaal_causal_2023,peng_causcientist_2026}, or
revise a graph fitted to the data \citep{Khatibietal2024}. CARE evaluated four graphs with original,
omitted, or permuted variable names. In a preliminary study on Asia,
the authors found no clear improvement when LLMs revised PC or GES
estimates~\citep{Dongetal2025}. In RQ5, we extend this comparison
to 31 graphs for two proprietary LLMs and eight shared graphs for
seven LLMs. We compare each revised graph with both the initial
HC-BIC estimate and the model's direct prediction.

\paragraph{Data-only causal discovery.}
Classical methods infer structure through conditional-independence
tests~\citep{spirtes_causation_2000} or score-based
search~\citep{chickering_optimal_2002,hauser2012gies}. ENCO is a neural
method that estimates edge existence and orientation separately for each
dataset from observational and interventional samples~\citep{lippe_efficient_2022}. Amortized discovery
models, including TabCausal, are trained across datasets to infer graphs
from new samples~\citep{wu_sea_2025,li_tabcausal_2026,thompson_arrow_2026,qiao_cdfm_2026}.
These methods provide complementary baselines for assessing whether
LLMs with access to semantic information can outperform methods
that rely on numerical data alone.

\section{Problem Formulation}
\label{sec:problem_setting}
\label{sec:problem}

We formalize \emph{hybrid causal discovery} (Hybrid-CD) as the
problem of recovering a causal graph from semantic information, numerical
evidence, or both.

\paragraph{Setup.}
Let $G=(V,E)$ be the directed acyclic graph (DAG) to recover,
where $V=\{1,\ldots,d\}$ and node $i$ represents variable $X_i$.
The graph $G$ and each variable's sampling mechanism define the
causal data-generating model. We call each evaluation graph a
\emph{reference causal graph}. \Cref{tab:notation} summarizes our notation.

The semantic information $S=\{s_i\}_{i=1}^d$ comprises variable
names, state labels, or descriptions supplied to the method. A model may also bring
\emph{semantic priors} acquired during pretraining. Numerical evidence
consists of observational samples $\Dobs$ and interventional samples
$\Dint=\{\Dint^{(j)}\}_{j\in\mathcal I}$ for known targets
$\mathcal I\subseteq V$. Each $\Dint^{(j)}$ records all variables after
a perfect stochastic intervention replaces the mechanism of $X_j$ with
an independent draw from a specified distribution~\citep{eberhardt2007interventions}.
Technical metadata, such as variable types, value encodings, and
intervention targets, specify how to interpret the evidence.
We omit these details from the notation for simplicity.

Given the available evidence, a causal-discovery method $\mathcal A$
returns an estimated graph
\begin{equation}
\widehat G=\mathcal A(S,\Dobs,\Dint).
\label{eq:hybrid-cd}
\end{equation}

\paragraph{Method classes.}
We distinguish three classes of causal discovery methods by which
sources of evidence in \Cref{eq:hybrid-cd} they use.
\emph{Data-only} methods use only $(\Dobs,\Dint)$ and include classical
algorithms such as PC~\citep{spirtes_causation_2000} and
GES~\citep{chickering_optimal_2002}, as well as pretrained models such as
TabCausal~\citep{li_tabcausal_2026}. \emph{Semantic-only} methods use only
$S$, as in zero-shot LLM prompting from variable names
\citep{long_build_causal_graphs_2022,kiciman_causal_2024}.
\emph{Hybrid} methods combine semantic information with numerical samples
or with statistical summaries, candidate graphs, or edge constraints
derived from the samples. Whether a hybrid method benefits from each
source of evidence is an empirical question.

\paragraph{Identifiability of the scoring target.}
Directed-edge $F_1$ evaluates edge orientations that
observational data alone may not identify. Under the assumptions
in Appendix~\ref{app:identifiability}, observational data identify
the Markov equivalence class of $G$, whereas separate randomized
interventions on every variable suffice to identify the full DAG
from population distributions. Accordingly, \cmix{} provides
interventional samples with known targets. On the five graphs
where context limits leave GPT-6-Astra with only observational
samples (\Cref{tab:inventory}), even a DAG consistent with the
observational distribution can lose credit for its orientations.

\Needspace{10\baselineskip}
\section{\textbf{\cmix{}}: Simulation and Evaluation Suite}
\label{sec:design}

\cmix{} is a simulation and evaluation suite for hybrid causal
discovery. It generates samples from known causal models, constructs
prompts, and scores predictions against the hidden generating graph.
We describe how \cmix{} controls the evidence available to the predictor
(\Cref{fig:framework-axes,fig:framework-comparisons}), then present the scoring rules, output
validity checks, and benchmark, \cmix{}-v1.

\subsection{Simulation and prompting}
\label{sec:design-inputs}

\begin{figure}[!ht]
\centering
\includegraphics[width=\linewidth]{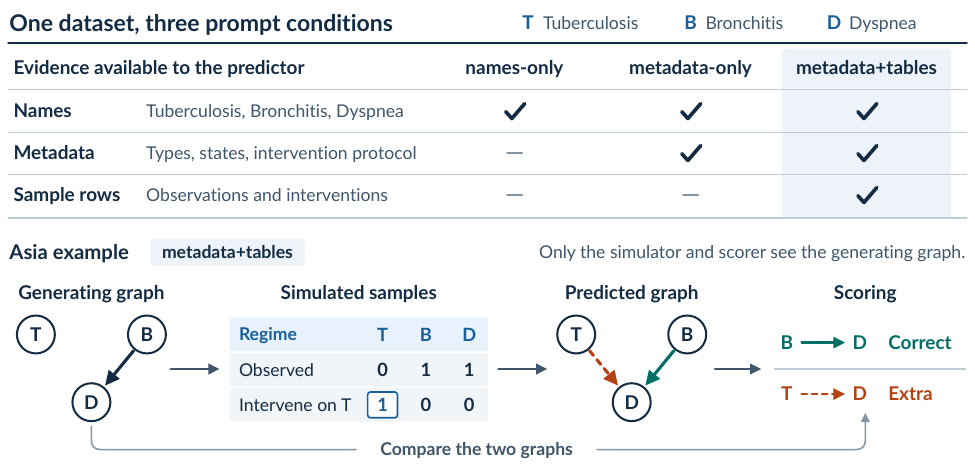}
\caption{\textbf{\cmix{} controls whether the predictor sees names alone,
metadata, or metadata with sample tables.} Metadata can identify
intervention targets without revealing their outcomes. We show three
Asia variables and their direct edges (\Cref{fig:worlds}). The illustrative
prediction recovers $B\to D$ but incorrectly adds $T\to D$.}
\label{fig:framework-axes}
\end{figure}

\Cref{fig:framework-axes} shows how one simulated dataset
gives rise to three prompt conditions.

\paragraph{Simulation engine.}
For $d$ variables and budget $(N,M)$, the simulator draws $N$ observational
rows and $M$ interventional rows per target variable. Each intervention
$\mathrm{do}(X_j\sim q_j)$ replaces the mechanism of $X_j$ with an independent
draw from $q_j$ and leaves all other mechanisms unchanged. We record the
target of each intervention. Either $N$ or $M$ may be zero. The $N+dM$
sample rows contain $dN+d^2M$ values. For fixed $M>0$, interventional data grow
quadratically with $d$ and can exceed an LLM's context window.

\paragraph{Prompt conditions and tabular inputs.}
The \texttt{names-only} prompt lists variables in order.
The \texttt{metadata-only} prompt additionally specifies variable
types, possible states and their labels, value encodings,
the intervention protocol, and causal assumptions. It may also
identify intervention targets without revealing their outcomes.
The \texttt{metadata+tables} prompt adds the sample rows.
We use JSON tables by default and test packed rows, compact
histograms, and block dictionaries in RQ6 (\Cref{sec:compact-encodings}).
All prompts withhold the graph and its conditional distributions
(Appendix~\ref{app:evidence-examples}).

\subsection{Evaluation axes and controlled comparisons}
\label{sec:design-comparisons}

\begin{figure}[!ht]
\centering
\includegraphics[width=\linewidth]{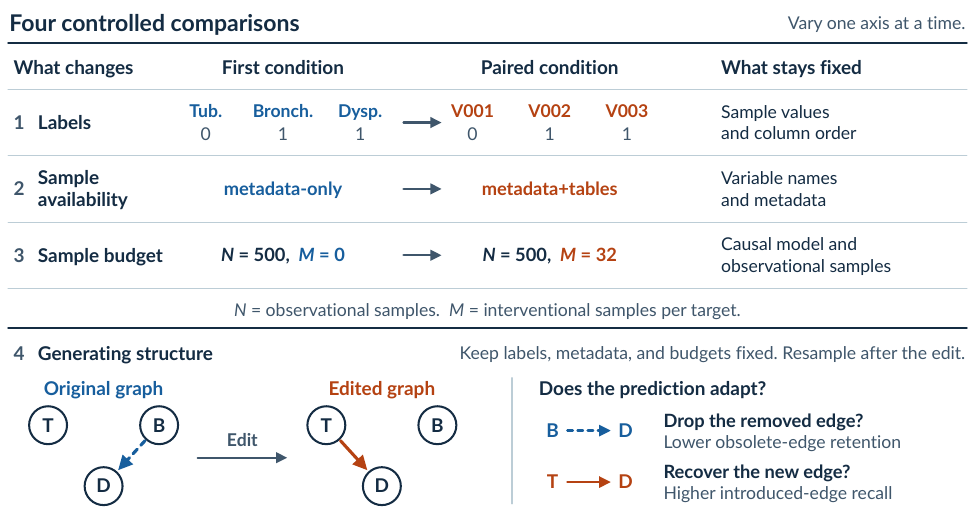}
\caption{\textbf{Only the graph edit changes the correct prediction.}
We vary labels, sample availability, sample budget, or generating
structure one at a time. In the last comparison, $T\to D$ replaces
$B\to D$, turning the false positive in \Cref{fig:framework-axes} into a true edge.}
\label{fig:framework-comparisons}
\end{figure}

An \emph{evaluation condition} specifies the graph, data draw,
prompt template, scoring rules, and settings on four axes.
\Cref{fig:framework-comparisons} shows how to vary one axis at a time.

\textbf{Labels.} \emph{Original labels} are the variable names and
state labels in the source dataset. In the \emph{anonymous labels}
condition, we replace both with neutral identifiers while preserving
sample values.

\textbf{Sample availability.} We add sample rows while keeping names, metadata, and output requirements fixed.

\textbf{Sample budget.} We vary $N$ or $M$ while holding the other count and the causal model fixed.

\textbf{Generating structure.} We edit the generating graph while preserving
variable names, other metadata, sample budgets, and unaffected mechanisms.
We generate fresh samples from each causal model and score predictions
against the corresponding graph. Appendices~\ref{app:controlled-comparisons}
and~\ref{app:changed} detail the controls.

\begin{figure}[!tp]
\centering
\includegraphics[width=.82\linewidth]{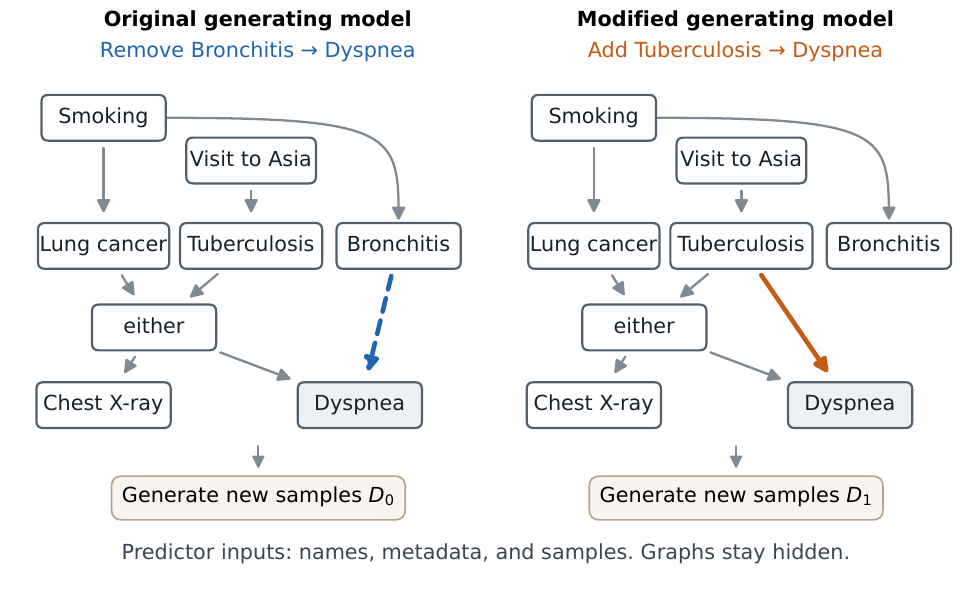}
\caption{\textbf{Same variable names, changed causal relationships.}
In the synthetic Asia model, Tuberculosis replaces Bronchitis as a parent
of Dyspnea and inherits its effect parameters. Gray edges are unchanged.
The predictor receives samples from one model at a time, with both graphs
and the edit hidden.}
\label{fig:worlds}
\end{figure}

\subsection{Scoring and output validity}
\label{sec:design-scoring}

\cmix{} measures graph recovery and detection of added and removed edges.

\paragraph{Graph recovery.}
Our primary metric is directed-edge $F_1$, which requires both
the adjacency and direction of an edge to be correct. Skeleton $F_1$
ignores edge direction, allowing us to distinguish errors in identifying
connections from errors in orienting them. Structural Hamming distance
(SHD) counts the edge additions, deletions, or reversals needed to
transform the predicted graph into the generating graph.

\paragraph{Adaptation to changed graphs.}
Whole-graph scores can mask missed changes. For example, across
the five edited graphs in \Cref{sec:adaptation}, predicting the original
graph unchanged would yield a mean directed-edge $F_1$ of 88.45\% while
missing every new edge. We therefore score added and removed edges separately. \emph{Introduced-edge recall}
is the fraction of added edges recovered. \emph{Obsolete-edge retention}
is the fraction of removed edges still predicted. Better adaptation means higher recall and lower retention.

\paragraph{Output validity.}
We report the fraction of responses that meet the output requirements. We score invalid responses as empty graphs, yielding zero
directed-edge and skeleton $F_1$ and an SHD equal to the number of
reference edges. We report context-limit failures separately.
Appendix~\ref{app:scoring} details scoring and validity checks.

\subsection{The \cmix{}-v1 benchmark}
\label{sec:design-release}
\cmix{}-v1 comprises 31 reference
causal graphs from \mbox{bnlearn} \mbox{\citep{scutari2010learning}},%
\footnote{\url{https://www.bnlearn.com/bnrepository/}}
paired with 24 categorical, four Gaussian, and three conditional-Gaussian
data-generating models. Our simulation and evaluation code is available on
GitHub at \href{\CodeURL}{\texttt{causalmix-benchmark}}. The benchmark is available on Hugging Face as
\href{\DataURL}{\texttt{causalmixv1}} (Appendix~\ref{app:provenance}). Appendix~\ref{app:coverage}
reports the full inventory, graph sizes, and sample budgets.

Together, these comparisons let us examine how LLMs combine
semantic information and numerical evidence, particularly when
the two conflict. We next describe the experiments for our six research questions.

\section{Evaluation Setup}
\label{sec:experiments}
\label{sec:experimental-setup}

We compare seven LLMs with four data-only methods on 31
\mbox{bnlearn} graphs. Their known mechanisms let us simulate interventions
and score predictions against the generating graph across a range of
sizes and variable types. For controlled studies, we use Asia, Sachs,
Child, Alarm, and MAGIC-NIAB. These graphs span 8--44 variables and
include both categorical and continuous systems. Each fits both
proprietary models at the full sample budget, so we can vary labels,
interventions, and causal structure without reducing the sample count
to fit a context window.

\subsection{Models and Methods}

\paragraph{Language models.}

We evaluate two proprietary LLMs, GPT-6-Astra and GPT-6-Luna
\citep{openai2026gpt6astra,openai2026gpt6luna}, and five open-weight LLMs,
Qwen3.8-27B~\citep{qwen38_27b_model},
gpt-oss-120b~\citep{openai_gpt_oss_120b_model},
Skywork-OR1-32B~\citep{he2025skywork},
Qwen3-Next-80B-A3B-Thinking~\citep{qwen3_next_80b_thinking_fp8_model}, and
Qwen3-4B-Thinking~\citep{qwen3_4b_thinking_2507_model}.\footnote{Checkpoints:
\href{https://huggingface.co/Qwen/Qwen3.8-27B}{Qwen3.8-27B},
\href{https://huggingface.co/openai/gpt-oss-120b}{gpt-oss-120b},
\href{https://huggingface.co/Skywork/Skywork-OR1-32B}{Skywork-OR1-32B},
\href{https://huggingface.co/Qwen/Qwen3-Next-80B-A3B-Thinking-FP8}{Qwen3-Next-80B-A3B-Thinking}, and
\href{https://huggingface.co/Qwen/Qwen3-4B-Thinking-2507}{Qwen3-4B-Thinking}.}
We configure context windows of 1.05 million tokens for GPT-6-Astra
and GPT-6-Luna, 256K for the three Qwen models, and 128K for gpt-oss-120b
and Skywork-OR1-32B.
In \emph{direct prompting}, the LLM predicts a causal graph from
the supplied evidence. In \emph{graph revision}, the LLM additionally
receives an initial graph estimated by HC-BIC and revises its edges using
the same evidence. Appendix~\ref{app:protocols} details model versions,
inference settings, and numerical precision.

\paragraph{Data-only methods.}
We select four data-only methods that span score-based search,
neural optimization, and amortized causal discovery. We prioritize
methods that can exploit known intervention targets, which motivates
our choice of GIES over standard observational algorithms such as
PC and GES.

Hill climbing with the Bayesian information criterion
(HC-BIC) searches individual DAGs~\citep{scutari2019greedy,schwarz1978bic},
yielding a starting graph for revision in RQ5. Our implementation
starts from an empty graph and allows at most three parents per node
and 200 improving edits. GIES~\citep{hauser2012gies} instead searches
interventional equivalence classes.
We run GIES with a Gaussian score across the benchmark. On the 15
categorical graphs that fit GPT-6-Astra at the full budget, we also run GIES with the same multinomial
score as HC-BIC. We report multinomial GIES on those 15 graphs
and Gaussian GIES on the remaining 16 in \Cref{fig:recovery-by-size,tab:rq1-recovery}.
We also compare a neural method trained separately on each
dataset (ENCO) with a model pretrained across datasets (TabCausal).
We train ENCO~\citep{lippe_efficient_2022} for up to 300 epochs per seed,
stopping early upon convergence. We score the final
graph at the epoch limit and treat numerical divergence as an empty
prediction, as we do for invalid LLM responses. We average three seeds
per graph and exclude five graphs where the three-seed evaluation
exceeded our compute budget (Appendix~\ref{app:enco-compute}).
We use TabCausal's released checkpoint~\citep{li_tabcausal_2026}
with default settings and average three inference seeds per graph
(Appendix~\ref{app:numerical}).

\subsection{Experimental Protocol}
\label{sec:experimental-protocol}

\paragraph{Sample budgets and context limits.}
The full budget $(N,M)=(500,32)$ provides 500 observational
samples and 32 interventional samples per target. For $d$ variables,
the token count of the raw tables scales roughly as $dN+d^2M$
(\Cref{eq:token-count}). The quadratic term arises because each of $d$
intervention targets contributes $M$ samples of $d$ values.

When the full prompt exceeds the context window, we reduce
the sample budget to retain as many samples as possible while reserving
space for the response. For both proprietary models, we use GPT-6-Astra's
budgets. We consider powers of two for $M$ and increase $N$ in steps of
100 as space permits. On five graphs, we use only observational samples
(\Cref{tab:inventory}). For open-weight models, we choose sample counts
separately for each model and graph in RQ1 and reuse these budgets
in RQ2.

\paragraph{Samples and repetitions.}
For the 31-graph benchmark, we freeze one dataset per graph and sample three
responses per feasible prompt. For comparisons at a common budget,
we report context overflows separately.

For the intervention comparison in RQ2 and the graph edits in
RQ4, we generate three independent causal models per selected topology.
In both studies, the system prompt warns that familiar names may
suggest relationships that do not hold in the synthetic system
(Appendix~\ref{app:changed}). We use the unedited models for RQ2. For RQ4, we replace about 10\%
of the edges in each model while preserving
acyclicity, edge counts, and unaffected mechanisms. At $(500,32)$,
we draw paired datasets from the original and edited models.
For each sample budget with data, we collect three responses
per causal model, yielding nine per LLM, graph structure, graph version,
and label condition. For the five-graph metadata-only control in RQ2, we collect
three responses per LLM, graph structure, and label condition.

\paragraph{Scoring and coverage.}
\label{sec:reliability}
We average response scores within each draw, then average draws
within each graph and weight graphs equally. We compute
paired differences before rounding (\Cref{tab:results-statistics}).
The results describe the evaluated graphs. Repeating a prompt captures
variation across responses to the same samples. We estimate gains from
adding sample rows only when both prompts fit the model's context window.

\Needspace{15\baselineskip}
\subsection{Research Questions and Comparisons}
Our six research questions ask how accurately LLMs recover
causal graphs and how they use semantic and numerical evidence to do so.
We begin with 31 graphs, adjusting the sample budget to each LLM's
context window. This lets us evaluate every model on the same graphs,
but some models see fewer samples than others. To hold sample counts
fixed across seven LLMs, we use the eight graphs whose full tables fit
every model's context window.

On five graph structures, we vary the samples, labels, and
causal relationships to study how GPT-6-Astra and GPT-6-Luna weigh
each source of evidence. We extend the label comparison to seven LLMs
on Asia, Sachs, and Child, where every prompt fits.

\paragraph{Benchmarking (RQ1).}
We ask whether LLMs given variable meanings and samples can
outperform methods that rely on data alone. We compare direct predictions
at each LLM's available budget with data-only estimates at $(500,32)$
(\Cref{fig:recovery-by-size,tab:rq1-recovery}). To compare methods at
the same budget, we also report results for the 21 graphs where the full
tables fit GPT-6-Astra's context window (15 categorical, three mixed,
and three continuous).

\paragraph{Numerical evidence (RQ2).}
An LLM may recover familiar relationships from metadata alone,
so we ask how much the samples add. We pair each RQ1 table prompt with a
\texttt{metadata-only} control for the same model and graph.
We retain the declared sample counts, variable definitions, and
inference settings but withhold the sample tables
(Appendix~\ref{app:study-settings}). We report gains across 31 graphs
at each model's RQ1 budgets and separately on the eight graphs where
every model receives $(500,32)$.

On the five selected graphs, we compare
metadata alone $(0,0)$ with metadata plus either 500 observational samples
$(500,0)$ or 32 interventional samples per target $(0,32)$. We test both
original and anonymous labels. With labels anonymized, we also test
whether adding interventions to observations improves edge orientation.

\paragraph{Semantic information (RQ3).}
Semantic information in labels can suggest the correct direction of an edge
or mislead an LLM into predicting a nonexistent edge. Using the original benchmark datasets, we replace variable
names and state labels with anonymous identifiers
while keeping the samples fixed at $(500,32)$. We repeat the comparison
without sample rows to measure the effect of labels alone.

\paragraph{Conflicting evidence (RQ4).}
To test whether LLMs follow numerical evidence when it conflicts
with familiar relationships, we hold variable names and state labels fixed
and switch from samples generated by the original graph to samples
generated by the edited graph. We measure whether predictions reflect
both edge additions and removals. We anonymize labels to test their effect on adaptation.

\paragraph{Graph revision (RQ5).}
An LLM could use domain knowledge to correct errors in a
statistically estimated graph while preserving its correct edges.
On 31 graphs, we compare each proprietary LLM's revision
with the initial HC-BIC graph and the LLM's direct prediction.
We compare seven LLMs on the eight shared graphs at $(500,32)$.
Direct prediction and revision use the same samples at the
proprietary models' budgets in \Cref{tab:inventory}.
HC-BIC used the displayed values on 28 graphs and higher-precision
values on three (Appendix~\ref{app:allnetwork}).

\paragraph{Data representation (RQ6).}
Compact encodings can fit more sample rows into a context window but
may make individual values harder to read. For the two proprietary LLMs, we compare token counts
and recovery across 31 graphs using four encodings of the same samples:
raw JSON, packed rows, compact histograms, and four-variable block
dictionaries. We compare the four encodings across seven LLMs
on the eight shared graphs at $(500,32)$. On the ten graphs that require smaller budgets with raw JSON,
we also test whether fitting more samples into compact prompts improves
recovery. On the 21 full-budget graphs, we test whether compaction affects
value retrieval by checking each proprietary LLM's answers to nine
lookup questions per graph and format against the original values
(Appendix~\ref{app:representation}).

\begingroup
\setlength{\textfloatsep}{12pt plus 2pt minus 2pt}
\setlength{\intextsep}{10pt plus 2pt minus 2pt}
\captionsetup{font=small}
\section{Results and Analysis}\label{sec:results}

We compare LLMs with data-only methods and examine how models
use samples and labels when the two sources agree or conflict.
We then test whether statistical estimates and compact tables improve recovery.

\Needspace{7\baselineskip}
\subsection{RQ1: Can a frontier LLM outperform classical methods?}
\label{sec:capability}

\rqanswer{GPT-6-Astra outperforms classical methods on small graphs
and remains competitive on mid-sized graphs, but its \textbf{accuracy drops
sharply on large graphs}.}

GPT-6-Astra's lead over GIES disappears before context limits
force us to reduce the sample budget (\Cref{fig:recovery-by-size}).
From small to mid-sized graphs, its mean directed-edge $F_1$ falls
from 89.26\% to 70.44\%, while GIES stays near 71\%. This suggests
that recovering larger graphs poses a challenge even when the full
tables fit. On graphs with at least 100 variables, GPT-6-Astra averages
36.46\%. Here, context limits also reduce the available evidence on
ten of the 11 graphs.

\begin{table}[!tp]
\centering
\begin{minipage}{.90\linewidth}
\captionsetup{font=small,skip=5pt}
\caption{\textbf{GPT-6-Astra leads in mean directed-edge $F_1$ across
31 graphs when given metadata and tables.} Each graph has equal weight.
Data-only methods use $(500,32)$. LLMs use fewer samples when needed to
fit their context windows. Open-weight models receive metadata and tables.
Four Munin networks account for most of GIES's edge edits, raising its mean SHD.}
\label{tab:rq1-recovery}
\small
\setlength{\tabcolsep}{2pt}
\renewcommand{\arraystretch}{1.12}
\begin{tabular*}{\linewidth}{@{\extracolsep{\fill}}llrr@{}}
\toprule
Group & \quad Method or input & Directed-edge $F_1$ (\%) $\uparrow$ & SHD $\downarrow$ \\
\midrule
\multirow{3}{*}{\textit{Data-only}} & \quad HC-BIC & 57.56 & 246.26 \\
 & \quad GIES & \underline{59.48} & 1955.13 \\
 & \quad TabCausal & 53.72 & 259.91 \\
\midrule
\multirow{3}{*}{\textit{GPT-6-Luna}} & \quad Names only & 25.10 & 321.89 \\
 & \quad Metadata only & 28.18 & 309.85 \\
 & \quad Metadata + tables & 27.27 & 318.46 \\
\midrule
\multirow{3}{*}{\textit{GPT-6-Astra}} & \quad Names only & 36.43 & 293.72 \\
 & \quad Metadata only & 53.32 & \textbf{219.69} \\
 & \quad Metadata + tables & \textbf{62.63} & \underline{223.11} \\
\midrule
\multirow{5}{*}{\textit{Open-weight}} & \quad Qwen3-4B-Thinking & 6.70 & 314.57 \\
 & \quad Qwen3.8-27B & 3.33 & 311.16 \\
 & \quad gpt-oss-120b & 9.93 & 379.37 \\
 & \quad Skywork-OR1-32B & 3.97 & 316.13 \\
 & \quad Qwen3-Next-80B & 14.04 & 502.02 \\
\bottomrule
\end{tabular*}
\par\smallskip\footnotesize
Bold and underlining mark the best and second-best means.
For partial ENCO coverage, see \Cref{fig:recovery-by-size}.
\end{minipage}
\end{table}

Across the 31 benchmark graphs, GPT-6-Astra trails GIES
with metadata alone (53.32\% vs.\ 59.48\% mean $F_1$) and leads
with sample tables (62.63\%, \Cref{tab:rq1-recovery}). The observed
ranking also reverses on the 21 graphs where both methods use
$(500,32)$ (\Cref{tab:results-statistics}).
Of the 13 graphs where
GPT-6-Astra beats GIES with sample rows, it already leads on eight
with metadata alone, possibly reflecting familiarity with public
graphs~\citep{feng_reliability_2025,srivastava_novel_2025}.
Adding sample rows puts GPT-6-Astra ahead on the other five.

Higher $F_1$ need not mean fewer edge edits. On the 21 graphs,
GPT-6-Astra and GIES have similar mean SHD (31.98 vs.\ 31.48).
Because SHD counts edits without normalizing for graph size, a few
large graphs can dominate the mean. Across 31 graphs, four Munin
networks account for most of GIES's edits.

Context limits alone cannot explain the differences among LLMs.
On the eight graphs where every model receives the full sample budget,
GPT-6-Astra averages 96.7\% $F_1$, 57.2 percentage points above the
strongest open-weight model. GPT-6-Luna falls within the data-only
range at 68.7\% (\Cref{fig:results-classical-shared}).
Even with the full tables, half of the 120 open-weight responses
violate the format requirements and score zero
(\Cref{tab:results-reliability}). We next examine how much each
model gains from adding numerical evidence to metadata.

\subsection{RQ2: Does adding numerical evidence improve graph recovery?}
\label{sec:data-use}

\rqanswer{Numerical evidence improves GPT-6-Astra's graph recovery
on average. Interventions help it \textbf{distinguish cause from effect}.}

Across 31 graphs, adding sample rows to metadata raises
GPT-6-Astra's mean directed-edge $F_1$ by 9.32 percentage points
and lowers GPT-6-Luna's by 0.91 (\Cref{fig:results-numerical}).
GPT-6-Astra gains 15.47 points at the full budget, with higher
precision and recall (\Cref{fig:metadata-gain,tab:results-metrics}),
but loses 3.60 points on average on the ten graphs with reduced
budgets. On nine of these, context limits remove an entire source
of evidence. Five retain only observations and four only interventions
(\Cref{tab:inventory}).

\begin{figure}[!tp]
\centering
\textbf{(a) Gain from adding sample rows by budget}\par
\includegraphics[width=.92\linewidth]{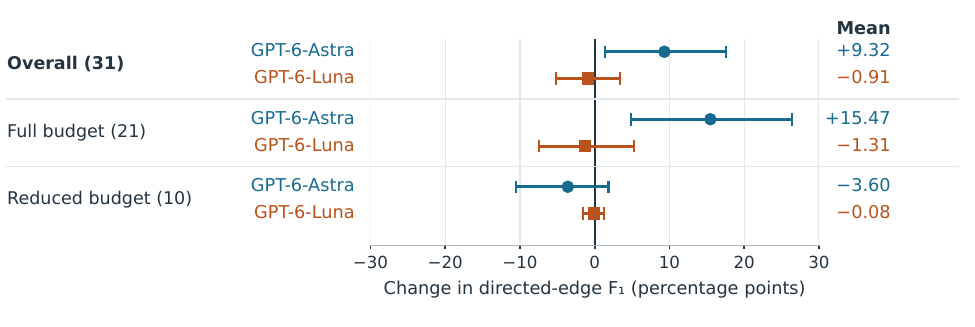}\par
\smallskip
\textbf{(b) Recovery on eight shared graphs at $(500,32)$}\par
\includegraphics[width=\linewidth]{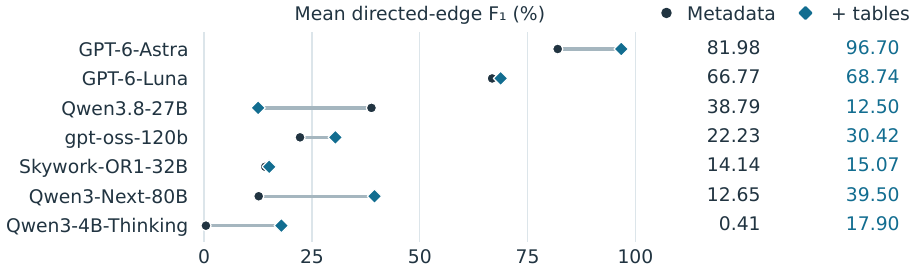}
\caption{\textbf{The benefit of numerical evidence varies across models
and sample budgets.}
(a) Adding sample rows changes mean directed-edge $F_1$ by $+15.47$
points on the 21 graphs that fit at $(500,32)$ and $-3.60$ on the ten
that require fewer samples. Error bars show paired 95\% bootstrap intervals
from 10,000 resamples of graphs. (b) On the eight graphs that fit every model at $(500,32)$,
six of seven LLMs improve from metadata alone (circles) to metadata
plus tables (diamonds).}
\label{fig:results-numerical}
\end{figure}

The size of the gain also depends on what the model can
recover from metadata alone. GPT-6-Astra already recovers the entire
Cancer graph. On Healthcare, single-letter names alone yield an empty
graph. State labels such as \texttt{young}, \texttt{adult}, and
\texttt{old} let GPT-6-Astra identify $A$ as age and predict $A\to C$
and $A\to H$. Adding samples raises $F_1$ from 35.35\% to 96.67\%.

Adding samples improves mean recovery for four of seven LLMs
across 31 graphs and six of seven on the eight shared graphs
(\Cref{tab:rq2-matched,fig:results-numerical-models}). Qwen3-Next-80B
gains the most on the shared graphs (26.86 points), but its gain falls
to 7.17 points across 31 graphs. Both graph size and sample budgets
vary between these comparisons. Qwen3.8-27B loses 12.05 points across
31 graphs as format-valid responses fall from 43 to nine of 93.

\paragraph{How interventions help.}
To compare observations and interventions, we generate new
mechanisms and samples for five graph structures. In every condition,
we warn both LLMs that familiar labels may mislead
(Appendix~\ref{app:changed}). With original labels, GPT-6-Luna leads
on metadata alone. Adding either observations or interventions puts
GPT-6-Astra ahead. It gains over 30 points with either sample type,
while GPT-6-Luna's mean changes by less than two
(\Cref{tab:intervention-gains}, panel~a).

\begin{table}[!tp]
\centering
\caption{\textbf{Interventions help GPT-6-Astra orient edges even with
anonymous labels.} We compare five unedited graph structures.
Panel (a) compares each sample type with metadata alone in percentage
points (pp). Panel (b) adds interventions to the same observations
and measures orientation accuracy on true adjacencies identified in
both conditions. Each model and label condition has 15 metadata-only
responses and 45 per sample budget. We compute changes before rounding
(Appendix~\ref{app:changed}).}
\label{tab:intervention-gains}
\small
\setlength{\tabcolsep}{4pt}
\noindent\makebox[\linewidth][l]{\textbf{(a) Independent gains in directed-edge $F_1$ over metadata alone}}\par
\smallskip
\begin{tabular*}{\linewidth}{@{\extracolsep{\fill}}llccc@{}}
\toprule
 & & \textbf{Metadata $F_1$ (\%)} & \multicolumn{2}{c}{\textbf{Gain over metadata (pp)}} \\
\cmidrule(lr){4-5}
\textbf{LLM} & \textbf{Labels} & $(0,0)$ & Observational $(500,0)$ & Interventional $(0,32)$ \\
\midrule
GPT-6-Astra & Original & 29.75 & $+31.32$ & $+43.48$ \\
 & Anonymous & 3.52 & $+32.83$ & $+47.57$ \\
\midrule
GPT-6-Luna & Original & 44.87 & $-0.79$ & $+1.29$ \\
 & Anonymous & 10.52 & $-1.76$ & $-1.20$ \\
\bottomrule
\end{tabular*}
\par\medskip
\noindent\makebox[\linewidth][l]{\textbf{(b) Adding interventions to observations with anonymous labels (GPT-6-Astra)}}\par
\smallskip
\begin{tabular*}{\linewidth}{@{\extracolsep{\fill}}lrrr@{}}
\toprule
\textbf{Metric} & Observational $(500,0)$ & Combined $(500,32)$ & Change (pp) \\
\midrule
Skeleton $F_1$ (\%) & 75.19 & 74.17 & $-1.01$ \\
Directed-edge $F_1$ (\%) & 36.35 & 54.13 & $+17.78$ \\
Orientation accuracy (\%) & 49.13 & 73.93 & $\mathbf{+24.81}$ \\
\bottomrule
\end{tabular*}
\end{table}

With labels hidden, observations alone give GPT-6-Astra
higher skeleton $F_1$ on every graph, while interventions alone give
it higher directed-edge $F_1$. These conditions differ in sample
count as well as type. To test whether interventions help orient
edges already found from observations, we add 32 interventional
samples per target to the same 500 observations.

Directed-edge $F_1$ rises from 36.35\% to 54.13\%, while
skeleton $F_1$ barely changes (75.19\% to 74.17\%). Similar skeleton
scores can mask different sets of connections, so we compare directions
on true connections identified in both conditions. On these same
pairs, orientation accuracy rises from 49.13\% to 73.93\% and improves
on every graph (\Cref{tab:intervention-gains}, panel~b).
Interventions help GPT-6-Astra orient edges it already finds from observations.

\Needspace{19\baselineskip}
\subsection{RQ3: How does semantic information affect causal discovery?}
\label{sec:semantic-cues}

\rqanswer{GPT-6-Astra recovers causal graphs more accurately by
\textbf{combining semantic information and numerical evidence} than by
using either alone.}

We return to the five reference datasets and omit the
synthetic-system warning. GPT-6-Astra averages 83.81\% directed-edge
$F_1$ with original labels and samples, compared with 66.49\% with
metadata alone and 72.37\% with anonymous labels and the same samples
(\Cref{fig:results-labels}). On Child, combining both sources
raises $F_1$ from about 80\% to 98.67\%. On Asia, metadata alone
suffices for perfect recovery.

\begin{figure}[!tp]
\centering
\includegraphics[width=\linewidth]{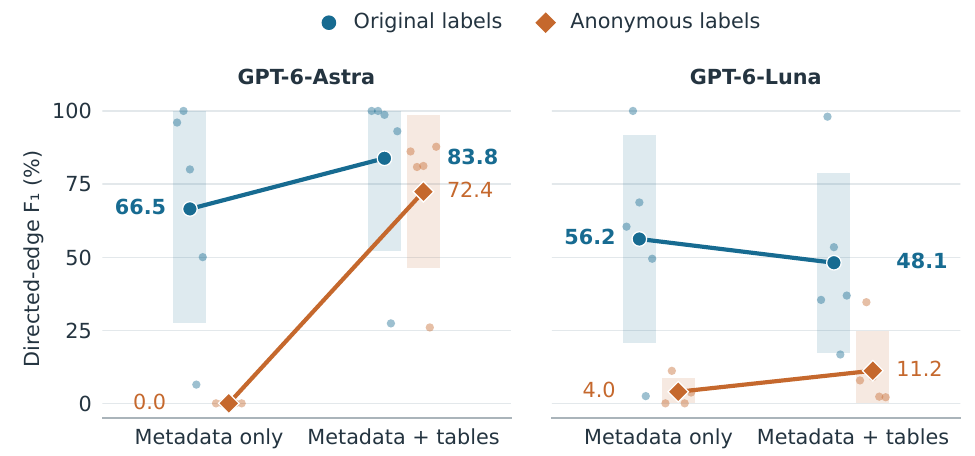}
\caption{\textbf{GPT-6-Astra benefits from both original labels and numerical samples.}
On five graphs, mean directed-edge $F_1$ reaches 83.81\% with both,
compared with 66.49\% with original labels and metadata alone and
72.37\% with anonymous labels and tables. Lines connect means before
and after adding samples at $(500,32)$. Light dots show individual
graphs. Bands span $\pm1$ standard deviation across graphs, clipped
to 0--100\%.}
\label{fig:results-labels}
\end{figure}

With samples held fixed, restoring the original labels improves
directed-edge $F_1$ on each of the five graphs for both proprietary models. The labels help GPT-6-Astra find
connections (skeleton $F_1$ rises from 80.20\% to 86.99\%) and orient
them (accuracy on shared true connections rises from 87.57\% to
93.74\%). GPT-6-Luna gains more on both measures
(Appendix~\ref{app:controlled-results}).

GPT-6-Luna relies more heavily on labels. Restoring them
raises its directed-edge $F_1$ by 36.92 points, compared with 11.44
for GPT-6-Astra. Once labels are available, adding samples improves
GPT-6-Astra's recovery on four of five graphs but lowers GPT-6-Luna's
on four. Only GPT-6-Astra benefits on average from both sources
(\Cref{tab:results-statistics}).

On Asia, Sachs, and Child, restoring labels improves mean
recovery for five of seven LLMs, leaves Qwen3.8-27B unchanged, and
lowers recovery for gpt-oss-120b (\Cref{fig:shared-labels}).
We next test whether familiar labels can mislead when the underlying
relationships change.

\Needspace{24\baselineskip}
\subsection{RQ4: Can LLMs resolve conflicts between prior knowledge and data?}
\label{sec:adaptation}

\rqanswer{When numerical evidence conflicts with familiar
relationships, GPT-6-Astra rejects most obsolete edges but
\textbf{discovers only half the new ones}.\ GPT-6-Luna~barely~adapts.}

In the edited Asia graph, Tuberculosis replaces Bronchitis
as a parent of Dyspnea (\Cref{fig:worlds}). Predicting fewer edges
could eliminate the obsolete link, but finding the replacement requires
identifying the new parent. We track both outcomes across five graphs,
changing the samples while keeping the original labels and the
synthetic-system warning fixed (\Cref{sec:experimental-protocol}).

With samples from the edited graphs, GPT-6-Astra predicts
only 10.74\% of the removed edges, down from 69.75\% with the original
samples. Its recall of newly introduced edges rises from 0\% to
52.13\%. Both measures improve on every graph
(\Cref{fig:results-adaptation}). GPT-6-Luna retains 52.35\% of the
removed edges and finds only 2.48\% of the new ones.

\begin{figure}[!t]
\centering
\includegraphics[width=.90\linewidth]{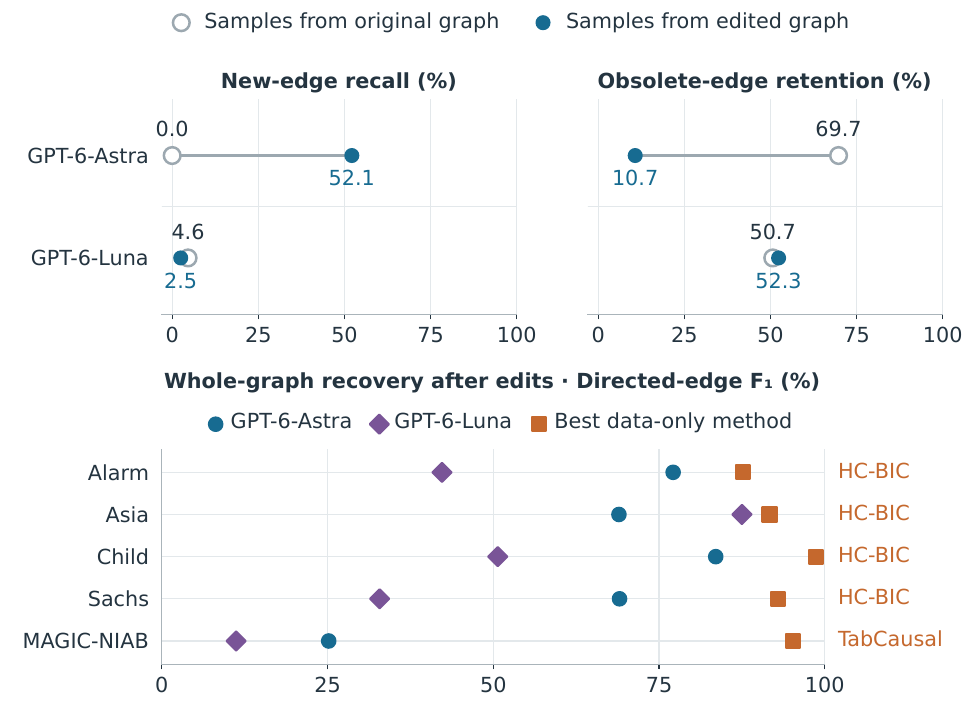}
\caption{\textbf{GPT-6-Astra rejects most obsolete edges but finds only
half the new ones.} We keep original labels fixed and draw samples at
$(500,32)$ before and after editing each graph. The top panels track the same edges before
and after each edit, weighting the five graphs equally. On each graph, GPT-6-Astra's new-edge
recall rises from zero to 20.6--77.8\%, and its retention of removed
edges falls by 36.5--88.9 percentage points. The bottom panel shows
whole-graph recovery after editing. Orange squares mark the highest
data-only score on each graph.}
\label{fig:results-adaptation}
\end{figure}

With the edited samples held fixed, hiding labels helps
GPT-6-Astra find more new edges on every graph. Mean recall rises
from 52.13\% to 64.50\%, but recall of unchanged edges falls from
59.73\% to 48.34\%. Predictions absent from both the original and
edited graphs more than double, from 3.62 to 8.11 per response.
Familiar labels help rule out false leads but can obscure real changes.

\Needspace{16\baselineskip}
Whole-graph $F_1$ can conceal missed changes.
On edited Asia, GPT-6-Luna scores 87.50\%, above GPT-6-Astra's
68.94\%, yet retains the obsolete edge and misses its replacement
in every response. GPT-6-Astra finds the new edge in seven of nine
responses. On each edited graph, at least one data-only method
outperforms both LLMs in whole-graph $F_1$
(\Cref{fig:results-adaptation,tab:results-adaptation-classical}).
We next test whether LLMs can improve a data-only estimate on
the original benchmark.

\Needspace{12\baselineskip}
\subsection{RQ5: Can LLMs improve graphs learned by classical methods?}
\label{sec:references}

\rqanswer{Across 31 graphs, GPT-6-Luna gains more from revision,
but \textbf{only GPT-6-Astra outperforms HC-BIC} on average.}

A starting graph can help an LLM even when its edits
reduce the graph's accuracy. GPT-6-Luna's mean directed-edge $F_1$ rises from 27.27\%
to 50.17\% with revision, still below HC-BIC's 53.89\%. GPT-6-Astra
already exceeds HC-BIC with direct prompting (62.63\%) and reaches
69.13\% after revision. It beats HC-BIC on 24 graphs but beats both
alternatives on only 11 (\Cref{fig:results-revision,tab:results-revision,tab:results-statistics}).

\begin{figure}[!t]
\centering
\textbf{(a) Gains over HC-BIC and direct prompting on 31 graphs}\par
\includegraphics[width=.85\linewidth]{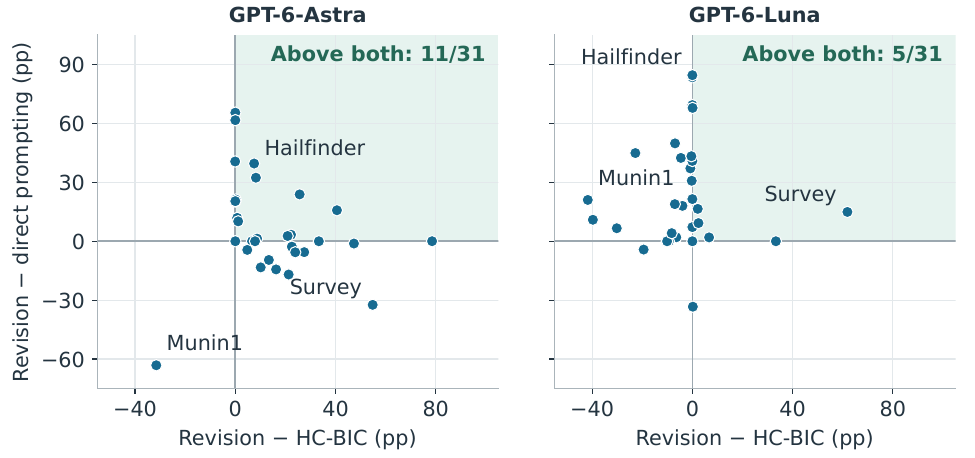}\par
\smallskip
\textbf{(b) Recovery on eight shared graphs at $(500,32)$}\par
\includegraphics[width=\linewidth]{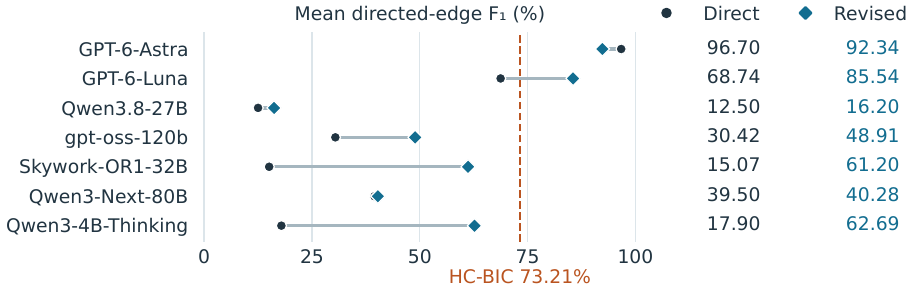}
\caption{\textbf{Revision helps GPT-6-Luna more than GPT-6-Astra relative to direct prompting,
but only GPT-6-Astra beats HC-BIC on average across 31 graphs.}
(a) Each point represents one graph. In the shaded region, revision beats
both alternatives (11 graphs for GPT-6-Astra and five for GPT-6-Luna).
(b) Circles, diamonds, and the dashed line show eight-graph means for
direct predictions, revisions, and HC-BIC, respectively.}
\label{fig:results-revision}
\end{figure}

\Needspace{13\baselineskip}
Both models delete more false edges than true ones on
average, but differ in the edges they add. Among revisions with
complete edge sets, GPT-6-Astra adds more correct than incorrect
edges on 23 graphs and equal numbers on eight. GPT-6-Luna adds
more correct than incorrect edges on only four graphs and more
incorrect than correct edges on 15. Across additions and deletions,
GPT-6-Astra corrects more errors than it introduces on 25 graphs,
compared with ten for GPT-6-Luna
(\Cref{tab:results-edits-astra,tab:results-edits-luna}).

On the eight shared graphs, direct prediction works best for
GPT-6-Astra (96.70\%) and revision for GPT-6-Luna (85.54\%).
Every open-weight model improves over direct prompting, yet even
the best open-weight revision (62.69\%) trails HC-BIC (73.21\%)
(\Cref{fig:results-revision}, panel~b). A hybrid method should therefore
choose among predicting directly, revising the estimate, and
keeping it unchanged.

\Needspace{21\baselineskip}
\subsection{RQ6: Can compact table encodings preserve causal graph recovery?}
\label{sec:compact-encodings}

\rqanswer{Across ten graphs with reduced budgets, GPT-6-Astra gains more
on average from \textbf{compacting the same samples} than from adding more.}

On the ten graphs where full raw tables exceed GPT-6-Astra's
context window, compact encodings save 75--78\% of input tokens.
Even before we add samples, re-encoding raises mean directed-edge
$F_1$ by 4.2--6.9 points. Each format thus offsets the 3.60-point
decline we observed when adding raw tables to metadata in RQ2.
Filling the space saved with more samples adds another 1.0--3.6
points (\Cref{fig:results-representation}, panel~a). Re-encoding
contributes more than additional samples for each format on average,
but on only three to five individual graphs per format. GPT-6-Luna's
mean directed-edge $F_1$ across these ten graphs remains below 2.2\%
for every encoding and sample budget tested
(\Cref{tab:representation-matched-adjusted,tab:representation-adjusted}).

\begin{figure}[!t]
\centering
\includegraphics[width=\linewidth]{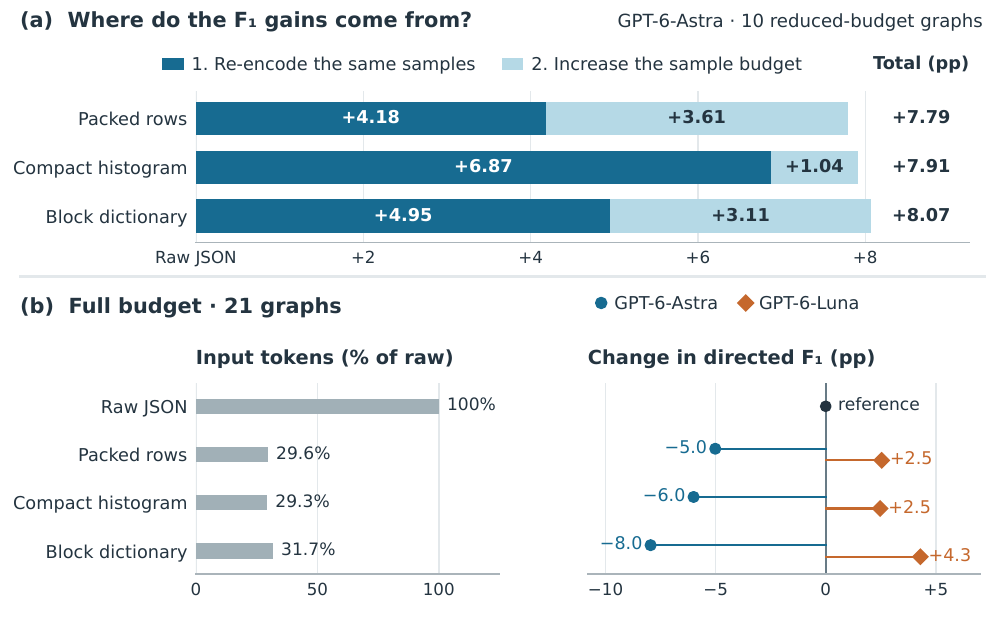}
\caption{\textbf{Compacting the same samples accounts for most of
GPT-6-Astra's mean gain on ten reduced-budget graphs.} (a) We re-encode raw JSON (dark blue), then expand
the sample budget within the context window (light blue). For each format, re-encoding contributes more than extra
samples on average, but only on three to five of the ten graphs.
We sum gains before rounding.
(b) At $(500,32)$, we compare
tokens and recovery with raw JSON. Scores weight graphs equally and count
invalid responses as zero.}
\label{fig:results-representation}
\end{figure}

On the 21 graphs where full tables already fit, every compact
format saves 68--71\% of input tokens and improves GPT-6-Astra's
output validity, yet its mean $F_1$ falls by 5.0--8.0 points
(\Cref{fig:results-representation}, panel~b). GPT-6-Luna gains
2.5--4.3 points, with the largest gain from block dictionaries
(\Cref{tab:encoding-validity}). On the eight shared graphs, four of
five open-weight models improve with every compact format
(\Cref{fig:shared-encodings}).

Preserving the empirical distribution does not guarantee
that a model can use it equally well. With packed rows, GPT-6-Astra
retrieves 183 of 189 values correctly, compared with 189 for raw JSON,
yet loses five points in mean $F_1$ (Appendix~\ref{app:representation}).
Beyond token count and lookup accuracy, a useful test is whether
models can detect how an intervention shifts a variable's distribution.

\FloatBarrier
\endgroup
\begingroup
\setlength{\parskip}{3pt plus 1pt minus 1pt}
\Needspace{6\baselineskip}
\section{Discussion}
\label{sec:discussion}

GPT-6-Astra rivals classical methods on small and mid-sized
graphs, yet it misses nearly half the new edges when familiar
relationships change. For scientists choosing their next experiment,
an unexpected edge may be the most valuable prediction.
Hiding familiar labels helped GPT-6-Astra recover more new
edges on each of the five edited graphs, but more than doubled the
mean number of spurious edges per response. How can models explore
unfamiliar relationships without sacrificing the benefits of prior
knowledge?

A second challenge is scale. GPT-6-Astra's accuracy drops
sharply on large graphs. On ten of the 11, the full tables exceed
its context window. Together, these challenges motivate four
open problems. To distinguish discoveries from false leads, models
must decide when to revise a statistical estimate and when to question
familiar relationships. To work within a limited context window, they
must also determine how to represent tables compactly and which
evidence to request. We show how \cmix{} can track progress on each.

\paragraph{Combining statistical evidence and semantic knowledge.}
A statistical estimate can help an LLM check a plausible
relationship against the data. Its value varies across models. Giving GPT-6-Luna an HC-BIC graph to revise improves recovery by
22.90 points over direct prompting, yet its revised graphs score
3.72 points below HC-BIC on average. GPT-6-Astra improves on both
HC-BIC and direct prompting on 11 of 31 graphs (RQ5). An open problem is to determine when an LLM should infer a graph
directly and when it should revise a statistical estimate. A model
could identify edges that warrant revision, propose edits using domain
knowledge, and verify each proposal against numerical evidence.
On paired original and edited graphs, \cmix{} can reveal which proposals
correct statistical errors and which reintroduce familiar relationships
that no longer hold.

\paragraph{Learning when to revise prior knowledge.}
Anonymizing labels improves GPT-6-Astra's recall of new edges
on each of the five edited graphs (RQ4). This finding motivates training
models to recognize when the data warrant revising familiar relationships. The known generating graphs in
\cmix{} allow researchers to construct in-context demonstrations,
supervised training examples, and verifiable rewards for reinforcement
learning. A curriculum could pair systems that share variable names
but differ in a few causal mechanisms. Success on held-out graph
families would mean recovering the new edges under original labels
while preserving the relationships that remain unchanged.

\paragraph{Representing large tables.}
Scaling causal discovery requires models to extract evidence
from tables larger than their context windows. With a fixed number of
samples per target, doubling the number of variables doubles both the
number of intervention targets and the width of each sample row,
quadrupling the number of values in the table.
With the same samples, compact
encodings improve GPT-6-Astra's mean recovery on the ten graphs that require
reduced budgets but lower it by 5--8 points on the 21 graphs that fit
at $(500,32)$ (RQ6). Shorter prompts may help models integrate
evidence across sample rows, while denser encodings may complicate comparisons
between values. A useful encoding would let a model see more samples
and still detect how a variable's distribution shifts after an intervention.
Researchers could test this ability alongside graph recovery by varying
prompt length with decimal values held fixed, then comparing decimals
with scaled integers at matched token counts.

\paragraph{Choosing which evidence to request.}
Reducing the sample budget let five open-weight models process
the large graphs, yet each averaged less than 0.1\% directed-edge $F_1$
(\Cref{tab:model-budgets}). When space is limited, which samples
should a model prioritize?
An LLM agent~\citep{yao_react_2023,schick_toolformer_2023} could use its
current graph to decide which sample rows to request or which statistical
tests to run. For example, a model uncertain about the direction
of an edge could request the outcomes of interventions on either endpoint.
Existing systems already verify proposed edits or let agents select tests and revise
graphs~\citep{peng_causcientist_2026,ma-agentic-2026}. With \cmix{},
researchers could test whether adapting each query to earlier results
improves recovery over fixed queries at equal token and compute budgets.

\paragraph{Limitations.}
Our compute budget limited our evaluation of proprietary LLMs
to GPT-6-Astra and GPT-6-Luna, both from OpenAI. Across 31 graphs, we
used one dataset per graph and collected three responses per feasible
LLM prompt. These repetitions capture variation across responses to
the same samples but cannot show how recovery varies across independent
datasets. The controlled studies of interventions, labels, and graph
edits covered five graph structures. Repeating these comparisons with
other providers' models, fresh samples, and additional graphs would
help assess how well the findings generalize. The 200-edit cap also limits HC-BIC
on large graphs. Nine fits
at the full sample budget reached the cap
(Appendix~\ref{app:numerical}). Starting from an empty graph, HC-BIC
can therefore recover at most 200 edges even when the reference graph
contains over 1,000.

LLMs may also have encountered public benchmark graphs during
pretraining. We investigate their reliance on familiar relationships
through anonymous labels, newly generated mechanisms, and graph edits.
Finally, our simulations provide known causal ground truth under
specified assumptions. Extending the evaluation to scientific
datasets with unobserved confounding, measurement error, and
imperfect interventions remains an important direction for
future work.

\paragraph{Extending \cmix{} as a community resource.}
Real-world datasets rarely come with known causal ground
truth~\citep{mooij_distinguishing_2016,chevalley_large-scale_2025}.
We invite researchers to extend \cmix{} with new graph families, domain-informed mechanisms,
and scientific datasets. Even a single experimentally verified
relationship can contribute when the rest of the graph is unknown.
By distinguishing verified relationships from untested ones, researchers
could use data collected before an experiment to ask whether a model
would have recovered the relationship that the experiment later confirmed.
Ultimately, the goal is to build models that help scientists
identify unexpected causal relationships worth testing experimentally.

\section{Conclusion}
\label{sec:conclusion}

We introduced \cmix{}, a simulation and evaluation
suite for studying how language models combine semantic
knowledge with numerical evidence for causal discovery.
By varying the available evidence and editing causal graphs
under fixed variable names, \cmix{} lets us examine when
models rely on prior knowledge and when they follow the data.

Our evaluation of seven LLMs across 31 causal graphs
shows that GPT-6-Astra outperforms classical methods on small
graphs and remains competitive on mid-sized graphs, although
its accuracy declines sharply on large graphs. Even without
informative labels, GPT-6-Astra can use interventional evidence
to distinguish cause from effect. Yet the semantic knowledge
that helps it recover familiar relationships can also hinder
the discovery of new ones.

These findings highlight two challenges for hybrid
causal discovery: reasoning over large datasets and recognizing
when empirical evidence warrants revising prior knowledge.
We hope \cmix{} will provide a foundation for developing
models that reliably discover causal relationships in large,
unfamiliar systems.

\par\endgroup

\clearpage
\appendix
\captionsetup{font=small,skip=5pt}
\setlength{\textfloatsep}{12pt plus 2pt minus 2pt}
\setlength{\intextsep}{10pt plus 2pt minus 2pt}
\section{Graph inventory and simulation}
\label{app:coverage}

We describe how \cmix{} generates samples from each reference
graph and when the resulting distributions identify the causal structure.
\Cref{tab:notation} summarizes the notation.

\subsection{Reference graphs and sampling mechanisms}
\label{app:simulation}

Each variable has a conditional distribution given its parents.
We use conditional probability tables for the 24 categorical graphs,
Gaussian mechanisms for the four continuous graphs, and conditional
Gaussian mechanisms for the three mixed graphs. For Mehra, we use
\mbox{bnlearn}'s \href{https://www.bnlearn.com/bnrepository/mehra/mehra-complete.rds}{complete parameter set}
after verifying that it preserves the original variables, state labels,
and edges.

We weight each graph in \Cref{tab:inventory} equally.
Five are variants of Munin and share much of their structure.
For example, the full Munin graph contains every edge in Munin4.

\begin{table}[!htbp]
\centering\footnotesize
\setlength{\tabcolsep}{2pt}
\caption{\textbf{Reference graphs and sample budgets for direct prompting in RQ1 and RQ2.} Each pair $(N,M)$ gives observations and interventional
samples per target. GPT-6-Astra and GPT-6-Luna share the GPT-6 column.
The Qwen headings give parameter counts. Read each model's column for the 31-graph comparisons in RQ1
and RQ2. RQ5 uses the GPT-6 column wherever the prompt fits.
Cat. and Cont. denote categorical and continuous graphs.}
\label{tab:inventory}
\begin{tabular*}{\linewidth}{@{\extracolsep{\fill}}lrrlrrrrrr@{}}
\toprule
\multicolumn{4}{@{}l}{Reference graph} & GPT-6 & \multicolumn{5}{c}{Open-weight LLMs} \\
\cmidrule(r){1-4}\cmidrule(lr){5-5}\cmidrule(l){6-10}
Name & Nodes & Edges & Type & Both & Qwen-4B & Qwen-27B & Qwen-80B & gpt-oss & Skywork \\
\midrule
Cancer & 5 & 4 & Cat. & $(500,32)$ & $(500,32)$ & $(500,32)$ & $(500,32)$ & $(500,32)$ & $(500,32)$ \\
Earthquake & 5 & 4 & Cat. & $(500,32)$ & $(500,32)$ & $(500,32)$ & $(500,32)$ & $(500,32)$ & $(500,32)$ \\
Survey & 6 & 6 & Cat. & $(500,32)$ & $(500,32)$ & $(500,32)$ & $(500,32)$ & $(500,32)$ & $(500,32)$ \\
Healthcare & 7 & 9 & Mixed & $(500,32)$ & $(500,32)$ & $(500,32)$ & $(500,32)$ & $(500,32)$ & $(500,32)$ \\
Asia & 8 & 8 & Cat. & $(500,32)$ & $(500,32)$ & $(500,32)$ & $(500,32)$ & $(500,32)$ & $(500,32)$ \\
Sachs & 11 & 17 & Cat. & $(500,32)$ & $(500,32)$ & $(500,32)$ & $(500,32)$ & $(500,32)$ & $(500,32)$ \\
Sangiovese & 15 & 55 & Mixed & $(500,32)$ & $(420,26)$ & $(420,26)$ & $(420,26)$ & $(393,24)$ & $(178,11)$ \\
\midrule
Child & 20 & 25 & Cat. & $(500,32)$ & $(500,32)$ & $(500,32)$ & $(500,32)$ & $(500,32)$ & $(500,32)$ \\
Mehra-original & 24 & 71 & Mixed & $(500,32)$ & $(281,18)$ & $(304,17)$ & $(281,18)$ & $(259,16)$ & $(132,7)$ \\
Insurance & 27 & 52 & Cat. & $(500,32)$ & $(500,32)$ & $(500,32)$ & $(500,32)$ & $(500,32)$ & $(500,32)$ \\
Water & 32 & 66 & Cat. & $(500,32)$ & $(500,32)$ & $(500,32)$ & $(500,32)$ & $(499,31)$ & $(492,31)$ \\
Mildew & 35 & 46 & Cat. & $(500,32)$ & $(500,32)$ & $(500,32)$ & $(500,32)$ & $(434,25)$ & $(377,23)$ \\
Alarm & 37 & 46 & Cat. & $(500,32)$ & $(500,32)$ & $(500,32)$ & $(500,32)$ & $(412,24)$ & $(412,24)$ \\
MAGIC-NIAB & 44 & 66 & Cont. & $(500,32)$ & $(93,4)$ & $(93,4)$ & $(93,4)$ & $(70,4)$ & $(68,1)$ \\
Ecoli70 & 46 & 70 & Cont. & $(500,32)$ & $(76,4)$ & $(76,4)$ & $(76,4)$ & $(97,3)$ & $(62,1)$ \\
Barley & 48 & 84 & Cat. & $(500,32)$ & $(500,32)$ & $(500,32)$ & $(500,32)$ & $(262,15)$ & $(244,15)$ \\
Hailfinder & 56 & 66 & Cat. & $(500,32)$ & $(445,28)$ & $(444,28)$ & $(445,28)$ & $(231,11)$ & $(228,11)$ \\
MAGIC-IRRI & 64 & 102 & Cont. & $(500,32)$ & $(55,2)$ & $(54,2)$ & $(55,2)$ & $(38,2)$ & $(11,1)$ \\
Hepar2 & 70 & 123 & Cat. & $(500,32)$ & $(354,18)$ & $(354,18)$ & $(354,18)$ & $(188,7)$ & $(188,7)$ \\
Win95pts & 76 & 112 & Cat. & $(500,32)$ & $(266,16)$ & $(266,16)$ & $(266,16)$ & $(164,6)$ & $(164,6)$ \\
\midrule
ARTH150 & 107 & 150 & Cont. & $(0,16)$ & $(7,1)$ & $(7,1)$ & $(7,1)$ & $(106,0)$ & $(46,0)$ \\
Pathfinder & 109 & 195 & Cat. & $(500,32)$ & $(147,8)$ & $(147,8)$ & $(147,8)$ & $(98,3)$ & $(94,3)$ \\
Munin1 & 186 & 273 & Cat. & $(600,8)$ & $(194,2)$ & $(194,2)$ & $(194,2)$ & $(37,1)$ & $(33,1)$ \\
Andes & 223 & 338 & Cat. & $(0,8)$ & $(43,2)$ & $(43,2)$ & $(43,2)$ & $(199,0)$ & $(196,0)$ \\
Diabetes & 413 & 602 & Cat. & $(0,2)$ & $(192,0)$ & $(192,0)$ & $(192,0)$ & $(53,0)$ & $(46,0)$ \\
Pigs & 441 & 592 & Cat. & $(0,2)$ & $(220,0)$ & $(220,0)$ & $(220,0)$ & $(88,0)$ & $(71,0)$ \\
Link & 724 & 1125 & Cat. & $(500,0)$ & $(131,0)$ & $(131,0)$ & $(131,0)$ & $(43,0)$ & $(40,0)$ \\
Munin2 & 1003 & 1244 & Cat. & $(300,0)$ & $(72,0)$ & $(72,0)$ & $(72,0)$ & $(8,0)$ & $(7,0)$ \\
Munin4 & 1038 & 1388 & Cat. & $(300,0)$ & $(68,0)$ & $(68,0)$ & $(68,0)$ & $(6,0)$ & $(6,0)$ \\
Munin (full) & 1041 & 1397 & Cat. & $(300,0)$ & $(68,0)$ & $(68,0)$ & $(68,0)$ & $(6,0)$ & $(6,0)$ \\
Munin3 & 1041 & 1306 & Cat. & $(300,0)$ & $(68,0)$ & $(68,0)$ & $(68,0)$ & $(6,0)$ & $(6,0)$ \\
\bottomrule
\end{tabular*}

\end{table}

For a budget $(N,M)$, we draw $N$ observational samples and
$M$ samples per intervention target. Each of the $d$ variables serves
as a separate target, giving $dM$ interventional samples. We replace
only the target's mechanism and identify the target in the prompt.
The predictor never receives the reference graph.

\begin{table}[!htbp]
\centering
\caption{Notation for hybrid causal discovery and its evaluation.}
\label{tab:notation}
\begin{tabular}{@{}ll@{}}
\toprule
Symbol & Meaning \\
\midrule
$G=(V,E)$ & Reference causal graph with variables $V$ and directed edges $E$ \\
$d, X_i$ & Number of variables and the variable at node $i$ \\
$S, s_i$ & Supplied semantic information and the names, state labels, or descriptions of variable $i$ \\
$\Dobs$ & Observational samples \\
$\mathcal I,\Dint^{(j)}$ & Set of intervention targets and samples from targeting $j$ \\
$q_j$ & Distribution used to redraw $X_j$ when $j$ is targeted \\
$\Dint$ & Collection of interventional datasets, indexed by target \\
$(N,M)$ & Observational rows and interventional rows per target \\
$\mathcal A,\widehat G$ & Discovery method and the graph it predicts \\
\bottomrule
\end{tabular}
\end{table}

\Needspace{8\baselineskip}
\subsection{Assumptions and population identifiability}
\label{app:identifiability}

The identification results in \Cref{sec:problem} assume an
acyclic graph, no hidden confounders, and no selection bias.
In each regime, we assume the joint density or mass function is positive
on the product of the variables' supports and satisfies the causal Markov
and faithfulness conditions for its graph. For an intervened variable,
the support is that of its replacement distribution.
Then the conditional independences in the distribution coincide with
those implied by the graph. Observational data identify a Markov
equivalence class~\citep{peters2017elements}.

Separate randomized interventions on every variable identify
the full DAG even without observational data. For an edge $i\to j$,
randomizing $i$ preserves the adjacency, whereas randomizing $j$
removes it. Comparing the two regimes identifies the direction.
Depending on the graph, fewer targets may suffice~\citep{eberhardt2007interventions,hauser2012gies}.
These are population results. We do not verify positivity or faithfulness
for each simulated instance.

\paragraph{Scoring observational data alone.}
We score directed edges against the full generating DAG
when $N>0$ and $M=0$, including the observational arm in
\Cref{tab:intervention-gains} and the model-specific cases in
\Cref{tab:inventory}. This can penalize a model for choosing
a different DAG in the same Markov equivalence class, even when the
observations cannot distinguish the two.

\FloatBarrier
\section{Prompt conditions and evaluation settings}
\label{app:protocols}

We describe the inference settings, illustrate the prompts,
and explain how context limits determine the sample budget for each graph.

\subsection{Models and inference settings}

Each prediction uses one model response without external tools.
We collect three responses per feasible prompt and give each graph equal
weight (\Cref{sec:reliability}).

\paragraph{Proprietary models.}
We set \texttt{reasoning.effort} to \texttt{low} for both
proprietary LLMs throughout the evaluation, with a context window of
1,050,000 tokens. The API returned the requested model identifiers
\texttt{gpt-6-astra} and \texttt{gpt-6-luna} without dated snapshots.
For each model, we collect 93 responses per condition across 31 graphs
for \texttt{names-only}, \texttt{metadata-only}, \texttt{metadata+tables},
and HC-BIC revision. Above 76 variables, we accept strings as edge
endpoints and check them locally against the variable list.

\paragraph{Output limits.}
For both models, we cap output at 12,288 tokens on the 20
graphs with at most 76 variables. The caps are 14,336 for ARTH150 and
Pathfinder, 24,576 for Munin1, 28,672 for Andes, 53,248 for Diabetes,
57,344 for Pigs, 93,184 for Link, and 128,000 for Munin (full) and
Munin2--4. RQ6 retains these caps. The five-graph label study (RQ3)
uses 12,288 tokens, while the intervention study in
\Cref{tab:intervention-gains} and the graph edits in RQ4 use 32,768.

\paragraph{Open-weight models.}
We serve the five checkpoints in \Cref{sec:experiments} with
vLLM, fixing each model's tokenizer, chat template, sampling parameters,
and default reasoning settings. The three Qwen models have 262,144-token
windows and gpt-oss and Skywork have 131,072-token windows. Reserving
32,768 tokens for reasoning and output leaves 229,376 and 98,304 input
tokens, respectively.

The timeout is 1,800 seconds for direct
\texttt{metadata+tables} requests at GPT-6-Astra's budgets and 7,200
seconds for the additional RQ1 requests at reduced open-weight budgets
and for other conditions. We score the first
three scheduled responses and retry only infrastructure failures that
yield no response, keeping the seed and settings fixed. We count
format-invalid responses as empty graphs (Appendix~\ref{app:scoring}).
\Cref{tab:openweight} excludes runs with alternative inference settings.

\subsection{Controlled comparisons}
\label{app:controlled-comparisons}

\paragraph{Sample availability.}
The \texttt{names-only} prompt supplies the ordered variable
names. The \texttt{metadata-only} and \texttt{metadata+tables} conditions
share the variable definitions and output schema. For the proprietary
models, the metadata-only system message makes sample availability
conditional on the presence of data arrays. An additional
\texttt{evidence\_availability} field instructs the model to rely on names,
state definitions, and permitted domain knowledge in the absence of samples.

\paragraph{Collection dates and model stability.}
For the 31-graph benchmark, we collected proprietary
\texttt{metadata+tables} responses in October and November 2026 and
\texttt{metadata-only} responses on December 11 (21 full-budget graphs)
and December 13 (ten reduced-budget graphs). The difference in recovery
may therefore reflect changes in model behavior over time as well as
sample availability and prompt wording.

To check for changes over time, we repeated identical
metadata-only requests on six graphs. Mean directed-edge $F_1$ changed
by $+1.07$ percentage points for GPT-6-Astra and $+3.79$ for
GPT-6-Luna. This check does not estimate drift for prompts with sample rows.

\paragraph{Variable and state labels.}
We replace variable names and state labels with neutral
identifiers while preserving the samples, column order, instructions,
and model settings. We map predictions back to the original variables
before scoring. For RQ3, we reuse the proprietary models' metadata-only
responses with original labels and collect three responses per graph
and model with anonymous labels.

\subsection{Prompt examples}
\label{app:evidence-examples}

The simplified examples below illustrate how we add metadata and samples.
Five fields describe how to interpret the data.

\begin{center}
\small
\begin{tabular}{@{}p{.21\linewidth}p{.75\linewidth}@{}}
\toprule
Field & Meaning and example \\
\midrule
Variable types & Variables can be categorical or continuous. For example,
\texttt{Smoking} is categorical. \\
State labels & The possible categorical values; e.g.,
\texttt{Smoking}: \texttt{["no", "yes"]}. \\
Value encodings & Codes index states (\texttt{0} for \texttt{no}, \texttt{1} for \texttt{yes}).
Continuous values are measurements. \\
Intervention design & The target, its assignment rule, and the mechanisms
held fixed. For example, we randomize \texttt{Smoking} uniformly and
preserve the mechanism for \texttt{Cough}. \\
Causal assumptions & Acyclicity, the causal Markov property, and causal
sufficiency (no hidden common causes). Faithfulness is not guaranteed. \\
\bottomrule
\end{tabular}
\end{center}

The example uses two binary variables, two observational
rows, and one sample row per intervention target, so $(N,M)=(2,1)$. Columns
follow the order in \texttt{nodes}. Categorical values index the state
list starting at zero. We omit the shared instructions and output schema.

\paragraph{\texttt{names-only}.}
The prompt gives only the ordered variable names.
{\small
\begin{verbatim}
{"nodes": ["Smoking", "Cough"]}
\end{verbatim}
}

\Needspace{22\baselineskip}
\paragraph{\texttt{metadata-only}.}
We add only the variable schema, causal assumptions, and sampling design.
{\footnotesize
\begin{verbatim}
{
  "nodes": ["Smoking", "Cough"],
  "cardinalities": {"Smoking": 2, "Cough": 2},
  "variable_types": {"Smoking": "categorical", "Cough": "categorical"},
  "states": {"Smoking": ["no", "yes"], "Cough": ["absent", "present"]},
  "metadata": {
    "assumptions": {
      "acyclicity": true, "causal_markov": true,
      "causal_sufficiency": true, "selection": false,
      "faithfulness": "not guaranteed", "interventions": true
    },
    "intervention_policy": {
      "type": "randomized perfect single-target intervention",
      "target_known": true, "assignment": "uniform over target states",
      "columns": "same order as nodes", "other_mechanisms": "unchanged",
      "regimes_pooled": false
    }
  },
  "sample_counts": {
    "observational": 2, "interventional": {"Smoking": 1, "Cough": 1}
  }
}
\end{verbatim}
}
Sample counts specify the design without revealing values.

\begin{samepage}
\paragraph{\texttt{metadata+tables} (direct).}
We add two fields to the metadata for observational and
interventional samples.
{\small
\begin{verbatim}
"data": [[0, 0], [1, 1]],
"interventions": {"Smoking": [[1, 0]], "Cough": [[0, 1]]}
\end{verbatim}
}
\end{samepage}
Each intervention key names the randomized target. Each sample row contains
both variables. For example, \texttt{"Smoking": [[1, 0]]} records
\texttt{Smoking=yes} and \texttt{Cough=absent} under an intervention on
\texttt{Smoking}.

\paragraph{Anonymous labels.}
We replace \texttt{Smoking} and \texttt{Cough} throughout the
prompt with \texttt{V001} and \texttt{V002}. Each variable's state labels
become \texttt{["S001", "S002"]}.
{\small
\begin{verbatim}
"nodes": ["V001", "V002"],
"states": {"V001": ["S001", "S002"], "V002": ["S001", "S002"]},
"data": [[0, 0], [1, 1]],
"interventions": {"V001": [[1, 0]], "V002": [[0, 1]]}
\end{verbatim}
}
The variable types, state counts, and sampling design stay fixed.
Each intervention target uses the same identifier as its table column.

\paragraph{Revision from an HC-BIC graph.}
We supply the HC-BIC estimate as an additional field, for example
\texttt{"initial\_graph": \{"directed\_edges": [["Smoking", "Cough"]], ...\}}.
The omitted fields describe the search and its limits.
The edge illustrates the format and was not inferred from the four samples.

\subsection{Numerical preprocessing and graph edits}
\label{app:study-settings}

\paragraph{Intervention ranges.}
For ARTH150, Ecoli70, MAGIC-IRRI, MAGIC-NIAB, Mehra, Sangiovese,
and Healthcare, we calibrate intervention ranges using a larger
observational sample. Before rounding, the bounds are
$\mu\pm\sqrt{3}\sigma$, where $\mu$ and $\sigma$ are the source sample
mean and standard deviation. The bounds thus convey location and scale
even when the prompt omits those statistics. Some proprietary prompts
also include the statistics explicitly. We keep this information fixed
within each \texttt{metadata-only} and \texttt{metadata+tables} pair
to measure what the sample rows add.

\paragraph{Continuous values.}
On Ecoli70, MAGIC-IRRI, MAGIC-NIAB, and ARTH150, proprietary
prompts round continuous values to four decimal places. Open-weight
prompts retain source precision. At $(500,32)$, GIES uses the rounded
values on the first three graphs. On ARTH150, both proprietary LLMs use
$(0,16)$. The open-weight budgets differ (\Cref{tab:inventory}).
For the matched-sample comparison in RQ1, we refit HC-BIC on the values
shown to GPT-6-Astra. For RQ5, we score the initializer the model actually
receives, fitted before rounding on Ecoli70, MAGIC-IRRI, and MAGIC-NIAB.

\paragraph{Edited graphs.}
We use a 1,050,000-token context window, reserve 32,768 tokens
for output, and set a 1,200-second timeout. The system message identifies
the system as synthetic (Appendix~\ref{app:changed}) without revealing
the graph, the edits, or which version generated the samples.
Anonymous prompts relabel variables, states,
columns, and intervention targets consistently. Numerical values stay
fixed, with continuous entries rounded to four decimal places.

\subsection{Context limits and sample budgets}

For the raw serialization, a first-order model of the input length
$T_{\mathrm{input}}$, in tokens, is
\begin{equation}
T_{\mathrm{input}}\approx T_{\mathrm{instructions}}+T_{\mathrm{metadata}}
+\alpha\left(dN+d^2M\right)+T_{\mathrm{delimiters}}.
\label{eq:token-count}
\end{equation}
Here $T_{\mathrm{instructions}}$, $T_{\mathrm{metadata}}$, and
$T_{\mathrm{delimiters}}$ are the tokens spent on task instructions, variable
metadata, and table delimiters. As in \Cref{sec:design-inputs}, $d$ is the
number of variables, $N$ the number of observational rows, and $M$ the number
of interventional rows per target, so $dN+d^2M$ counts the displayed values
and $\alpha$ is the average number of tokens per value.
The tokenizer, values, and numerical precision affect $\alpha$.
\Cref{eq:token-count} estimates scaling. To check fit, we count
tokens in the full request, including the schema, and reserve output space. For the proprietary
models, we consider powers of two for $M$ and add observations in steps
of 100 when the full prompt exceeds the context window. For open-weight
models in RQ1 and RQ2, we search over integer sample counts with each model's
tokenizer (Appendix~\ref{app:allnetwork}). \Cref{tab:inventory} lists
the resulting budgets.

\section{Numerical methods and resource comparisons}
\label{app:numerical}

We describe how the four data-only methods use interventions,
which search and compute limits affect recovery, and how we match their
inputs to those of the LLMs (\Cref{tab:results-classical-inventory}).

\paragraph{Intervention-aware hill climbing.}
HC-BIC scores a candidate DAG $H$ on $d$ variables by
\[
\operatorname{BIC}(H)=\sum_{j=1}^d
\left[\ell_j(\widehat\theta_j;\operatorname{pa}_H(j))
-\frac{k_j}{2}\log n_j\right].
\]
Here $\operatorname{pa}_H(j)$ is the parent set of node $j$ in $H$.
Its conditional model has $k_j$ free parameters, and $\widehat\theta_j$
maximizes its log-likelihood $\ell_j$ over the $n_j$ sample rows in which $j$ was
not targeted. With $N$ observational rows and $M$ interventional rows per
target, intervening separately on every variable gives $n_j=N+(d-1)M$.
Starting from an empty DAG, HC-BIC greedily adds, deletes,
or reverses edges to improve the score. Each edit must preserve
acyclicity and leave every node with at most three parents. The search
stops after 200 improving edits, so the output has at most 200 edges
even on graphs with up to 1,397 reference edges. Nine large-graph fits
at $(500,32)$ and eight of their nine reduced-budget initializers reach
this limit. The reduced-budget Munin1 fit stops after 189 edits.

We fit multinomial distributions for categorical children and
linear Gaussian regressions for continuous children, with a separate
regression for each configuration of categorical parents. Categorical
children cannot have continuous parents. We reject underdetermined or
rank-deficient regressions and fits with zero residual variance. The LLM may exceed three parents when revising the fitted graph using sample tables.

\paragraph{ENCO.}
At $(500,32)$, ENCO averages 49.27\% directed-edge $F_1$
and 133.35 SHD across 26 graphs, weighting the three seeds equally
within each graph. On 22 graphs, 11 runs converged early and 55 reached
the 300-epoch limit. We score the returned edges even when they form
cycles. On Ecoli70, MAGIC-IRRI, MAGIC-NIAB, and ARTH150, all three
seeds diverged. Each receives zero $F_1$ and SHD equal to the
number of reference edges.

\paragraph{Compute costs on large graphs.}
\label{app:enco-compute}
We completed three runs on each of the eight \mbox{bnlearn}
graphs evaluated by \citet{lippe_efficient_2022}, which have up to
441 variables. On the five largest graphs (724--1,041 variables),
ENCO exceeded our compute budget for a three-seed evaluation.
We estimate the cost of reaching 300 epochs by extrapolating the
observed time per epoch on one NVIDIA H200. Across two partial runs on
Link and three on Munin4, the estimated cost per seed ranges from
226 to 443 GPU-hours on Link and 407 to 581 on Munin4. Early
convergence would reduce these costs.

\paragraph{GIES.}
We evaluate GIES and TabCausal on interventional data, as in
CausalArena~\citep{li-causalarena-2026}. In \Cref{fig:recovery-by-size,tab:rq1-recovery}, we use
multinomial GIES on the 15 categorical graphs that fit GPT-6-Astra
at $(500,32)$ and Gaussian GIES on the other 16. Gaussian GIES and TabCausal use integer-coded categories.

For the 15 categorical graphs at $(500,32)$, we ran the Python
\href{https://pypi.org/project/gies/0.0.3/}{\texttt{gies} package (v0.0.3)}
with the multinomial score defined above. Starting from an empty graph,
we repeated forward, backward and turning phases with a minimum improvement
of 0.001 and no parent or edit limits. Each variable was targeted separately,
so each interventional equivalence class contains a single DAG
\citep{hauser2012gies}. An independent search over DAGs using the same
phases reproduced every edge set. We also verified 3,397 local scores
against \texttt{pgmpy} and replayed the 638 accepted HC-BIC edits.
HC-BIC and multinomial GIES differed only on Win95pts and Pathfinder.
For Gaussian GIES, we retain the essential graph and use a fixed
seed to select a representative DAG for directed scoring. With separate
interventions on every variable, the equivalence class is a singleton. The
Gaussian likelihood treats integer state codes as measurements. This
assumption also applies to the three graphs in the 21-graph comparison
that combine discrete and continuous variables.

\begingroup
\renewcommand{\arraystretch}{1.12}
\begin{table}[!htbp]
\centering
\caption{\textbf{GPT-6-Astra has lower SHD than ENCO on 13 of 15 graphs, while GIES has lower SHD than GPT-6-Astra on all three graphs compared.} Lower is better. Each comparison uses the same $(500,32)$ samples. We average three LLM responses or ENCO seeds per graph and use one GIES fit. Reversals count once. For format-invalid responses, SHD is the number of reference edges. Bold marks the lower SHD in each row.}
\label{tab:results-classical-shd}
\small
\begin{tabular}{@{}llrr@{}}
\toprule
Graph & Reference & Reference SHD & GPT-6-Astra SHD \\
\midrule
Alarm & ENCO & 20.67 & \textbf{0.00} \\
Asia & ENCO & 5.00 & \textbf{0.00} \\
Barley & ENCO & 52.67 & \textbf{37.00} \\
Cancer & ENCO & 4.00 & \textbf{0.00} \\
Child & ENCO & 4.00 & \textbf{0.67} \\
Earthquake & ENCO & 3.33 & \textbf{0.00} \\
Hailfinder & ENCO & \textbf{19.33} & 59.67 \\
Hepar2 & ENCO & \textbf{83.33} & 106.67 \\
Insurance & ENCO & 27.00 & \textbf{2.00} \\
Mildew & ENCO & 27.33 & \textbf{6.67} \\
Pathfinder & ENCO & 199.00 & \textbf{151.00} \\
Sachs & ENCO & 2.33 & \textbf{1.33} \\
Survey & ENCO & 6.00 & \textbf{1.67} \\
Water & ENCO & 53.67 & \textbf{24.00} \\
Win95pts & ENCO & 44.00 & \textbf{21.33} \\
Ecoli70 & GIES & \textbf{12.00} & 34.00 \\
MAGIC-IRRI & GIES & \textbf{22.00} & 90.33 \\
MAGIC-NIAB & GIES & \textbf{9.00} & 59.33 \\
\bottomrule
\end{tabular}
\end{table}

\endgroup

\paragraph{TabCausal.}
We use the official implementation (commit \texttt{70d009c}) and
the released V3 checkpoint, with default per-column standardization, the
released edge threshold of 0.5, and no acyclicity projection. We use
these settings for every graph. For each sample, TabCausal receives the
value of each variable and a binary indicator of whether it was targeted.
Categorical states enter as integer codes.
We average three inference seeds per graph because TabCausal adds
random jitter to break rank ties. At adjusted budgets, we use GPT-6-Astra's
samples, rounded to four decimals on Ecoli70, MAGIC-IRRI, and MAGIC-NIAB.
TabCausal returns empty graphs on the five observational-only inputs.

For the fixed $(500,32)$ comparison, we use the frozen
reference arrays for 31 graphs. To fit Diabetes, Pigs, Link, Munin, Munin2,
Munin3, and Munin4 in GPU memory, we process independent attention
sequences in smaller batches. Each sequence retains all its elements.
This can change floating-point results. At the same seed, both
implementations predicted the same 127 edges on the full ARTH150
input. On a Diabetes subset of 511 data rows and 65 variables, they differed
on 4 of 4{,}160 possible directed edges.

\paragraph{Comparison scope.}
\Cref{fig:recovery-by-size,tab:rq1-recovery} use $(500,32)$
for data-only methods and model-specific sample budgets for LLMs.
\Cref{tab:results-classical-inventory} instead lists
graph-specific budgets for GPT-6-Astra, HC-BIC, and TabCausal across
31 graphs. It includes ENCO for categorical graphs and GIES for
continuous graphs, with larger-budget ENCO fits marked separately.
\Cref{tab:results-classical-shd} reports SHD for ENCO and GIES
on the 15 categorical and three continuous graphs with matched
$(500,32)$ inputs.

\begin{table}[!tp]
\centering
\caption{\textbf{Data-only comparisons at GPT-6-Astra's graph-specific sample budgets.} Mean directed-edge $F_1$ (\%) at the listed $(N,M)$. Bold and underlining mark the best and second-best scores. Starred ENCO scores ($\ast$) are supplementary single fits at $(5000,200)$ and are excluded from rankings. Other ENCO scores and TabCausal average three seeds. GPT-6-Astra averages three responses. HC-BIC and GIES use one fit each. HC-BIC uses the displayed precision. TabCausal treats categorical codes as continuous. Dashes mark omitted comparisons. \texttt{NE} indicates no completed ENCO score in this dataset.}
\label{tab:results-classical-inventory}
\small
\begin{tabular}{@{}llrrrrrrr@{}}
\toprule
Graph & Type & $N$ & $M$ & GPT-6-Astra & HC-BIC & ENCO & GIES & TabCausal \\
\midrule
Cancer & Cat & 500 & 32 & \textbf{100.00\%} & \underline{66.67\%} & 0.00\% & -- & 26.67\% \\
Earthquake & Cat & 500 & 32 & \textbf{100.00\%} & \textbf{100.00\%} & \underline{58.89\%} & -- & \textbf{100.00\%} \\
Survey & Cat & 500 & 32 & \textbf{87.18\%} & 0.00\% & \underline{25.26\%} & -- & 0.00\% \\
Healthcare & Mix & 500 & 32 & \textbf{96.67\%} & 77.78\% & -- & -- & \underline{80.00\%} \\
Asia & Cat & 500 & 32 & \textbf{100.00\%} & \underline{93.33\%} & 70.59\% & -- & 53.03\% \\
Sachs & Cat & 500 & 32 & \textbf{93.05\%} & 83.87\% & \underline{90.02\%} & -- & 64.16\% \\
Sangiovese & Mix & 500 & 32 & 47.95\% & \underline{59.09\%} & -- & -- & \textbf{87.73\%} \\
Child & Cat & 500 & 32 & \textbf{98.67\%} & 91.30\% & \underline{91.67\%} & -- & 63.41\% \\
Mehra-original & Mix & 500 & 32 & \textbf{66.64\%} & \underline{37.11\%} & -- & -- & 31.65\% \\
Insurance & Cat & 500 & 32 & \textbf{98.03\%} & \underline{72.73\%} & 68.38\% & -- & 52.98\% \\
Water & Cat & 500 & 32 & \textbf{77.78\%} & \underline{54.35\%} & 35.34\% & -- & 53.14\% \\
Mildew & Cat & 500 & 32 & \textbf{93.28\%} & 44.78\% & 58.99\% & -- & \underline{91.73\%} \\
Alarm & Cat & 500 & 32 & \textbf{100.00\%} & \underline{92.13\%} & 76.23\% & -- & 68.31\% \\
MAGIC-NIAB & Cont & 500 & 32 & 27.34\% & 47.76\% & -- & \textbf{91.30\%} & \underline{87.88\%} \\
Ecoli70 & Cont & 500 & 32 & 66.86\% & 87.07\% & -- & \underline{91.16\%} & \textbf{97.06\%} \\
Barley & Cat & 500 & 32 & \underline{75.91\%} & 42.86\% & 59.16\% & -- & \textbf{81.20\%} \\
Hailfinder & Cat & 500 & 32 & 55.03\% & \textbf{87.10\%} & \underline{82.18\%} & -- & 71.35\% \\
MAGIC-IRRI & Cont & 500 & 32 & 29.85\% & 50.94\% & -- & \underline{87.44\%} & \textbf{91.96\%} \\
Hepar2 & Cat & 500 & 32 & 36.60\% & \textbf{60.73\%} & \underline{50.47\%} & -- & 8.24\% \\
Win95pts & Cat & 500 & 32 & \textbf{89.74\%} & 71.55\% & 77.69\% & -- & \underline{79.93\%} \\
ARTH150 & Cont & 0 & 16 & 3.86\% & \underline{69.33\%} & -- & 65.74\% & \textbf{88.73\%} \\
Pathfinder & Cat & 500 & 32 & 27.02\% & \underline{36.01\%} & \textbf{46.82\%} & -- & 34.25\% \\
Munin1 & Cat & 600 & 8 & \textbf{94.36\%} & 62.77\% & 62.86\% & -- & \underline{71.97\%} \\
Andes & Cat & 0 & 8 & 6.01\% & \textbf{67.66\%} & 76.58\%$\ast$ & -- & \underline{57.80\%} \\
Diabetes & Cat & 0 & 2 & \textbf{97.94\%} & \underline{19.45\%} & 32.52\%$\ast$ & -- & 0.99\% \\
Pigs & Cat & 0 & 2 & 3.02\% & \underline{43.69\%} & 80.27\%$\ast$ & -- & \textbf{75.52\%} \\
Link & Cat & 500 & 0 & \textbf{42.97\%} & \underline{12.38\%} & \texttt{NE} & -- & 0.00\% \\
Munin2 & Cat & 300 & 0 & \textbf{33.22\%} & \underline{8.45\%} & \texttt{NE} & -- & 0.00\% \\
Munin4 & Cat & 300 & 0 & \textbf{12.01\%} & \underline{10.20\%} & \texttt{NE} & -- & 0.00\% \\
Munin (full) & Cat & 300 & 0 & \textbf{32.30\%} & \underline{9.39\%} & 54.63\%$\ast$ & -- & 0.00\% \\
Munin3 & Cat & 300 & 0 & \textbf{48.31\%} & \underline{10.09\%} & 56.50\%$\ast$ & -- & 0.00\% \\
\bottomrule
\end{tabular}
\end{table}

\clearpage
\section{Supplementary results by research question}
\label{app:allnetwork}

For each research question in \Cref{sec:results}, we report
the graph sets, input conditions, and supporting results. See
\Cref{tab:inventory} for sample budgets and Appendix~\ref{app:scoring}
for scoring rules and paired comparisons.

\subsection{RQ1: Graph recovery and model coverage}
\label{app:rq1}

\begin{figure}[!htbp]
\centering
\includegraphics[width=.95\linewidth]{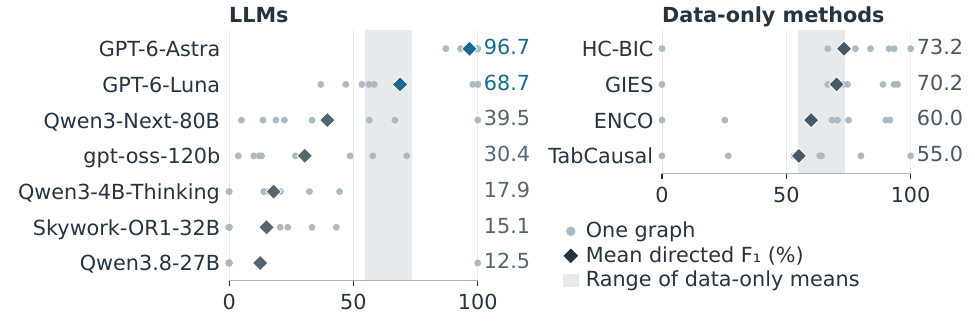}
\caption{\textbf{Only GPT-6-Astra exceeds every data-only mean on the eight
shared graphs at $(500,32)$.} Gray dots show individual graphs. Diamonds show mean directed-edge
$F_1$ across the eight shared graphs, weighted equally.
The shaded band spans the means of the data-only methods.}
\label{fig:results-classical-shared}
\end{figure}

We use two comparisons to separate performance at each
model's context limit from performance with the same sample counts.
In \Cref{fig:recovery-by-size,tab:rq1-recovery}, each LLM uses its
own column of \Cref{tab:inventory}, while data-only methods retain
$(500,32)$. In \Cref{fig:results-classical-shared}, every method receives
$(500,32)$ on the eight graphs that fit every model.

ENCO is the only method with incomplete coverage. Counting
divergent runs as zero, ENCO averages 50.67\% on seven small graphs,
47.52\% on 13 mid-sized graphs, and 51.42\% on six of 11 large graphs.
The other five exceeded the compute budget (Appendix~\ref{app:enco-compute}).

\paragraph{Model-specific sample budgets.}
We reserve 32,768 output tokens per open-weight model and measure
input length with its tokenizer (\Cref{tab:model-budgets}). If $(500,32)$ does not fit, we choose the largest $M\leq 32$ that fits
with $N=\lfloor 500M/32\rfloor$ observations. If no positive $M$ fits,
we try one intervention per target with no observations, then fall back
to observations alone. With $M$ fixed, we increase $N$ as far as the
window permits, up to 500. We take samples in their original order.
This leaves seven large graphs with observations alone for each Qwen
model and nine for gpt-oss-120b and Skywork-OR1-32B.

\begin{table}[!htbp]
\centering\small
\caption{\textbf{Each open-weight model averages below 15\% directed-edge $F_1$ across 31 graphs with model-specific budgets.}
Mean directed-edge $F_1$ (\%) by graph size and across 31 graphs.
Full and Reduced count graphs at each budget. Valid counts responses
that meet the format requirements. Invalid responses score zero.
Bold marks the highest mean in each score column.}
\label{tab:model-budgets}
\begin{tabular}{@{}lrrcrrrr@{}}
\toprule
& \multicolumn{2}{c}{Graphs} & & \multicolumn{4}{c}{Directed-edge $F_1$ (\%)} \\
\cmidrule(lr){2-3}\cmidrule(l){5-8}
Model & Full & Reduced & Valid & $d<20$ & $20\leq d<100$ & $d\geq100$ & Overall \\
\midrule
Qwen3-Next-80B & 12 & 19 & 42/93 & \textbf{46.81} & \textbf{8.27} & 0.00 & \textbf{14.04} \\
gpt-oss-120b & 8 & 23 & 44/93 & 34.94 & 4.88 & 0.00 & 9.93 \\
Qwen3-4B-Thinking & 12 & 19 & 46/93 & 19.02 & 5.69 & \textbf{0.05} & 6.70 \\
Skywork-OR1-32B & 8 & 23 & 48/93 & 13.85 & 2.01 & 0.00 & 3.97 \\
Qwen3.8-27B & 12 & 19 & 9/93 & 14.29 & 0.25 & 0.00 & 3.33 \\
\bottomrule
\end{tabular}
\end{table}

\clearpage
\subsection{RQ2: What sample rows add}
\label{app:rq2}

\begin{figure}[!htbp]
\centering
\captionsetup{font=small}
\includegraphics[width=.9\linewidth]{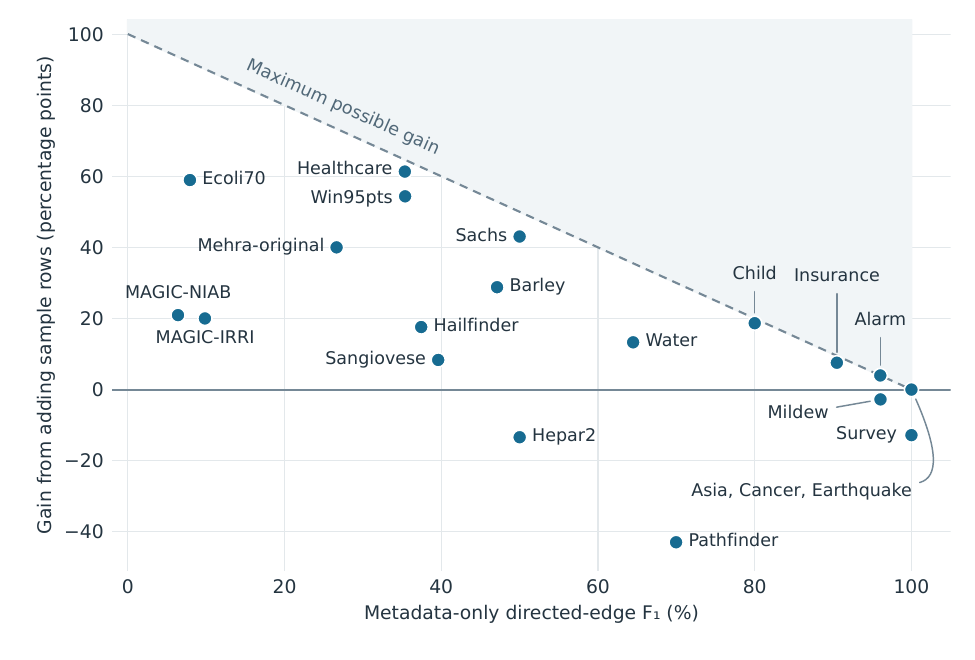}
\caption{\textbf{GPT-6-Astra's gains from sample rows vary even among
graphs with similar metadata-only scores.} Each point compares
metadata-only recovery with the change in directed-edge $F_1$ after adding
sample rows at $(500,32)$. Asia, Cancer, and Earthquake coincide at
$(100,0)$. The dashed line shows the gain needed to reach 100\% recovery.
Because the gain subtracts the metadata-only score plotted on the horizontal
axis, a downward trend can arise even without differences in how informative
the variable names are.}
\label{fig:metadata-gain}
\end{figure}

We first compare prompts on the same graphs. At $(500,32)$,
GPT-6-Astra improves both precision and recall when it receives sample
rows (\Cref{tab:results-metrics}). \Cref{fig:metadata-gain} shows how
this gain varies with the starting score. For the five-graph study
of interventions, Appendix~\ref{app:changed} gives the simulation
protocol and the definition of orientation accuracy.

\begin{table}[!ht]
\centering
\caption{\textbf{Adding samples improves both precision and recall for GPT-6-Astra.} Means (\%) at $(500,32)$ weight 21 graphs equally (three responses each). Precision and recall refer to directed edges.}
\label{tab:results-metrics}
\small
\begin{tabular}{@{}lrrrr@{}}
\toprule
Input & Directed $F_1$ & Skeleton $F_1$ & Precision & Recall \\
\midrule
Metadata only & 59.18 & 61.49 & 71.85 & 55.57 \\
Metadata + tables & 74.65 & 76.44 & 83.07 & 71.12 \\
\bottomrule
\end{tabular}
\end{table}

\paragraph{Matching sample budgets within each model.}
\label{app:openweight-inventory}
For each of 31 graphs, we compare each model's RQ1 table
prompt with its metadata-only control (\Cref{tab:rq2-matched}).
For the five open-weight models, we reuse 156 metadata-only responses
from 52 full-budget pairs. For the other 103 model--graph pairs,
we remove the observation and intervention arrays from each RQ1
request, keeping the declared counts and inference settings unchanged.
This yields 309 additional responses.

To hold sample counts fixed across models, we also compare
the eight graphs that fit every model at $(500,32)$: Asia, Cancer,
Child, Earthquake, Healthcare, Insurance, Sachs, and Survey
(\Cref{tab:openweight,tab:results-reliability}).

\begin{table}[!htbp]
\centering\small
\caption{\textbf{Adding samples improves mean recovery for four of seven LLMs at their RQ1 budgets.}
Mean directed-edge $F_1$ across 31 equally weighted graphs. Valid counts format-valid responses out of 93 per condition. Invalid responses score zero. Gains are
paired differences in percentage points before rounding.}
\label{tab:rq2-matched}
\begin{tabular}{@{}lrrrrr@{}}
\toprule
& \multicolumn{2}{c}{Metadata only} & \multicolumn{2}{c}{Metadata + tables} & \\
\cmidrule(lr){2-3}\cmidrule(lr){4-5}
Model & $F_1$ (\%) & Valid & $F_1$ (\%) & Valid & Gain (pp) \\
\midrule
GPT-6-Astra & 53.32 & 91/93 & 62.63 & 81/93 & $+9.32$ \\
GPT-6-Luna & 28.18 & 65/93 & 27.27 & 62/93 & $-0.91$ \\
Qwen3.8-27B & 15.38 & 43/93 & 3.33 & 9/93 & $-12.05$ \\
gpt-oss-120b & 9.22 & 50/93 & 9.93 & 44/93 & $+0.72$ \\
Skywork-OR1-32B & 4.53 & 47/93 & 3.97 & 48/93 & $-0.56$ \\
Qwen3-Next-80B & 6.87 & 49/93 & 14.04 & 42/93 & $+7.17$ \\
Qwen3-4B-Thinking & 0.69 & 39/93 & 6.70 & 46/93 & $+6.01$ \\
\bottomrule
\end{tabular}
\end{table}

\begin{table}[!htbp]
\centering
\caption{\textbf{Adding samples improves mean recovery for four of five open-weight models on the eight shared graphs.} Gain is the change in directed-edge $F_1$ in percentage points after adding samples at $(500,32)$. Each condition averages three responses, assigning zero to format-invalid outputs, and weights graphs equally. Bold marks the best and underlining the second-best value in each score column.}
\label{tab:openweight}
\small
\begin{tabular}{@{}lrrr@{}}
\toprule
Model & Metadata only & Metadata + tables & Mean gain (pp) \\
\midrule
Qwen3.8-27B & \textbf{38.79\%} & 12.50\% & $-26.29$ \\
gpt-oss-120b & \underline{22.23\%} & \underline{30.42\%} & $+8.19$ \\
Skywork-OR1-32B & 14.14\% & 15.07\% & $+0.93$ \\
Qwen3-Next-80B & 12.65\% & \textbf{39.50\%} & $+26.86$ \\
Qwen3-4B-Thinking & 0.41\% & 17.90\% & $+17.49$ \\
\bottomrule
\end{tabular}
\end{table}

\begin{table}[!htbp]
\centering
\caption{\textbf{On the eight shared graphs, half of the 120 open-weight responses fail the format requirements.} Each model has 24 \texttt{metadata+tables} responses at $(500,32)$. Directed $F_1$ (\%) averages all responses and assigns zero to format-invalid outputs. Valid-only $F_1$ (\%) pools format-valid responses as a diagnostic. Parseable and acyclic columns count recorded responses.}
\label{tab:results-reliability}
\small
\begin{tabular}{@{}lrrrrr@{}}
\toprule
Model & $F_1$ & Format-valid & Parseable & Acyclic & Valid-only $F_1$ \\
\midrule
GPT-6-Astra & 96.70 & 24/24 & 24 & 24 & 96.70 \\
GPT-6-Luna & 68.74 & 24/24 & 24 & 24 & 68.74 \\
Qwen3.8-27B & 12.50 & 3/24 & 3 & 3 & 100.00 \\
gpt-oss-120b & 30.42 & 17/24 & 24 & 12 & 42.94 \\
Skywork-OR1-32B & 15.07 & 12/24 & 24 & 24 & 30.14 \\
Qwen3-Next-80B & 39.50 & 16/24 & 20 & 14 & 59.25 \\
Qwen3-4B-Thinking & 17.90 & 12/24 & 24 & 17 & 35.80 \\
\bottomrule
\end{tabular}
\end{table}

\begin{figure}[!tp]
\centering
\includegraphics[width=.87\linewidth]{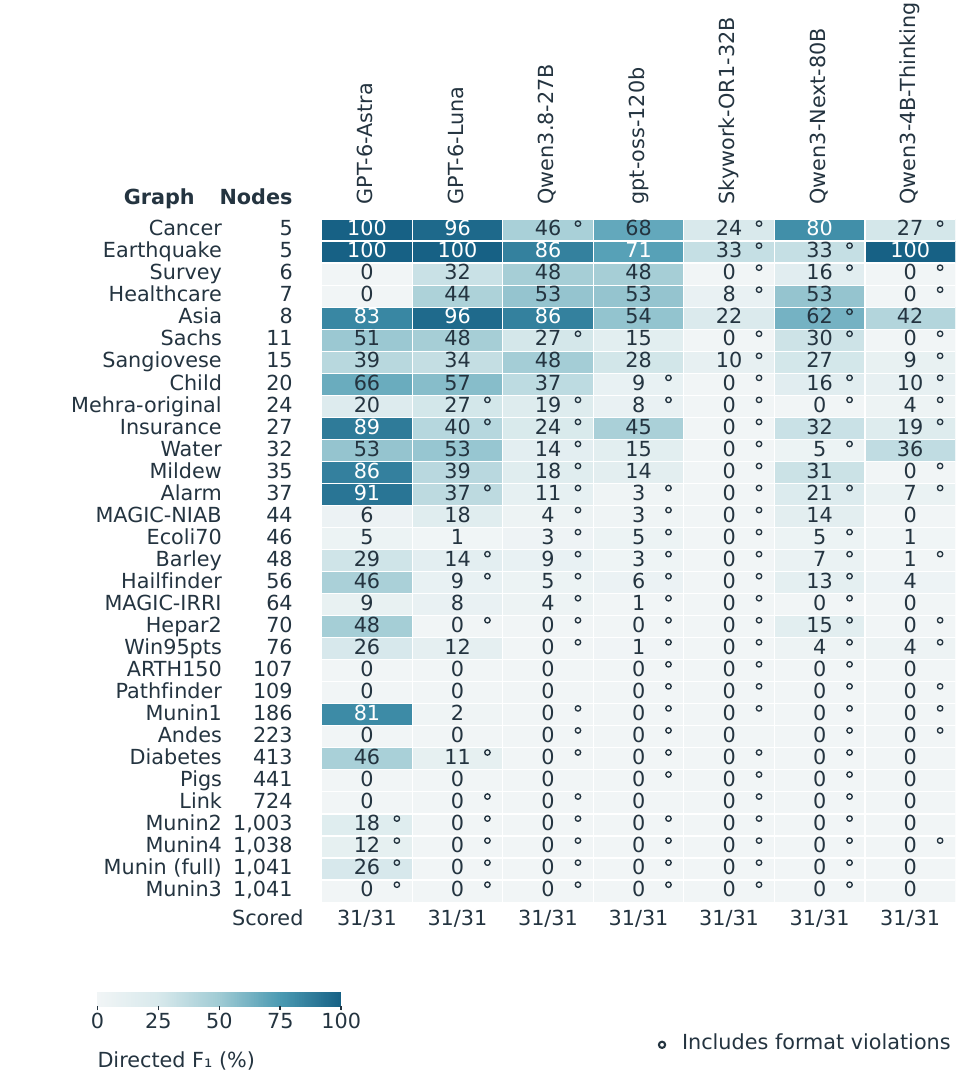}
\caption{\textbf{With variable names alone, GPT-6-Astra recovers Cancer perfectly but scores zero on Healthcare.}
Each cell shows mean directed-edge $F_1$ (\%) over three
\texttt{names-only} responses, rounded to the nearest integer.
Circles flag invalid responses, scored as zero.
The bottom row counts scored graphs.}
\label{fig:results-recovery-names}
\end{figure}

\begin{figure}[!tp]
\centering
\includegraphics[width=.87\linewidth]{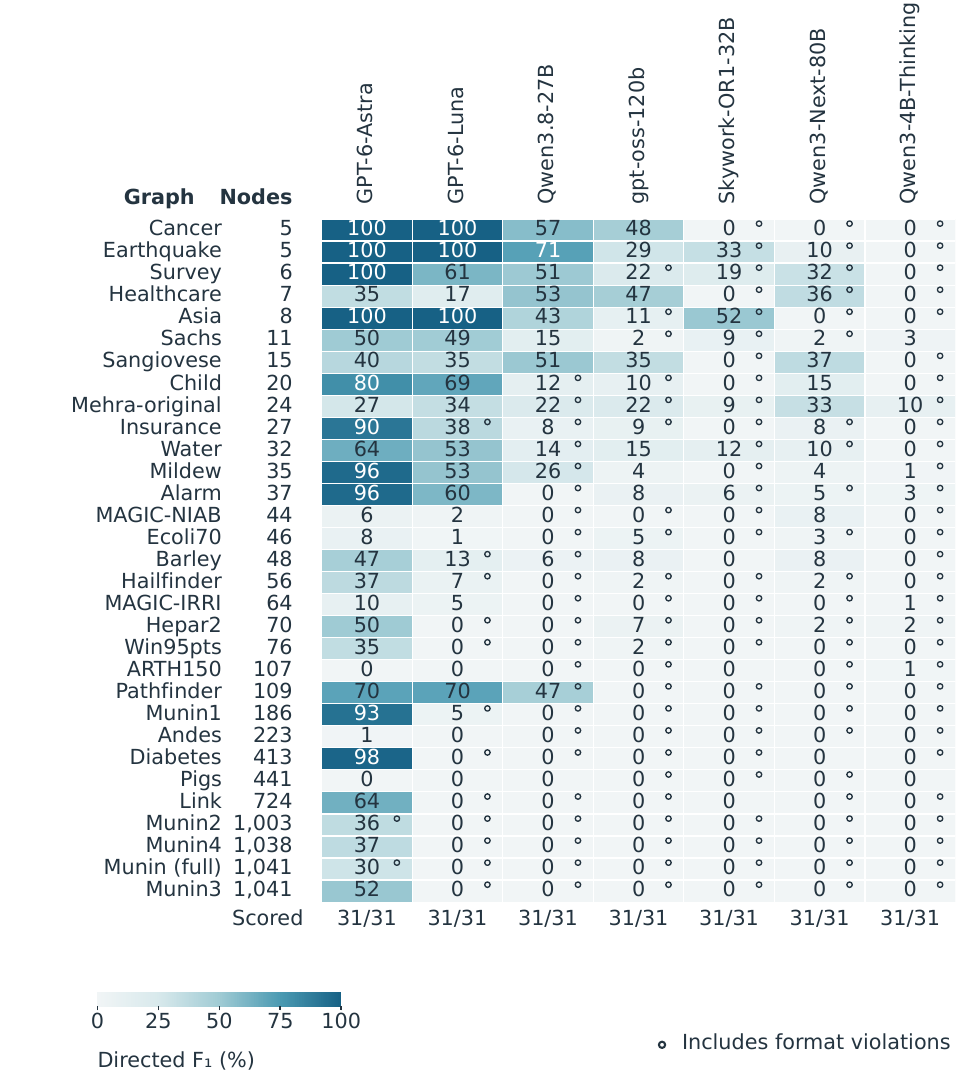}
\caption{\textbf{Both proprietary LLMs recover Asia and Cancer perfectly from metadata alone.}
The \texttt{metadata-only} prompt adds variable types, states, encodings,
intervention protocols, and causal assumptions to the names in
\Cref{fig:results-recovery-names}. Cells show mean directed-edge $F_1$
(\%) over three responses. Circles flag invalid responses, scored as zero.}
\label{fig:results-recovery-metadata}
\end{figure}

\begin{figure}[!tp]
\centering
\includegraphics[width=.87\linewidth]{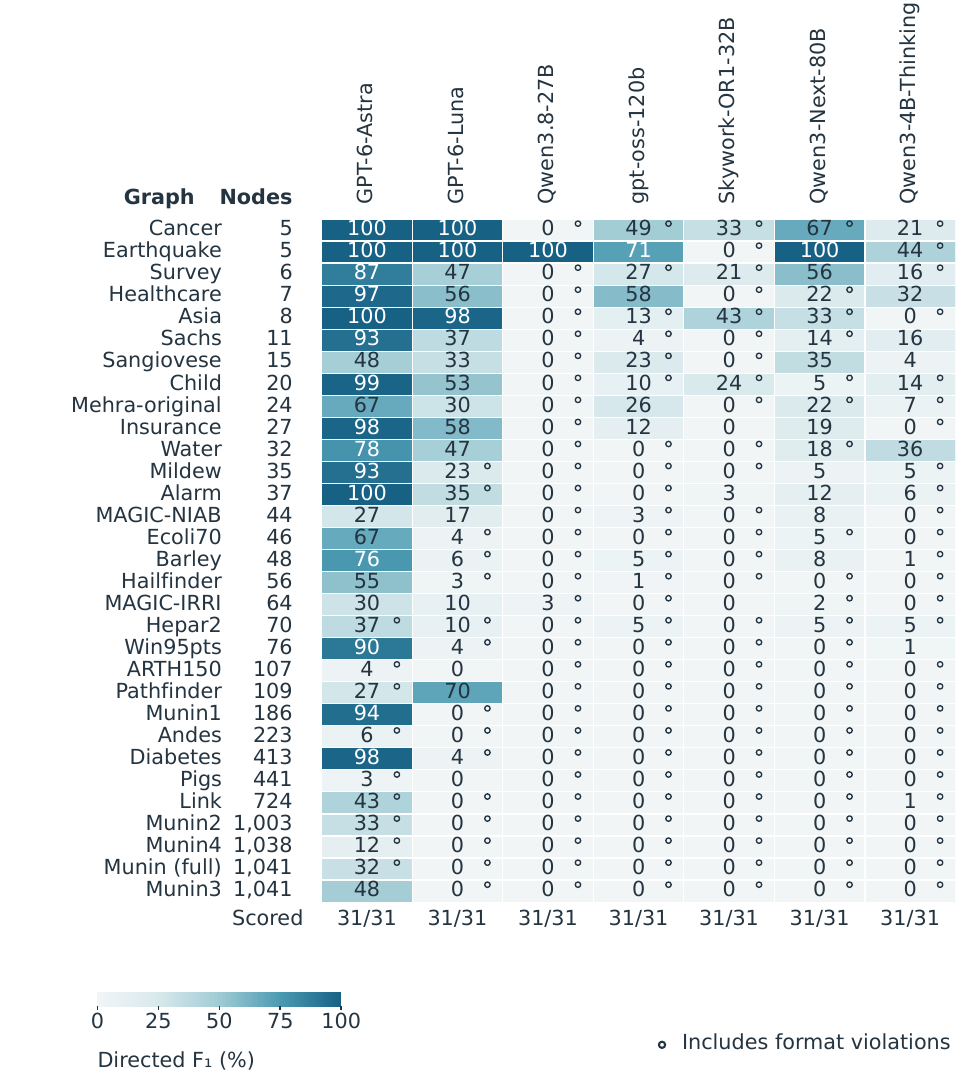}
\caption{\textbf{Model-specific budgets let every LLM process
sample tables on 31 graphs.} Cells show mean directed-edge $F_1$ (\%)
over three responses at the budgets in \Cref{tab:inventory}.
Circles mark cells with at least one invalid response, scored as zero.}
\label{fig:results-recovery-adjusted}
\end{figure}

\begin{figure}[!tp]
\centering
\includegraphics[width=.87\linewidth]{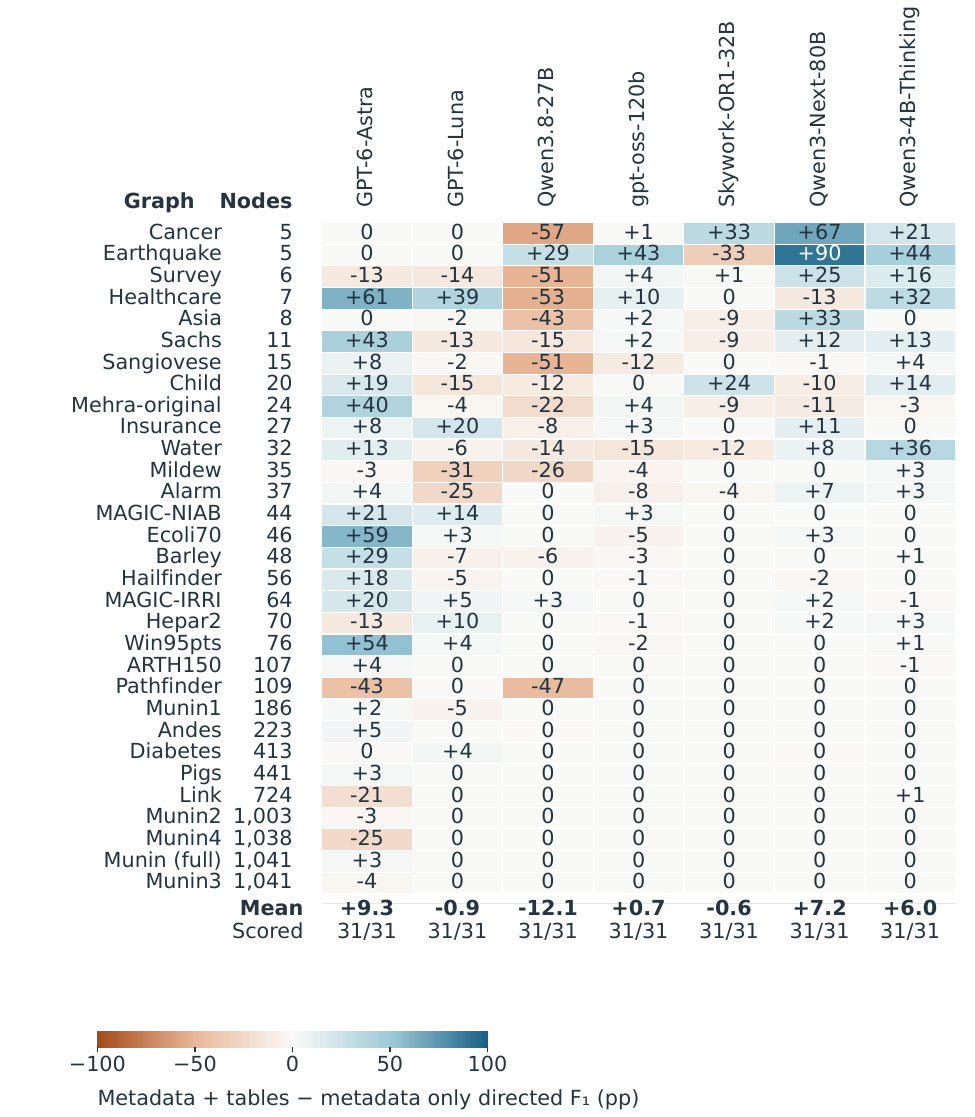}
\caption{\textbf{The same samples can help one model and hurt another. On Child, GPT-6-Astra gains 19 points and GPT-6-Luna loses 15.}
Cells show the difference in mean directed-edge $F_1$ between
\texttt{metadata+tables} and \texttt{metadata-only} prompts in percentage
points. Blue indicates a gain and orange a loss. Each condition averages
three responses, with invalid responses scored as zero. Each column covers 31 graphs at the model's RQ1
budgets (\Cref{tab:inventory}). The bottom rows give the mean change
and graph count.}
\label{fig:results-evidence-gain}
\end{figure}

\begin{figure}[!htbp]
\centering
\captionsetup{font=small}
\includegraphics[width=.9\linewidth]{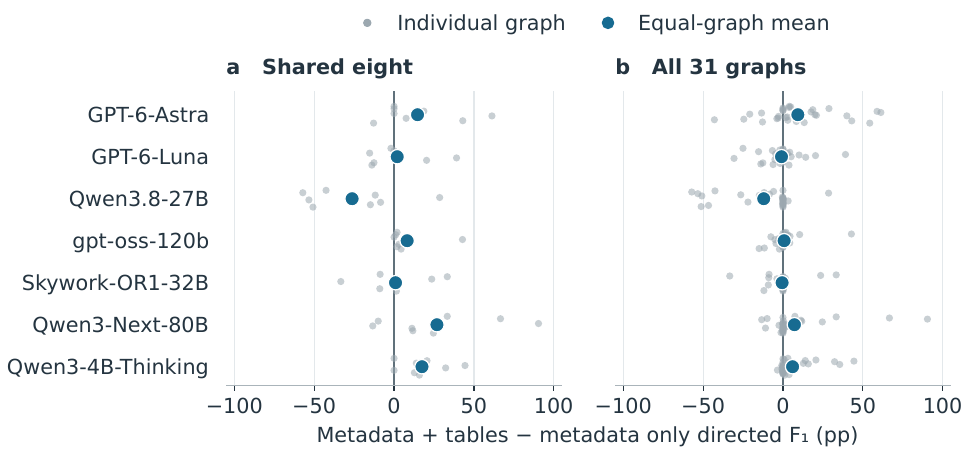}
\caption{\textbf{GPT-6-Luna gains slightly on the eight shared graphs but loses ground on average across 31 graphs.}
Gray points show changes in directed-edge $F_1$ in percentage points
when sample rows are added to metadata. Blue points average graphs
equally. Panel (a) uses the eight shared graphs at $(500,32)$.
Panel (b) uses 31 graphs at model-specific budgets
(\Cref{tab:rq2-matched}). Invalid responses score zero.}
\label{fig:results-numerical-models}
\end{figure}

\paragraph{Reading the graph-level comparisons.}
Follow a cell across
\Cref{fig:results-recovery-names,fig:results-recovery-metadata,fig:results-recovery-adjusted}
as we add metadata to names and then supply sample rows.
\Cref{fig:results-evidence-gain} isolates the second change.
\Cref{fig:results-numerical-models} compares gains on the eight
shared graphs with gains across the full suite.

\clearpage
\paragraph{Interpreting gains.}
A high metadata-only $F_1$ leaves little room for improvement. \Cref{fig:metadata-gain} shows how much of
that remaining gap GPT-6-Astra closes on each full-budget graph.

\FloatBarrier
\subsection{RQ3: Variable names and state labels}
\label{app:controlled-results}

\begin{figure}[!htbp]
\centering
\includegraphics[width=.96\linewidth]{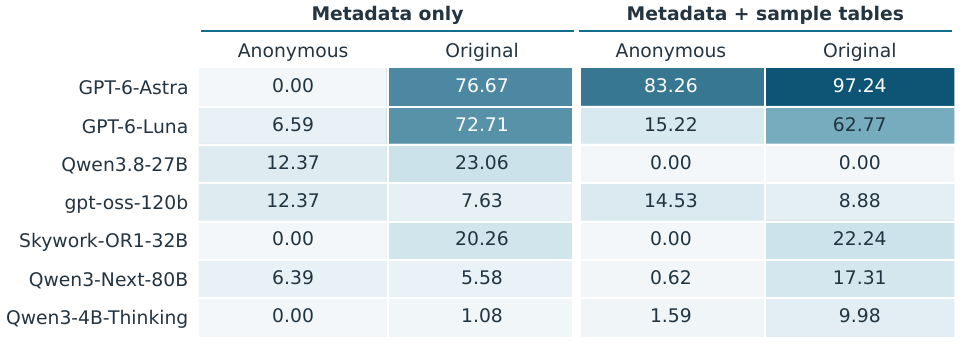}
\caption{\textbf{With tables, original labels improve mean recovery for five of seven LLMs across Asia, Sachs, and Child.}
Cells show mean directed-edge $F_1$ (\%), with darker shading for higher
scores. Each pair compares anonymous and original labels, first with
metadata alone and then with the same sample tables at $(500,32)$.}
\label{fig:shared-labels}
\end{figure}

RQ3 uses the five reference datasets at $(500,32)$.
RQ2's intervention study and RQ4 use the same five graph structures
with newly generated mechanisms and samples (Appendix~\ref{app:changed}).
Only Asia, Sachs, and Child support the four label and sample conditions
for every LLM (\Cref{fig:shared-labels}).

Restoring original labels raises GPT-6-Luna's mean skeleton
$F_1$ from 21.93\% to 55.04\% and orientation accuracy from 58.34\% to
83.07\% on the five reference datasets. We pair each of three responses
under original labels with each of three under anonymous labels. We score
orientation on true adjacencies recovered in both responses, then average
over eligible pairs within each graph and across graphs. Of 45 pairs per
model, 45 for GPT-6-Astra and 40 for GPT-6-Luna share an eligible adjacency.

\FloatBarrier
\subsection{RQ4: Changes to causal relationships}
\label{app:changed}

For Asia, Sachs, Child, Alarm, and MAGIC-NIAB, we simulate
three causal models per graph. RQ2 compares observations and interventions
on the original structures. RQ4 pairs each simulated model with an
edited version. At $(500,32)$, each proprietary LLM gives three responses per
dataset, or nine per graph version and label condition.

\paragraph{System instructions in the five-graph studies.}
For the intervention study in \Cref{tab:intervention-gains}
and the graph edits in RQ4, both LLMs received the same warning
in every condition, including metadata alone.
\begin{quote}\itshape
\textquotedblleft This is a synthetic system. Familiar identifiers do not guarantee
conventional causal relationships.\textquotedblright{}
\end{quote}
The main benchmark and RQ3 omit
this warning. With original labels and metadata alone, GPT-6-Astra
averages 29.75\% directed-edge $F_1$ in \Cref{tab:intervention-gains}
and 66.49\% in RQ3 on the same five graph structures. The warning may
discourage reliance on familiar names, but other prompt differences
prevent us from isolating its effect.

\paragraph{Paired causal models.}
We draw additive softmax mechanisms for the four categorical
graphs and linear Gaussian mechanisms for MAGIC-NIAB. We replace the
parent on approximately 10\% of edges while preserving acyclicity,
edge count, and each child's indegree. The new parent inherits the
previous parent's effect. If state counts differ, we interpolate and recenter the effects. Other parameters stay fixed.

\Needspace{6\baselineskip}
\paragraph{Paired samples.}
We draw each target's replacement value independently and uniformly
from its categorical states or, for continuous variables, from
$[-2,2]$. Each pair shares exogenous draws and intervention assignments.
Original and anonymous labels accompany identical values.
For \Cref{tab:intervention-gains}, we take observations and
interventions from the same unedited $(500,32)$ draws. Metadata stay
fixed across draws.
Each LLM gives three metadata-only responses per graph and label set.

\paragraph{Orientation accuracy.}
With anonymous labels, we pair each of GPT-6-Astra's three
observational responses with each of its three responses to the same
observations plus interventions. This gives nine pairs per causal model.
We retain true adjacencies for which both predictions specify exactly
one direction. For each prediction, we score the fraction of these
adjacencies oriented correctly. Three of 135 response pairs have no
eligible adjacency. We average over the remaining pairs within each
causal model, then equally across the 15 causal models.

\paragraph{Detecting changes.}
For each model, we compare predictions from edited samples
with predictions from the original samples and from metadata alone.
We track recovery of introduced and unchanged edges, retention of
removed edges, and spurious additions. We count a predicted directed
edge as spurious if it appears in neither the original nor the edited
graph. An empty prediction retains
no removed edges but also detects no new ones, so we report retention
alongside recall and output validity.

On edited samples at $(500,32)$, GPT-6-Astra returns 44 of 45
format-valid responses per label condition. GPT-6-Luna returns 43 of 45
with original labels and 44 of 45 with anonymous labels.

\Cref{tab:results-adaptation-classical} compares LLMs and data-only
methods on edited samples at $(500,32)$. Of 12 ENCO fits, five converge
and seven reach the epoch cap. We retain the 11 cyclic predictions.

{\captionsetup[table]{font=small,skip=4pt}\begin{table}[!htbp]
\centering
\caption{\textbf{On each edited graph, a data-only method exceeds both LLMs in whole-graph $F_1$.} Mean directed-edge $F_1$ at $(500,32)$ over three simulated systems per graph. LLMs use original labels and three responses per system. TabCausal uses three inference seeds per system. Dashes mark unavailable comparisons. Bold marks the best and underlining the second-best value in each row.}
\label{tab:results-adaptation-classical}
\small
\begin{tabular}{@{}lrrrrrr@{}}
\toprule
 & \multicolumn{4}{c}{Data-only methods} & \multicolumn{2}{c}{LLMs} \\\cmidrule(lr){2-5}\cmidrule(l){6-7}Graph & HC-BIC & ENCO & GIES & TabCausal & GPT-6-Astra & GPT-6-Luna \\
\midrule
Alarm & \textbf{87.67\%} & \underline{85.72\%} & --- & 47.34\% & 77.12\% & 42.26\% \\
Asia & \textbf{91.67\%} & 81.64\% & --- & 59.36\% & 68.94\% & \underline{87.50\%} \\
Child & \textbf{98.67\%} & \underline{84.87\%} & --- & 38.23\% & 83.54\% & 50.67\% \\
MAGIC-NIAB & --- & --- & \underline{94.09\%} & \textbf{95.17\%} & 25.17\% & 11.22\% \\
Sachs & \textbf{92.93\%} & \underline{88.76\%} & --- & 16.11\% & 69.03\% & 32.84\% \\
\bottomrule
\end{tabular}
\end{table}
}

\FloatBarrier
\subsection{RQ5: Revising a statistical estimate}
\label{app:rq5}

We compare direct prompting, the supplied HC-BIC graph, and
the revised graph at the same sample budget for each graph
(\Cref{tab:results-revision}). The supplied graph on Ecoli70, MAGIC-IRRI,
and MAGIC-NIAB was fitted before rounding. The matched comparison in
RQ1 refits HC-BIC to the displayed values.

\Cref{tab:coverage} compares the 21 full-budget graphs with
the entire suite. \Cref{tab:all31methods,tab:all31shd} report
directed-edge $F_1$ and SHD for each graph.

\begin{table}[!htbp]
\centering
\caption{\textbf{Both models gain over direct prompting on 31 graphs, but only GPT-6-Astra improves on HC-BIC on average.} Mean directed-edge $F_1$ (\%) at the GPT-6 budgets in \Cref{tab:inventory}, averaging three responses per graph and weighting graphs equally. HC-BIC scores the supplied starting graphs, including three fitted before rounding (\Cref{tab:all31methods}). Changes are in percentage points. Bold marks the best and underlining the second-best value in each row among HC-BIC, direct, and revised.}
\label{tab:results-revision}
\small
\begin{tabular}{@{}lrrrrr@{}}
\toprule
Model & HC-BIC & Direct & Revised & $\Delta$ vs. HC-BIC & $\Delta$ vs. direct \\
\midrule
GPT-6-Astra & 53.89\% & \underline{62.63\%} & \textbf{69.13\%} & +15.24 & +6.50 \\
GPT-6-Luna & \textbf{53.89\%} & 27.27\% & \underline{50.17\%} & -3.72 & +22.90 \\
\bottomrule
\end{tabular}
\end{table}

\begin{table}[!htbp]
\centering\small
\caption{\textbf{GPT-6-Astra's revisions achieve the highest mean on both the 21 full-budget graphs and the full suite.}
Mean directed-edge $F_1$ across graphs. The 31-graph column includes ten
reduced budgets. Revised adds the HC-BIC estimate to metadata and tables.
Bold and underlining mark the highest and second-highest means.}

\label{tab:coverage}
\begin{tabular}{@{}lrr@{}}
\toprule
Method & 21 graphs, $(500,32)$ & 31 graphs, graph-specific budgets \\
\midrule
GPT-6-Astra: Names only & 45.10\% & 36.43\% \\
GPT-6-Astra: Metadata only & 59.18\% & 53.32\% \\
GPT-6-Astra: Metadata + tables & \underline{74.65\%} & \underline{62.63\%} \\
GPT-6-Astra: Revised & \textbf{79.32\%} & \textbf{69.13\%} \\
\midrule
GPT-6-Luna: Names only & 36.41\% & 25.10\% \\
GPT-6-Luna: Metadata only & 41.36\% & 28.18\% \\
GPT-6-Luna: Metadata + tables & 40.05\% & 27.27\% \\
GPT-6-Luna: Revised & 65.26\% & 50.17\% \\
\midrule
Supplied HC-BIC initializer & 64.63\% & 53.89\% \\
\bottomrule
\end{tabular}

\end{table}

\FloatBarrier
\begin{table}[!htbp]
\centering\scriptsize
\setlength{\tabcolsep}{2.5pt}
\caption{\textbf{Recovery by proprietary LLMs across 31 graphs.}
Mean directed-edge $F_1$ (\%) over three responses per condition.
Names, Meta, and Meta+Tab abbreviate the three direct prompts
in \Cref{tab:coverage}. Sample budgets follow the GPT-6 column of
\Cref{tab:inventory}.
HC-BIC scores the supplied graph. $\dagger$ marks estimates fitted
before rounding. Format-invalid responses
are scored as empty graphs. \Cref{tab:valid-responses-all31,tab:results-validity-continued} report output validity.
Bold marks the best and underlining the second-best value in each
row.}
\label{tab:all31methods}
\label{tab:all31direct}
\label{tab:all31numerical}
\resizebox{\linewidth}{!}{\begin{tabular}{@{}lrrrrrrrrr@{}}
\toprule
& & \multicolumn{4}{c}{GPT-6-Astra} & \multicolumn{4}{c}{GPT-6-Luna} \\
\cmidrule(lr){3-6}\cmidrule(l){7-10}
Graph & HC-BIC & \texttt{Names} & \texttt{Meta} & \texttt{Meta+Tab} & Revised & \texttt{Names} & \texttt{Meta} & \texttt{Meta+Tab} & Revised \\
\midrule
Cancer & 66.67\% & \textbf{100.00\%} & \textbf{100.00\%} & \textbf{100.00\%} & \textbf{100.00\%} & \underline{96.30\%} & \textbf{100.00\%} & \textbf{100.00\%} & \textbf{100.00\%} \\
Earthquake & 100.00\% & 100.00\% & 100.00\% & 100.00\% & 100.00\% & 100.00\% & 100.00\% & 100.00\% & 100.00\% \\
Survey & 0.00\% & 0.00\% & \textbf{100.00\%} & \underline{87.18\%} & 54.81\% & 31.75\% & 60.83\% & 46.94\% & 61.87\% \\
Healthcare & 77.78\% & 0.00\% & 35.35\% & \underline{96.67\%} & \textbf{100.00\%} & 44.44\% & 17.17\% & 56.31\% & 77.78\% \\
Asia & 93.33\% & 83.33\% & \textbf{100.00\%} & \textbf{100.00\%} & \textbf{100.00\%} & 96.08\% & \textbf{100.00\%} & \underline{98.04\%} & \textbf{100.00\%} \\
Sachs & 83.87\% & 51.23\% & 50.00\% & \textbf{93.05\%} & \underline{88.64\%} & 47.57\% & 49.44\% & 36.86\% & 79.28\% \\
Sangiovese & \underline{59.09\%} & 39.17\% & 39.61\% & 47.95\% & \textbf{59.85\%} & 34.32\% & 35.00\% & 33.19\% & 52.09\% \\
Child & 91.30\% & 65.95\% & 80.00\% & \underline{98.67\%} & \textbf{100.00\%} & 57.36\% & 68.70\% & 53.41\% & 90.50\% \\
Mehra-original & 37.11\% & 20.12\% & 26.64\% & \textbf{66.64\%} & \underline{61.02\%} & 27.07\% & 34.10\% & 30.29\% & 39.54\% \\
Insurance & 72.73\% & 88.59\% & 90.48\% & \textbf{98.03\%} & \underline{95.29\%} & 40.08\% & 38.00\% & 58.38\% & 74.86\% \\
Water & 54.35\% & 53.33\% & \underline{64.49\%} & \textbf{77.78\%} & 64.48\% & 52.61\% & 53.33\% & 47.15\% & 54.35\% \\
Mildew & 44.78\% & 86.32\% & \textbf{96.05\%} & \underline{93.28\%} & 92.11\% & 38.83\% & 53.45\% & 22.80\% & 40.82\% \\
Alarm & 92.13\% & 91.24\% & \underline{96.03\%} & \textbf{100.00\%} & \textbf{100.00\%} & 37.11\% & 60.42\% & 35.37\% & 85.21\% \\
MAGIC-NIAB$\dagger$ & \textbf{47.76\%} & 5.56\% & 6.41\% & 27.34\% & \textbf{47.76\%} & 17.54\% & 2.47\% & 16.70\% & \underline{47.50\%} \\
Ecoli70$\dagger$ & \textbf{87.07\%} & 4.90\% & 7.93\% & \underline{66.86\%} & \textbf{87.07\%} & 0.82\% & 0.82\% & 3.61\% & \textbf{87.07\%} \\
Barley & 42.86\% & 29.14\% & 47.12\% & \textbf{75.91\%} & \underline{70.36\%} & 13.80\% & 12.70\% & 6.06\% & 12.68\% \\
Hailfinder & \underline{87.10\%} & 45.57\% & 37.44\% & 55.03\% & \textbf{94.60\%} & 8.60\% & 7.17\% & 2.56\% & \underline{87.10\%} \\
MAGIC-IRRI$\dagger$ & \underline{50.94\%} & 9.28\% & 9.84\% & 29.85\% & \textbf{51.11\%} & 7.97\% & 4.94\% & 10.07\% & \underline{50.94\%} \\
Hepar2 & \underline{60.73\%} & 47.75\% & 50.00\% & 36.60\% & \textbf{68.95\%} & 0.00\% & 0.00\% & 10.09\% & 21.02\% \\
Win95pts & 71.55\% & 25.62\% & 35.39\% & \underline{89.74\%} & \textbf{92.43\%} & 12.43\% & 0.00\% & 3.76\% & 71.63\% \\
ARTH150 & \textbf{69.33\%} & 0.00\% & 0.00\% & \underline{3.86\%} & \textbf{69.33\%} & 0.26\% & 0.00\% & 0.00\% & \textbf{69.33\%} \\
Pathfinder & 36.01\% & 0.00\% & \textbf{69.97\%} & 27.02\% & 37.15\% & 0.00\% & \textbf{69.97\%} & \underline{69.51\%} & 36.20\% \\
Munin1 & 62.77\% & 81.46\% & \underline{92.54\%} & \textbf{94.36\%} & 31.23\% & 1.75\% & 5.07\% & 0.00\% & 21.03\% \\
Andes & \textbf{67.66\%} & 0.00\% & 1.18\% & 6.01\% & \textbf{67.66\%} & 0.00\% & 0.00\% & 0.00\% & \underline{44.90\%} \\
Diabetes & 19.45\% & 45.84\% & \textbf{97.97\%} & \underline{97.94\%} & \textbf{97.97\%} & 11.40\% & 0.00\% & 4.24\% & 0.00\% \\
Pigs & \textbf{43.69\%} & 0.00\% & 0.00\% & 3.02\% & \underline{43.62\%} & 0.00\% & 0.00\% & 0.00\% & 43.29\% \\
Link & 12.38\% & 0.00\% & \textbf{63.78\%} & \underline{42.97\%} & 28.64\% & 0.00\% & 0.00\% & 0.00\% & 4.13\% \\
Munin2 & 8.45\% & 17.59\% & \underline{36.28\%} & 33.22\% & \textbf{49.00\%} & 0.00\% & 0.00\% & 0.00\% & 2.02\% \\
Munin4 & 10.20\% & 11.62\% & \textbf{36.55\%} & 12.01\% & \underline{35.87\%} & 0.00\% & 0.00\% & 0.00\% & 0.00\% \\
Munin (full) & 9.39\% & 25.60\% & \underline{29.61\%} & \textbf{32.30\%} & 22.78\% & 0.09\% & 0.00\% & 0.00\% & 0.00\% \\
Munin3 & 10.09\% & 0.00\% & \textbf{52.15\%} & \underline{48.31\%} & 31.38\% & 0.00\% & 0.00\% & 0.00\% & 0.00\% \\
\bottomrule
\end{tabular}
}
\end{table}

\begin{table}[!htbp]
\centering\scriptsize
\setlength{\tabcolsep}{2.5pt}
\caption{\textbf{Structural Hamming distance for proprietary LLMs across 31 graphs.}
Lower is better. Conditions and responses match \Cref{tab:all31methods}.
For each format-invalid response, SHD equals the number of reference
edges (Appendix~\ref{app:scoring}).
Bold marks the lowest and underlining the second-lowest SHD in
each row.}
\label{tab:all31shd}
\resizebox{\linewidth}{!}{\begin{tabular}{@{}lrrrrrrrrr@{}}
\toprule
& & \multicolumn{4}{c}{GPT-6-Astra} & \multicolumn{4}{c}{GPT-6-Luna} \\
\cmidrule(lr){3-6}\cmidrule(l){7-10}
Graph & HC-BIC & \texttt{Names} & \texttt{Meta} & \texttt{Meta+Tab} & Revised & \texttt{Names} & \texttt{Meta} & \texttt{Meta+Tab} & Revised \\
\midrule
Cancer & 2.0 & \textbf{0.0} & \textbf{0.0} & \textbf{0.0} & \textbf{0.0} & \underline{0.3} & \textbf{0.0} & \textbf{0.0} & \textbf{0.0} \\
Earthquake & 0.0 & 0.0 & 0.0 & 0.0 & 0.0 & 0.0 & 0.0 & 0.0 & 0.0 \\
Survey & 6.0 & 6.0 & \textbf{0.0} & \underline{1.7} & 4.3 & 8.7 & 7.3 & 6.7 & 6.0 \\
Healthcare & 4.0 & 9.0 & 7.3 & \underline{0.7} & \textbf{0.0} & 12.0 & 8.7 & 8.0 & 4.0 \\
Asia & 1.0 & 2.7 & \textbf{0.0} & \textbf{0.0} & \textbf{0.0} & 0.7 & \textbf{0.0} & \underline{0.3} & \textbf{0.0} \\
Sachs & 4.0 & 12.3 & 13.0 & \textbf{1.3} & \underline{2.7} & 13.0 & 12.7 & 14.3 & 5.3 \\
Sangiovese & \underline{30.0} & 45.3 & 44.0 & 38.3 & \textbf{29.7} & 49.3 & 53.0 & 53.3 & 37.3 \\
Child & 4.0 & 17.3 & 9.0 & \underline{0.7} & \textbf{0.0} & 21.0 & 15.7 & 23.7 & 4.3 \\
Mehra-original & 57.0 & 101.0 & 96.0 & \textbf{37.0} & \underline{41.0} & 92.3 & 97.7 & 95.7 & 80.0 \\
Insurance & 22.0 & 11.3 & 9.7 & \textbf{2.0} & \underline{4.7} & 44.3 & 46.7 & 41.7 & 22.3 \\
Water & 41.0 & 42.0 & 40.0 & \textbf{24.0} & \underline{34.3} & 70.0 & 42.0 & 58.0 & 41.0 \\
Mildew & 31.0 & 13.7 & \textbf{3.7} & \underline{6.7} & 7.3 & 69.3 & 49.0 & 71.0 & 40.7 \\
Alarm & 6.0 & 7.0 & \underline{3.7} & \textbf{0.0} & \textbf{0.0} & 42.0 & 33.0 & 43.7 & 12.7 \\
MAGIC-NIAB$\dagger$ & \textbf{46.0} & 68.0 & 68.0 & \underline{59.3} & \textbf{46.0} & 148.7 & 68.3 & 151.0 & \textbf{46.0} \\
Ecoli70$\dagger$ & \textbf{16.0} & 74.3 & 73.3 & \underline{34.0} & \textbf{16.0} & 73.7 & 73.0 & 101.3 & \textbf{16.0} \\
Barley & 66.0 & 90.0 & 80.3 & \textbf{37.0} & \underline{42.0} & 104.0 & 128.0 & 111.7 & 92.0 \\
Hailfinder & \underline{14.0} & 72.7 & 85.0 & 59.7 & \textbf{6.7} & 112.7 & 113.3 & 96.3 & \underline{14.0} \\
MAGIC-IRRI$\dagger$ & \textbf{69.0} & 97.7 & 97.7 & \underline{90.3} & \textbf{69.0} & 99.7 & 100.7 & 121.7 & \textbf{69.0} \\
Hepar2 & \underline{68.0} & 115.0 & 111.7 & 106.7 & \textbf{57.0} & 123.0 & 123.0 & 141.7 & 108.0 \\
Win95pts & 54.0 & 149.0 & 141.0 & \underline{21.3} & \textbf{16.0} & 168.7 & 112.0 & 135.7 & 54.3 \\
ARTH150 & \textbf{85.0} & \underline{150.0} & \underline{150.0} & 152.0 & \textbf{85.0} & 184.3 & \underline{150.0} & \underline{150.0} & \textbf{85.0} \\
Pathfinder & 227.0 & 195.0 & \textbf{91.0} & 151.0 & 223.7 & 195.7 & \textbf{91.0} & \underline{93.0} & 226.7 \\
Munin1 & 159.0 & 99.0 & \underline{42.0} & \textbf{32.0} & 193.3 & 284.3 & 282.0 & 273.0 & 235.0 \\
Andes & \textbf{165.0} & 353.0 & 336.0 & 353.7 & \textbf{165.0} & 341.7 & 344.3 & 338.0 & \underline{223.7} \\
Diabetes & 565.0 & 591.3 & \textbf{24.0} & \underline{24.3} & \textbf{24.0} & 661.7 & 602.0 & 690.7 & 602.0 \\
Pigs & \textbf{421.0} & 592.0 & 592.0 & 616.0 & \underline{421.3} & 592.0 & 592.0 & 592.0 & 423.3 \\
Link & 1130.0 & 1125.0 & \textbf{600.0} & \underline{768.3} & 955.7 & 1125.0 & 1125.0 & 1125.0 & 1126.7 \\
Munin2 & 1270.0 & 1169.3 & \underline{960.0} & 979.3 & \textbf{846.7} & 1244.0 & 1244.0 & 1244.0 & 1239.0 \\
Munin4 & 1388.0 & 1360.0 & \underline{1106.7} & 1299.3 & \textbf{1084.3} & 1388.0 & 1388.0 & 1388.0 & 1388.0 \\
Munin (full) & 1407.0 & 1230.3 & \underline{1161.3} & \textbf{1107.7} & 1208.3 & 1402.7 & 1397.0 & 1397.0 & 1397.0 \\
Munin3 & 1334.0 & 1306.0 & \textbf{864.0} & \underline{912.0} & 1039.3 & 1306.0 & 1306.0 & 1306.0 & 1306.0 \\
\bottomrule
\end{tabular}
}
\end{table}

\paragraph{Edge errors.}
For this diagnostic alone, we include any fully directed edge
set, even if the response fails other format checks. Adding a true edge
or deleting a false one corrects an error. The reverse introduces one
(\Cref{tab:revision-summary,tab:results-edits-astra,tab:results-edits-luna}).
\begin{table}[!htbp]
\centering
\caption{\textbf{Revision reduces mean edge errors relative to HC-BIC on 25 of 31 graphs for GPT-6-Astra and ten for GPT-6-Luna.} Copies reproduce HC-BIC exactly. We count errors corrected and introduced per eligible response, averaging within each graph and then across graphs. The last three columns compare mean error counts after revision with those of HC-BIC on each graph.}
\label{tab:revision-summary}
\small
\begin{tabular}{@{}lrrrrrrr@{}}
\toprule
 & \multicolumn{2}{c}{Responses} & \multicolumn{2}{c}{Mean errors} & \multicolumn{3}{c}{Graphs by error count} \\
\cmidrule(lr){2-3}\cmidrule(lr){4-5}\cmidrule(lr){6-8}
Model & Eligible & Copies & Corrected & Introduced & Fewer & Equal & More \\
\midrule
GPT-6-Astra & 89/93 & 21/89 & 93.28 & 2.02 & 25 & 5 & 1 \\
GPT-6-Luna & 87/93 & 36/87 & 23.44 & 26.68 & 10 & 9 & 12 \\
\bottomrule
\end{tabular}
\end{table}
\begin{table}[!tp]
\centering
\caption{\textbf{Directed edges in GPT-6-Astra revisions of HC-BIC.} Eligible responses specify a complete directed edge set. Unchanged counts exact copies of the supplied graph. True edges appear in the reference graph and false edges do not. Counts average over eligible responses per graph. A reversal counts as one deletion and one addition.}
\label{tab:results-edits-astra}
\small
\begin{tabular}{@{}lrrrrrrrr@{}}
\toprule
 & & & \multicolumn{2}{c}{Retained} & \multicolumn{2}{c}{Deleted} & \multicolumn{2}{c}{Added} \\
\cmidrule(lr){4-5}\cmidrule(lr){6-7}\cmidrule(lr){8-9}
Graph & Eligible & Unchanged & True & False & True & False & True & False \\
\midrule
ARTH150 & 3/3 & 3 & 113.0 & 63.0 & 0.0 & 0.0 & 0.0 & 0.0 \\
Alarm & 3/3 & 0 & 41.0 & 0.0 & 0.0 & 2.0 & 5.0 & 0.0 \\
Andes & 3/3 & 3 & 182.0 & 18.0 & 0.0 & 0.0 & 0.0 & 0.0 \\
Asia & 3/3 & 0 & 7.0 & 0.0 & 0.0 & 0.0 & 1.0 & 0.0 \\
Barley & 3/3 & 0 & 27.0 & 4.7 & 0.0 & 10.3 & 23.3 & 4.0 \\
Cancer & 3/3 & 0 & 2.0 & 0.0 & 0.0 & 0.0 & 2.0 & 0.0 \\
Child & 3/3 & 0 & 21.0 & 0.0 & 0.0 & 0.0 & 4.0 & 0.0 \\
Diabetes & 3/3 & 0 & 78.0 & 0.0 & 0.0 & 122.0 & 500.0 & 0.0 \\
Earthquake & 3/3 & 3 & 4.0 & 0.0 & 0.0 & 0.0 & 0.0 & 0.0 \\
Ecoli70 & 3/3 & 3 & 64.0 & 13.0 & 0.0 & 0.0 & 0.0 & 0.0 \\
Hailfinder & 3/3 & 0 & 53.7 & 0.3 & 0.3 & 3.7 & 7.7 & 2.0 \\
Healthcare & 3/3 & 0 & 7.0 & 0.0 & 0.0 & 2.0 & 2.0 & 0.0 \\
Hepar2 & 3/3 & 0 & 57.3 & 3.0 & 0.7 & 7.0 & 9.7 & 1.3 \\
Insurance & 3/3 & 0 & 32.0 & 0.0 & 0.0 & 4.0 & 15.3 & 0.0 \\
Link & 3/3 & 0 & 82.0 & 118.0 & 0.0 & 0.0 & 272.3 & 0.0 \\
MAGIC-IRRI & 3/3 & 2 & 54.0 & 55.3 & 0.0 & 0.7 & 0.0 & 0.0 \\
MAGIC-NIAB & 3/3 & 3 & 32.0 & 36.0 & 0.0 & 0.0 & 0.0 & 0.0 \\
Mehra-original & 3/3 & 0 & 18.0 & 5.0 & 0.0 & 3.0 & 15.7 & 0.7 \\
Mildew & 3/3 & 0 & 15.0 & 0.0 & 0.0 & 6.0 & 27.7 & 4.0 \\
Munin (full) & 2/3 & 0 & 73.0 & 3.0 & 2.0 & 122.0 & 218.0 & 5.0 \\
Munin1 & 1/3 & 0 & 145.0 & 7.0 & 0.0 & 37.0 & 107.0 & 6.0 \\
Munin2 & 3/3 & 0 & 59.0 & 4.0 & 2.0 & 135.0 & 351.3 & 9.0 \\
Munin3 & 2/3 & 0 & 75.0 & 0.5 & 1.0 & 123.5 & 332.0 & 6.5 \\
Munin4 & 3/3 & 0 & 78.0 & 5.7 & 3.0 & 113.3 & 233.0 & 7.7 \\
Pathfinder & 3/3 & 0 & 65.0 & 98.7 & 0.0 & 2.3 & 2.0 & 0.0 \\
Pigs & 3/3 & 2 & 172.7 & 27.0 & 0.3 & 0.0 & 0.0 & 0.0 \\
Sachs & 3/3 & 0 & 13.0 & 1.0 & 0.0 & 0.0 & 1.3 & 0.0 \\
Sangiovese & 3/3 & 2 & 25.7 & 6.0 & 0.3 & 1.0 & 0.7 & 0.7 \\
Survey & 3/3 & 0 & 0.0 & 0.0 & 0.0 & 1.0 & 2.7 & 1.0 \\
Water & 3/3 & 0 & 25.0 & 0.0 & 0.0 & 1.0 & 6.7 & 0.0 \\
Win95pts & 3/3 & 0 & 79.7 & 2.3 & 3.3 & 34.7 & 20.0 & 1.7 \\
\midrule
Mean & -- & -- & 54.87 & 15.21 & 0.42 & 23.60 & 69.69 & 1.60 \\
\bottomrule
\end{tabular}
\end{table}

\begin{table}[!tp]
\centering
\caption{\textbf{Directed edges in GPT-6-Luna revisions of HC-BIC.} Eligible responses specify a complete directed edge set. Unchanged counts exact copies of the supplied graph. True edges appear in the reference graph and false edges do not. Counts average over eligible responses per graph. A reversal counts as one deletion and one addition.}
\label{tab:results-edits-luna}
\small
\begin{tabular}{@{}lrrrrrrrr@{}}
\toprule
 & & & \multicolumn{2}{c}{Retained} & \multicolumn{2}{c}{Deleted} & \multicolumn{2}{c}{Added} \\
\cmidrule(lr){4-5}\cmidrule(lr){6-7}\cmidrule(lr){8-9}
Graph & Eligible & Unchanged & True & False & True & False & True & False \\
\midrule
ARTH150 & 3/3 & 3 & 113.0 & 63.0 & 0.0 & 0.0 & 0.0 & 0.0 \\
Alarm & 3/3 & 1 & 39.3 & 1.7 & 1.7 & 0.3 & 1.0 & 7.0 \\
Andes & 3/3 & 1 & 181.3 & 18.0 & 0.7 & 0.0 & 0.0 & 0.3 \\
Asia & 3/3 & 0 & 7.0 & 0.0 & 0.0 & 0.0 & 1.0 & 0.0 \\
Barley & 3/3 & 0 & 27.0 & 15.0 & 0.0 & 0.0 & 8.0 & 57.3 \\
Cancer & 3/3 & 0 & 2.0 & 0.0 & 0.0 & 0.0 & 2.0 & 0.0 \\
Child & 3/3 & 2 & 20.7 & 0.0 & 0.3 & 0.0 & 0.0 & 0.0 \\
Diabetes & 1/3 & 0 & 56.0 & 103.0 & 22.0 & 19.0 & 137.0 & 259.0 \\
Earthquake & 3/3 & 3 & 4.0 & 0.0 & 0.0 & 0.0 & 0.0 & 0.0 \\
Ecoli70 & 3/3 & 3 & 64.0 & 13.0 & 0.0 & 0.0 & 0.0 & 0.0 \\
Hailfinder & 3/3 & 3 & 54.0 & 4.0 & 0.0 & 0.0 & 0.0 & 0.0 \\
Healthcare & 3/3 & 3 & 7.0 & 2.0 & 0.0 & 0.0 & 0.0 & 0.0 \\
Hepar2 & 3/3 & 0 & 54.7 & 5.3 & 3.3 & 4.7 & 13.7 & 38.3 \\
Insurance & 3/3 & 0 & 31.7 & 2.0 & 0.3 & 2.0 & 3.0 & 4.0 \\
Link & 3/3 & 2 & 54.7 & 78.7 & 27.3 & 39.3 & 0.0 & 0.0 \\
MAGIC-IRRI & 3/3 & 3 & 54.0 & 56.0 & 0.0 & 0.0 & 0.0 & 0.0 \\
MAGIC-NIAB & 3/3 & 2 & 31.7 & 35.7 & 0.3 & 0.3 & 0.0 & 0.0 \\
Mehra-original & 3/3 & 0 & 13.3 & 3.3 & 4.7 & 4.7 & 12.7 & 34.0 \\
Mildew & 3/3 & 0 & 15.0 & 4.0 & 0.0 & 2.0 & 18.3 & 23.3 \\
Munin (full) & 2/3 & 0 & 11.5 & 11.5 & 63.5 & 113.5 & 17.0 & 40.5 \\
Munin1 & 2/3 & 0 & 143.0 & 43.5 & 2.0 & 0.5 & 3.0 & 2.0 \\
Munin2 & 3/3 & 0 & 27.3 & 43.3 & 33.7 & 95.7 & 1.7 & 4.7 \\
Munin3 & 3/3 & 0 & 23.0 & 17.7 & 53.0 & 106.3 & 4.7 & 32.3 \\
Munin4 & 1/3 & 0 & 34.0 & 17.0 & 47.0 & 102.0 & 3.0 & 45.0 \\
Pathfinder & 3/3 & 2 & 65.0 & 100.7 & 0.0 & 0.3 & 0.3 & 0.0 \\
Pigs & 3/3 & 1 & 171.0 & 26.7 & 2.0 & 0.3 & 0.0 & 0.3 \\
Sachs & 3/3 & 1 & 12.7 & 0.7 & 0.3 & 0.3 & 0.0 & 1.7 \\
Sangiovese & 3/3 & 1 & 21.7 & 5.7 & 4.3 & 1.3 & 1.7 & 5.7 \\
Survey & 3/3 & 0 & 0.0 & 0.0 & 0.0 & 1.0 & 4.7 & 4.7 \\
Water & 3/3 & 3 & 25.0 & 1.0 & 0.0 & 0.0 & 0.0 & 0.0 \\
Win95pts & 3/3 & 2 & 83.0 & 37.0 & 0.0 & 0.0 & 0.3 & 0.3 \\
\midrule
Mean & -- & -- & 46.69 & 22.88 & 8.60 & 15.92 & 7.52 & 18.08 \\
\bottomrule
\end{tabular}
\end{table}

\FloatBarrier
\subsection{RQ6: Table encodings and numerical lookup}
\label{app:representation}

In RQ6 we vary the encoding while holding the samples fixed.
We test numerical lookup on the 21 graphs that fit at $(500,32)$ and
evaluate recovery at expanded sample budgets on the remaining ten.

\paragraph{Four encodings of the same samples.}
Consider three observations of four binary variables.
The examples show the \texttt{data} field of each prompt. We encode
interventional samples separately for each target.

\begin{center}
\small
\begin{tabular}{@{}ll@{}}
\toprule
Encoding & Observational samples \\
\midrule
Raw JSON & \texttt{[[0,1,0,1],[0,1,0,1],[1,0,1,1]]} \\
Packed rows & \texttt{["0101","0101","1011"]} \\
Compact histogram & \texttt{[["0101",2],"1011"]} \\
Block dictionary & \texttt{["0","0","1"]} with dictionary \texttt{["0101","1011"]} \\
\bottomrule
\end{tabular}
\end{center}

Packed rows concatenate fixed-width fields in column order.
The histogram sorts distinct packed rows and includes a count only for
repeated rows. It preserves multiplicities but discards sample order.
The dictionary splits each sample into consecutive blocks of up to four
variables. Each block has a sorted list of distinct tuples shared across
sampling regimes. A sample concatenates the zero-based indices of its
tuples, using the code widths supplied in the prompt.

\begin{figure}[!htbp]
\centering
\includegraphics[width=.96\linewidth]{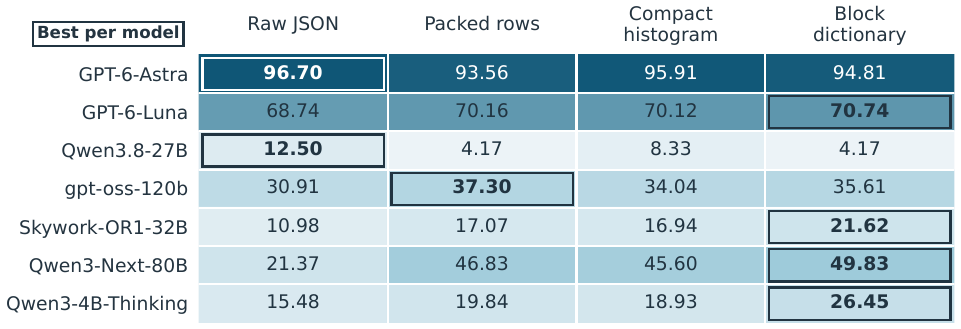}
\caption{\textbf{Four of five open-weight models improve over raw JSON with every compact encoding on the eight shared graphs at $(500,32)$.}
Darker cells indicate higher mean directed-edge $F_1$ (\%).
The outline marks each model's highest score.
Each cell averages three responses per graph and weights graphs equally.
Separate raw JSON runs for open-weight models can yield different
baselines from \Cref{fig:results-numerical}.}
\label{fig:shared-encodings}
\end{figure}

\paragraph{Looking up a continuous value.}
For example, an Ecoli70 prompt asks,
\textquotedblleft What is the numeric value of column \texttt{pspA} in observational
entry 30?\textquotedblright{} Compact formats store each continuous value as a scaled
integer minus the scaled column minimum. The packed field
\texttt{45966}, minimum $-18974$, and four decimal places give
$(45966-18974)/10^4=2.6992$, the value in raw JSON. Entry numbers
start at one. We adjust them across formats to query the same sample
values, counting each distinct histogram entry once.

For each model, graph, and encoding, three prompts each ask
for three values and three within-column comparisons. We report exact
matches on the nine value lookups. A missing or incomplete answer list
scores zero. Out of 189 lookups per encoding, GPT-6-Astra answers
189 correctly with raw JSON, 183 with packed rows, 184 with histograms,
and 161 with dictionaries. GPT-6-Luna answers 100 correctly in each of
the first three formats and 95 with dictionaries.
\Cref{tab:encoding-validity} reports format validity for the separate
graph recovery task.

\begin{table}[!htbp]
\centering\small
\renewcommand{\arraystretch}{1.12}
\caption{\textbf{Block dictionaries increase the number of valid responses for both models relative to raw JSON.}
Each model receives the same $(500,32)$ samples in every format and
returns three responses per graph. Entries give valid/total responses by data type.}
\label{tab:encoding-validity}
\begin{tabular}{@{}llrrrr@{}}
\toprule
Model & Data type & Raw JSON & Packed rows & Histogram & Dictionary \\
\midrule
GPT-6-Astra & Categorical & 42/45 & 45/45 & 44/45 & 45/45 \\
 & Mixed & 9/9 & 9/9 & 9/9 & 9/9 \\
 & Continuous & 9/9 & 9/9 & 9/9 & 9/9 \\
 & \textbf{Overall} & 60/63 & 63/63 & 62/63 & 63/63 \\
\midrule
GPT-6-Luna & Categorical & 35/45 & 37/45 & 36/45 & 41/45 \\
 & Mixed & 9/9 & 8/9 & 8/9 & 8/9 \\
 & Continuous & 8/9 & 6/9 & 8/9 & 9/9 \\
 & \textbf{Overall} & 52/63 & 51/63 & 53/63 & 58/63 \\
\bottomrule
\end{tabular}
\end{table}

\paragraph{Expanding the sample budget.}
For the ten graphs where raw JSON exceeds the context window
at $(500,32)$, we first re-encode the exact samples in the reduced
raw JSON prompts (\Cref{tab:representation-matched-adjusted}).
We then increase the total number of samples within each format's
context limit (\Cref{tab:representation-adjusted}). The mix of sample
types can change. On Munin1, for example, the budget shifts from
$(600,8)$ to $(500,32)$.

\begin{table}[!htbp]
\centering
\caption{\textbf{Each compact encoding improves GPT-6-Astra's mean recovery without adding samples.} Each format uses the
same ten reduced datasets as raw JSON. Token reduction pools input tokens over
both models and all responses. Directed-edge $F_1$ averages three responses per
graph and weights graphs equally. Format-invalid responses receive zero.}
\label{tab:representation-matched-adjusted}
\begin{tabular}{lrrr}
\toprule
& & \multicolumn{2}{c}{Directed-edge $F_1$ (\%)} \\
\cmidrule(lr){3-4}
Encoding & Token reduction (\%) & GPT-6-Astra & GPT-6-Luna \\
\midrule
Raw JSON & 0.0 & 37.40 & 0.42 \\
Packed rows & 75.1 & 41.58 & 2.11 \\
Compact histogram & 75.1 & 44.27 & 1.98 \\
Block dictionary & 77.8 & 42.35 & 0.00 \\
\bottomrule
\end{tabular}
\end{table}

\begin{table}[!htbp]
\centering
\caption{\textbf{On ten graphs, expanding compact tables adds less to GPT-6-Astra's mean $F_1$ than re-encoding alone (\Cref{tab:representation-matched-adjusted}).}
Each group gives $(N,M)$ and mean directed-edge $F_1$ (\%) for
GPT-6-Astra and GPT-6-Luna. Each score averages three responses,
with invalid outputs scored as zero.}
\label{tab:representation-adjusted}
\footnotesize
\setlength{\tabcolsep}{1.6pt}
\renewcommand{\arraystretch}{1.15}
\begin{tabular*}{\linewidth}{@{\extracolsep{\fill}}l*{4}{rrr}@{}}
\toprule
 & \multicolumn{3}{c}{Raw JSON}
 & \multicolumn{3}{c}{Packed rows}
 & \multicolumn{3}{c}{Compact histogram}
 & \multicolumn{3}{c}{Block dictionary} \\
\cmidrule(lr){2-4}\cmidrule(lr){5-7}\cmidrule(lr){8-10}\cmidrule(l){11-13}
Graph & $(N,M)$ & Astra & Luna & $(N,M)$ & Astra & Luna
 & $(N,M)$ & Astra & Luna & $(N,M)$ & Astra & Luna \\
\midrule
ARTH150 & $(0,16)$ & 3.9 & 0.0 & $(500,32)$ & 2.6 & 0.3 & $(500,32)$ & 2.6 & 0.3 & $(500,29)$ & 3.1 & 0.3 \\
Munin1 & $(600,8)$ & 94.4 & 0.0 & $(500,32)$ & 93.6 & 0.0 & $(500,32)$ & 94.6 & 0.0 & $(500,32)$ & 91.6 & 0.0 \\
Andes & $(0,8)$ & 6.0 & 0.0 & $(500,32)$ & 1.0 & 1.6 & $(500,32)$ & 7.0 & 2.5 & $(500,32)$ & 1.2 & 1.4 \\
Diabetes & $(0,2)$ & 97.9 & 4.2 & $(500,8)$ & 98.6 & 0.0 & $(500,8)$ & 98.6 & 0.0 & $(500,5)$ & 87.4 & 5.0 \\
Pigs & $(0,2)$ & 3.0 & 0.0 & $(500,12)$ & 0.2 & 0.0 & $(500,12)$ & 0.0 & 0.0 & $(500,25)$ & 3.6 & 0.0 \\
Link & $(500,0)$ & 43.0 & 0.0 & $(500,4)$ & 44.1 & 0.0 & $(500,4)$ & 49.0 & 0.0 & $(500,9)$ & 66.9 & 0.0 \\
Munin2 & $(300,0)$ & 33.2 & 0.0 & $(500,1)$ & 49.4 & 0.0 & $(500,1)$ & 77.5 & 0.0 & $(500,4)$ & 53.4 & 0.0 \\
Munin4 & $(300,0)$ & 12.0 & 0.0 & $(500,1)$ & 48.1 & 0.0 & $(500,1)$ & 51.5 & 0.0 & $(500,3)$ & 27.2 & 0.0 \\
Munin (full) & $(300,0)$ & 32.3 & 0.0 & $(500,1)$ & 40.5 & 2.9 & $(500,1)$ & 19.0 & 0.0 & $(500,3)$ & 47.7 & 0.0 \\
Munin3 & $(300,0)$ & 48.3 & 0.0 & $(500,1)$ & 73.6 & 0.0 & $(500,1)$ & 53.4 & 0.0 & $(500,3)$ & 72.4 & 0.0 \\
\midrule
Mean &  & 37.4 & 0.4 &  & 45.2 & 0.5 &  & 45.3 & 0.3 &  & 45.5 & 0.7 \\
\bottomrule
\end{tabular*}
\end{table}

\FloatBarrier
\section{Scoring, output validity, and paired comparisons}
\label{app:scoring}

We distinguish missing inputs from invalid outputs,
describe how we score each prediction, and report paired differences
across graphs.

\subsection{Scoring predictions}
A prompt that exceeds the context window produces no response
and is excluded from the corresponding comparison. A response that
violates the format requirements is scored as an empty graph, even
if some edges can be parsed. Both $F_1$ scores, introduced-edge recall,
and obsolete-edge retention are then zero. SHD equals the number of
reference edges. We apply the same empty-graph rule to divergent ENCO
runs without a prediction. We report incomplete three-seed evaluations
separately (Appendix~\ref{app:enco-compute}).

A valid response must parse, match the schema, contain no
duplicate entries, and assign a provisional direction to each unresolved
pair. We score cycles as returned. Opposite directions on the same
pair count as two directed edges and one skeleton edge. SHD counts
a reversal as one edit. Predicting both directions costs one deletion
if the variables are adjacent in the reference graph and two otherwise.

\subsection{Output validity at model-specific sample budgets}
We evaluate each LLM on 31 graphs at its RQ1 and RQ2 budgets
(\Cref{tab:inventory,tab:rq2-matched}). Excluding invalid responses
gives more weight to graphs with more valid outputs and excludes graphs
with none (\Cref{tab:results-format-scoring}). For example, with
metadata and tables, Qwen3.8-27B produces nine valid responses across
just five graphs. Its mean directed-edge $F_1$ is 34.41\% on those
responses and 3.33\% across 93 attempts.
\Cref{tab:valid-responses-all31,tab:results-validity-continued}
report validity by graph and prompt condition.

\begingroup
\setlength{\intextsep}{8pt}
\captionsetup[table]{font=small,skip=4pt}
\begin{table}[!htbp]
\centering
\caption{\textbf{Excluding invalid responses raises mean directed-edge $F_1$ for every model.} Each model receives metadata and tables at its graph-specific budgets (\Cref{tab:inventory}). The all-response mean scores invalid responses as zero. The valid-only mean pools valid responses across graphs.}
\label{tab:results-format-scoring}
\small
\begin{tabular}{@{}lrrrr@{}}
\toprule
Model & Valid responses & Graphs with $\geq 1$ valid response & All responses (\%) & Valid only (\%) \\
\midrule
GPT-6-Astra & 81/93 & 31/31 & 62.63 & 71.91 \\
GPT-6-Luna & 62/93 & 26/31 & 27.27 & 40.90 \\
Qwen3.8-27B & 9/93 & 5/31 & 3.33 & 34.41 \\
gpt-oss-120b & 44/93 & 25/31 & 9.93 & 21.00 \\
Skywork-OR1-32B & 48/93 & 25/31 & 3.97 & 7.69 \\
Qwen3-Next-80B & 42/93 & 21/31 & 14.04 & 31.08 \\
Qwen3-4B-Thinking & 46/93 & 25/31 & 6.70 & 13.54 \\
\bottomrule
\end{tabular}
\end{table}

\begin{table}[!tp]
\centering
\caption{\textbf{Output validity across 31 graphs and seven LLMs.} Cells count format-valid responses out of three for names only (Names), metadata only (Meta), and metadata with tables (Meta+Tab). Meta and Meta+Tab use matched prompts at the budgets for each model and graph (\Cref{tab:inventory}). Darker red indicates more invalid responses.}
\label{tab:results-validity}
\label{tab:valid-responses-all31}
\footnotesize
\setlength{\tabcolsep}{3pt}
\renewcommand{\arraystretch}{1.08}
\begin{tabular}{@{}l*{12}{c}@{}}
\toprule
Model & \multicolumn{3}{c}{Cancer} & \multicolumn{3}{c}{Earthquake} & \multicolumn{3}{c}{Survey} & \multicolumn{3}{c}{Healthcare} \\
\cmidrule(lr){2-4}\cmidrule(lr){5-7}\cmidrule(lr){8-10}\cmidrule(lr){11-13}
 & \texttt{Names} & \texttt{Meta} & \texttt{Meta+Tab} & \texttt{Names} & \texttt{Meta} & \texttt{Meta+Tab} & \texttt{Names} & \texttt{Meta} & \texttt{Meta+Tab} & \texttt{Names} & \texttt{Meta} & \texttt{Meta+Tab} \\
\midrule
GPT-6-Astra & 3/3 & 3/3 & 3/3 & 3/3 & 3/3 & 3/3 & 3/3 & 3/3 & 3/3 & 3/3 & 3/3 & 3/3 \\
GPT-6-Luna & 3/3 & 3/3 & 3/3 & 3/3 & 3/3 & 3/3 & 3/3 & 3/3 & 3/3 & 3/3 & 3/3 & 3/3 \\
\midrule
Qwen3.8-27B & \cellcolor{red!6}2/3 & 3/3 & \cellcolor{red!18}0/3 & 3/3 & 3/3 & 3/3 & 3/3 & 3/3 & \cellcolor{red!18}0/3 & 3/3 & 3/3 & \cellcolor{red!18}0/3 \\
gpt-oss-120b & 3/3 & 3/3 & \cellcolor{red!6}2/3 & 3/3 & 3/3 & 3/3 & 3/3 & \cellcolor{red!6}2/3 & \cellcolor{red!6}2/3 & 3/3 & 3/3 & 3/3 \\
Skywork-OR1-32B & \cellcolor{red!12}1/3 & \cellcolor{red!18}0/3 & \cellcolor{red!6}2/3 & \cellcolor{red!6}2/3 & \cellcolor{red!6}2/3 & \cellcolor{red!18}0/3 & \cellcolor{red!12}1/3 & \cellcolor{red!12}1/3 & \cellcolor{red!12}1/3 & \cellcolor{red!12}1/3 & \cellcolor{red!12}1/3 & \cellcolor{red!6}2/3 \\
Qwen3-Next-80B & 3/3 & \cellcolor{red!18}0/3 & \cellcolor{red!6}2/3 & \cellcolor{red!12}1/3 & \cellcolor{red!12}1/3 & 3/3 & \cellcolor{red!12}1/3 & \cellcolor{red!6}2/3 & 3/3 & 3/3 & \cellcolor{red!6}2/3 & \cellcolor{red!12}1/3 \\
Qwen3-4B-Thinking & \cellcolor{red!6}2/3 & \cellcolor{red!18}0/3 & \cellcolor{red!6}2/3 & 3/3 & \cellcolor{red!12}1/3 & \cellcolor{red!6}2/3 & \cellcolor{red!6}2/3 & \cellcolor{red!12}1/3 & \cellcolor{red!12}1/3 & \cellcolor{red!6}2/3 & \cellcolor{red!6}2/3 & 3/3 \\
\bottomrule
\end{tabular}
\par\medskip
\begin{tabular}{@{}l*{12}{c}@{}}
\toprule
Model & \multicolumn{3}{c}{Asia} & \multicolumn{3}{c}{Sachs} & \multicolumn{3}{c}{Sangiovese} & \multicolumn{3}{c}{Child} \\
\cmidrule(lr){2-4}\cmidrule(lr){5-7}\cmidrule(lr){8-10}\cmidrule(lr){11-13}
 & \texttt{Names} & \texttt{Meta} & \texttt{Meta+Tab} & \texttt{Names} & \texttt{Meta} & \texttt{Meta+Tab} & \texttt{Names} & \texttt{Meta} & \texttt{Meta+Tab} & \texttt{Names} & \texttt{Meta} & \texttt{Meta+Tab} \\
\midrule
GPT-6-Astra & 3/3 & 3/3 & 3/3 & 3/3 & 3/3 & 3/3 & 3/3 & 3/3 & 3/3 & 3/3 & 3/3 & 3/3 \\
GPT-6-Luna & 3/3 & 3/3 & 3/3 & 3/3 & 3/3 & 3/3 & 3/3 & 3/3 & 3/3 & 3/3 & 3/3 & 3/3 \\
\midrule
Qwen3.8-27B & 3/3 & 3/3 & \cellcolor{red!18}0/3 & \cellcolor{red!6}2/3 & 3/3 & \cellcolor{red!18}0/3 & 3/3 & 3/3 & \cellcolor{red!18}0/3 & 3/3 & \cellcolor{red!6}2/3 & \cellcolor{red!18}0/3 \\
gpt-oss-120b & 3/3 & \cellcolor{red!6}2/3 & \cellcolor{red!12}1/3 & 3/3 & \cellcolor{red!12}1/3 & \cellcolor{red!12}1/3 & 3/3 & 3/3 & \cellcolor{red!6}2/3 & \cellcolor{red!12}1/3 & \cellcolor{red!6}2/3 & \cellcolor{red!6}2/3 \\
Skywork-OR1-32B & 3/3 & \cellcolor{red!6}2/3 & \cellcolor{red!6}2/3 & \cellcolor{red!18}0/3 & \cellcolor{red!6}2/3 & \cellcolor{red!18}0/3 & \cellcolor{red!12}1/3 & \cellcolor{red!6}2/3 & \cellcolor{red!6}2/3 & \cellcolor{red!12}1/3 & \cellcolor{red!6}2/3 & \cellcolor{red!6}2/3 \\
Qwen3-Next-80B & \cellcolor{red!6}2/3 & \cellcolor{red!18}0/3 & \cellcolor{red!12}1/3 & \cellcolor{red!6}2/3 & \cellcolor{red!12}1/3 & \cellcolor{red!6}2/3 & 3/3 & 3/3 & 3/3 & \cellcolor{red!6}2/3 & 3/3 & \cellcolor{red!12}1/3 \\
Qwen3-4B-Thinking & 3/3 & \cellcolor{red!12}1/3 & \cellcolor{red!18}0/3 & \cellcolor{red!18}0/3 & 3/3 & 3/3 & \cellcolor{red!6}2/3 & \cellcolor{red!12}1/3 & 3/3 & \cellcolor{red!12}1/3 & \cellcolor{red!18}0/3 & \cellcolor{red!12}1/3 \\
\bottomrule
\end{tabular}
\par\medskip
\begin{tabular}{@{}l*{12}{c}@{}}
\toprule
Model & \multicolumn{3}{c}{Mehra-original} & \multicolumn{3}{c}{Insurance} & \multicolumn{3}{c}{Water} & \multicolumn{3}{c}{Mildew} \\
\cmidrule(lr){2-4}\cmidrule(lr){5-7}\cmidrule(lr){8-10}\cmidrule(lr){11-13}
 & \texttt{Names} & \texttt{Meta} & \texttt{Meta+Tab} & \texttt{Names} & \texttt{Meta} & \texttt{Meta+Tab} & \texttt{Names} & \texttt{Meta} & \texttt{Meta+Tab} & \texttt{Names} & \texttt{Meta} & \texttt{Meta+Tab} \\
\midrule
GPT-6-Astra & 3/3 & 3/3 & 3/3 & 3/3 & 3/3 & 3/3 & 3/3 & 3/3 & 3/3 & 3/3 & 3/3 & 3/3 \\
GPT-6-Luna & \cellcolor{red!6}2/3 & 3/3 & 3/3 & \cellcolor{red!6}2/3 & \cellcolor{red!6}2/3 & 3/3 & 3/3 & 3/3 & 3/3 & 3/3 & 3/3 & \cellcolor{red!6}2/3 \\
\midrule
Qwen3.8-27B & \cellcolor{red!6}2/3 & \cellcolor{red!6}2/3 & \cellcolor{red!18}0/3 & \cellcolor{red!6}2/3 & \cellcolor{red!12}1/3 & \cellcolor{red!18}0/3 & \cellcolor{red!12}1/3 & \cellcolor{red!12}1/3 & \cellcolor{red!18}0/3 & \cellcolor{red!6}2/3 & \cellcolor{red!6}2/3 & \cellcolor{red!18}0/3 \\
gpt-oss-120b & \cellcolor{red!12}1/3 & \cellcolor{red!6}2/3 & 3/3 & 3/3 & \cellcolor{red!6}2/3 & 3/3 & 3/3 & 3/3 & \cellcolor{red!18}0/3 & 3/3 & 3/3 & \cellcolor{red!12}1/3 \\
Skywork-OR1-32B & \cellcolor{red!18}0/3 & \cellcolor{red!12}1/3 & \cellcolor{red!6}2/3 & \cellcolor{red!18}0/3 & \cellcolor{red!12}1/3 & 3/3 & \cellcolor{red!18}0/3 & \cellcolor{red!12}1/3 & \cellcolor{red!6}2/3 & \cellcolor{red!12}1/3 & \cellcolor{red!6}2/3 & \cellcolor{red!6}2/3 \\
Qwen3-Next-80B & \cellcolor{red!18}0/3 & 3/3 & \cellcolor{red!6}2/3 & 3/3 & \cellcolor{red!6}2/3 & 3/3 & \cellcolor{red!12}1/3 & \cellcolor{red!6}2/3 & \cellcolor{red!12}1/3 & 3/3 & 3/3 & 3/3 \\
Qwen3-4B-Thinking & \cellcolor{red!12}1/3 & \cellcolor{red!6}2/3 & \cellcolor{red!6}2/3 & \cellcolor{red!6}2/3 & \cellcolor{red!18}0/3 & \cellcolor{red!18}0/3 & 3/3 & \cellcolor{red!18}0/3 & 3/3 & \cellcolor{red!18}0/3 & \cellcolor{red!6}2/3 & \cellcolor{red!12}1/3 \\
\bottomrule
\end{tabular}
\par\medskip
\begin{tabular}{@{}l*{12}{c}@{}}
\toprule
Model & \multicolumn{3}{c}{Alarm} & \multicolumn{3}{c}{MAGIC-NIAB} & \multicolumn{3}{c}{Ecoli70} & \multicolumn{3}{c}{Barley} \\
\cmidrule(lr){2-4}\cmidrule(lr){5-7}\cmidrule(lr){8-10}\cmidrule(lr){11-13}
 & \texttt{Names} & \texttt{Meta} & \texttt{Meta+Tab} & \texttt{Names} & \texttt{Meta} & \texttt{Meta+Tab} & \texttt{Names} & \texttt{Meta} & \texttt{Meta+Tab} & \texttt{Names} & \texttt{Meta} & \texttt{Meta+Tab} \\
\midrule
GPT-6-Astra & 3/3 & 3/3 & 3/3 & 3/3 & 3/3 & 3/3 & 3/3 & 3/3 & 3/3 & 3/3 & 3/3 & 3/3 \\
GPT-6-Luna & \cellcolor{red!6}2/3 & 3/3 & \cellcolor{red!6}2/3 & 3/3 & 3/3 & 3/3 & 3/3 & 3/3 & \cellcolor{red!6}2/3 & \cellcolor{red!6}2/3 & \cellcolor{red!6}2/3 & \cellcolor{red!12}1/3 \\
\midrule
Qwen3.8-27B & \cellcolor{red!12}1/3 & \cellcolor{red!18}0/3 & \cellcolor{red!18}0/3 & \cellcolor{red!6}2/3 & \cellcolor{red!18}0/3 & \cellcolor{red!18}0/3 & \cellcolor{red!6}2/3 & \cellcolor{red!18}0/3 & \cellcolor{red!18}0/3 & \cellcolor{red!12}1/3 & \cellcolor{red!12}1/3 & \cellcolor{red!18}0/3 \\
gpt-oss-120b & \cellcolor{red!12}1/3 & 3/3 & \cellcolor{red!12}1/3 & \cellcolor{red!12}1/3 & \cellcolor{red!18}0/3 & \cellcolor{red!6}2/3 & \cellcolor{red!6}2/3 & \cellcolor{red!6}2/3 & \cellcolor{red!12}1/3 & \cellcolor{red!12}1/3 & 3/3 & \cellcolor{red!6}2/3 \\
Skywork-OR1-32B & \cellcolor{red!18}0/3 & \cellcolor{red!6}2/3 & 3/3 & \cellcolor{red!12}1/3 & \cellcolor{red!12}1/3 & \cellcolor{red!6}2/3 & \cellcolor{red!12}1/3 & \cellcolor{red!18}0/3 & \cellcolor{red!6}2/3 & \cellcolor{red!6}2/3 & 3/3 & \cellcolor{red!12}1/3 \\
Qwen3-Next-80B & \cellcolor{red!6}2/3 & \cellcolor{red!6}2/3 & 3/3 & 3/3 & 3/3 & 3/3 & \cellcolor{red!6}2/3 & \cellcolor{red!12}1/3 & \cellcolor{red!6}2/3 & \cellcolor{red!6}2/3 & 3/3 & 3/3 \\
Qwen3-4B-Thinking & \cellcolor{red!12}1/3 & \cellcolor{red!6}2/3 & \cellcolor{red!6}2/3 & 3/3 & \cellcolor{red!12}1/3 & \cellcolor{red!6}2/3 & 3/3 & \cellcolor{red!12}1/3 & \cellcolor{red!6}2/3 & \cellcolor{red!6}2/3 & \cellcolor{red!12}1/3 & \cellcolor{red!6}2/3 \\
\bottomrule
\end{tabular}
\par\medskip
\end{table}

\begin{table}[!tp]
\centering
\caption{\textbf{Output validity across 31 graphs and seven LLMs (continued).} Cells count format-valid responses out of three for names only (Names), metadata only (Meta), and metadata with tables (Meta+Tab). Meta and Meta+Tab use matched prompts at the budgets for each model and graph (\Cref{tab:inventory}). Darker red indicates more invalid responses.}
\label{tab:results-validity-continued}

\footnotesize
\setlength{\tabcolsep}{3pt}
\renewcommand{\arraystretch}{1.08}
\begin{tabular}{@{}l*{12}{c}@{}}
\toprule
Model & \multicolumn{3}{c}{Hailfinder} & \multicolumn{3}{c}{MAGIC-IRRI} & \multicolumn{3}{c}{Hepar2} & \multicolumn{3}{c}{Win95pts} \\
\cmidrule(lr){2-4}\cmidrule(lr){5-7}\cmidrule(lr){8-10}\cmidrule(lr){11-13}
 & \texttt{Names} & \texttt{Meta} & \texttt{Meta+Tab} & \texttt{Names} & \texttt{Meta} & \texttt{Meta+Tab} & \texttt{Names} & \texttt{Meta} & \texttt{Meta+Tab} & \texttt{Names} & \texttt{Meta} & \texttt{Meta+Tab} \\
\midrule
GPT-6-Astra & 3/3 & 3/3 & 3/3 & 3/3 & 3/3 & 3/3 & 3/3 & 3/3 & \cellcolor{red!6}2/3 & 3/3 & 3/3 & 3/3 \\
GPT-6-Luna & \cellcolor{red!6}2/3 & \cellcolor{red!6}2/3 & \cellcolor{red!12}1/3 & 3/3 & 3/3 & 3/3 & \cellcolor{red!18}0/3 & \cellcolor{red!18}0/3 & \cellcolor{red!12}1/3 & 3/3 & \cellcolor{red!18}0/3 & \cellcolor{red!12}1/3 \\
\midrule
Qwen3.8-27B & \cellcolor{red!12}1/3 & \cellcolor{red!18}0/3 & \cellcolor{red!18}0/3 & \cellcolor{red!12}1/3 & \cellcolor{red!6}2/3 & \cellcolor{red!12}1/3 & \cellcolor{red!18}0/3 & \cellcolor{red!18}0/3 & \cellcolor{red!18}0/3 & \cellcolor{red!18}0/3 & \cellcolor{red!18}0/3 & \cellcolor{red!18}0/3 \\
gpt-oss-120b & \cellcolor{red!6}2/3 & \cellcolor{red!6}2/3 & \cellcolor{red!6}2/3 & \cellcolor{red!12}1/3 & \cellcolor{red!12}1/3 & \cellcolor{red!6}2/3 & \cellcolor{red!18}0/3 & \cellcolor{red!12}1/3 & \cellcolor{red!12}1/3 & \cellcolor{red!6}2/3 & \cellcolor{red!12}1/3 & \cellcolor{red!12}1/3 \\
Skywork-OR1-32B & \cellcolor{red!18}0/3 & \cellcolor{red!12}1/3 & \cellcolor{red!18}0/3 & \cellcolor{red!12}1/3 & \cellcolor{red!6}2/3 & 3/3 & \cellcolor{red!12}1/3 & \cellcolor{red!6}2/3 & \cellcolor{red!12}1/3 & \cellcolor{red!12}1/3 & \cellcolor{red!18}0/3 & \cellcolor{red!6}2/3 \\
Qwen3-Next-80B & \cellcolor{red!6}2/3 & \cellcolor{red!6}2/3 & \cellcolor{red!18}0/3 & \cellcolor{red!18}0/3 & \cellcolor{red!18}0/3 & \cellcolor{red!12}1/3 & \cellcolor{red!6}2/3 & \cellcolor{red!12}1/3 & \cellcolor{red!6}2/3 & \cellcolor{red!12}1/3 & \cellcolor{red!12}1/3 & \cellcolor{red!18}0/3 \\
Qwen3-4B-Thinking & 3/3 & \cellcolor{red!12}1/3 & \cellcolor{red!12}1/3 & 3/3 & \cellcolor{red!6}2/3 & \cellcolor{red!12}1/3 & \cellcolor{red!18}0/3 & \cellcolor{red!6}2/3 & \cellcolor{red!12}1/3 & \cellcolor{red!6}2/3 & \cellcolor{red!12}1/3 & 3/3 \\
\bottomrule
\end{tabular}
\par\medskip
\begin{tabular}{@{}l*{12}{c}@{}}
\toprule
Model & \multicolumn{3}{c}{ARTH150} & \multicolumn{3}{c}{Pathfinder} & \multicolumn{3}{c}{Munin1} & \multicolumn{3}{c}{Andes} \\
\cmidrule(lr){2-4}\cmidrule(lr){5-7}\cmidrule(lr){8-10}\cmidrule(lr){11-13}
 & \texttt{Names} & \texttt{Meta} & \texttt{Meta+Tab} & \texttt{Names} & \texttt{Meta} & \texttt{Meta+Tab} & \texttt{Names} & \texttt{Meta} & \texttt{Meta+Tab} & \texttt{Names} & \texttt{Meta} & \texttt{Meta+Tab} \\
\midrule
GPT-6-Astra & 3/3 & 3/3 & \cellcolor{red!12}1/3 & 3/3 & 3/3 & \cellcolor{red!12}1/3 & 3/3 & 3/3 & 3/3 & 3/3 & 3/3 & \cellcolor{red!6}2/3 \\
GPT-6-Luna & 3/3 & 3/3 & 3/3 & 3/3 & 3/3 & 3/3 & 3/3 & \cellcolor{red!12}1/3 & \cellcolor{red!18}0/3 & 3/3 & 3/3 & \cellcolor{red!6}2/3 \\
\midrule
Qwen3.8-27B & 3/3 & \cellcolor{red!6}2/3 & \cellcolor{red!6}2/3 & 3/3 & \cellcolor{red!6}2/3 & \cellcolor{red!18}0/3 & \cellcolor{red!18}0/3 & \cellcolor{red!18}0/3 & \cellcolor{red!18}0/3 & \cellcolor{red!12}1/3 & \cellcolor{red!12}1/3 & \cellcolor{red!12}1/3 \\
gpt-oss-120b & \cellcolor{red!6}2/3 & \cellcolor{red!18}0/3 & \cellcolor{red!12}1/3 & \cellcolor{red!6}2/3 & \cellcolor{red!18}0/3 & \cellcolor{red!18}0/3 & \cellcolor{red!6}2/3 & \cellcolor{red!18}0/3 & \cellcolor{red!12}1/3 & \cellcolor{red!12}1/3 & \cellcolor{red!12}1/3 & \cellcolor{red!18}0/3 \\
Skywork-OR1-32B & \cellcolor{red!6}2/3 & 3/3 & \cellcolor{red!18}0/3 & \cellcolor{red!12}1/3 & \cellcolor{red!12}1/3 & \cellcolor{red!6}2/3 & \cellcolor{red!6}2/3 & \cellcolor{red!6}2/3 & \cellcolor{red!6}2/3 & 3/3 & \cellcolor{red!6}2/3 & \cellcolor{red!6}2/3 \\
Qwen3-Next-80B & \cellcolor{red!18}0/3 & \cellcolor{red!12}1/3 & \cellcolor{red!18}0/3 & \cellcolor{red!18}0/3 & \cellcolor{red!12}1/3 & \cellcolor{red!12}1/3 & \cellcolor{red!12}1/3 & \cellcolor{red!18}0/3 & \cellcolor{red!18}0/3 & \cellcolor{red!18}0/3 & \cellcolor{red!12}1/3 & \cellcolor{red!18}0/3 \\
Qwen3-4B-Thinking & 3/3 & \cellcolor{red!6}2/3 & \cellcolor{red!6}2/3 & \cellcolor{red!6}2/3 & \cellcolor{red!12}1/3 & \cellcolor{red!6}2/3 & \cellcolor{red!12}1/3 & \cellcolor{red!6}2/3 & \cellcolor{red!6}2/3 & \cellcolor{red!12}1/3 & \cellcolor{red!12}1/3 & \cellcolor{red!18}0/3 \\
\bottomrule
\end{tabular}
\par\medskip
\begin{tabular}{@{}l*{12}{c}@{}}
\toprule
Model & \multicolumn{3}{c}{Diabetes} & \multicolumn{3}{c}{Pigs} & \multicolumn{3}{c}{Link} & \multicolumn{3}{c}{Munin2} \\
\cmidrule(lr){2-4}\cmidrule(lr){5-7}\cmidrule(lr){8-10}\cmidrule(lr){11-13}
 & \texttt{Names} & \texttt{Meta} & \texttt{Meta+Tab} & \texttt{Names} & \texttt{Meta} & \texttt{Meta+Tab} & \texttt{Names} & \texttt{Meta} & \texttt{Meta+Tab} & \texttt{Names} & \texttt{Meta} & \texttt{Meta+Tab} \\
\midrule
GPT-6-Astra & 3/3 & 3/3 & 3/3 & 3/3 & 3/3 & \cellcolor{red!6}2/3 & 3/3 & 3/3 & \cellcolor{red!6}2/3 & \cellcolor{red!6}2/3 & \cellcolor{red!6}2/3 & \cellcolor{red!6}2/3 \\
GPT-6-Luna & \cellcolor{red!6}2/3 & \cellcolor{red!18}0/3 & \cellcolor{red!12}1/3 & 3/3 & 3/3 & 3/3 & \cellcolor{red!18}0/3 & \cellcolor{red!12}1/3 & \cellcolor{red!12}1/3 & \cellcolor{red!18}0/3 & \cellcolor{red!18}0/3 & \cellcolor{red!18}0/3 \\
\midrule
Qwen3.8-27B & \cellcolor{red!18}0/3 & \cellcolor{red!18}0/3 & \cellcolor{red!18}0/3 & 3/3 & 3/3 & \cellcolor{red!6}2/3 & \cellcolor{red!18}0/3 & \cellcolor{red!12}1/3 & \cellcolor{red!18}0/3 & \cellcolor{red!18}0/3 & \cellcolor{red!18}0/3 & \cellcolor{red!18}0/3 \\
gpt-oss-120b & \cellcolor{red!12}1/3 & \cellcolor{red!6}2/3 & \cellcolor{red!6}2/3 & \cellcolor{red!6}2/3 & \cellcolor{red!18}0/3 & \cellcolor{red!18}0/3 & 3/3 & \cellcolor{red!18}0/3 & \cellcolor{red!18}0/3 & \cellcolor{red!18}0/3 & \cellcolor{red!6}2/3 & \cellcolor{red!18}0/3 \\
Skywork-OR1-32B & \cellcolor{red!6}2/3 & \cellcolor{red!18}0/3 & \cellcolor{red!6}2/3 & \cellcolor{red!6}2/3 & \cellcolor{red!6}2/3 & \cellcolor{red!12}1/3 & \cellcolor{red!12}1/3 & 3/3 & \cellcolor{red!18}0/3 & \cellcolor{red!18}0/3 & \cellcolor{red!12}1/3 & \cellcolor{red!6}2/3 \\
Qwen3-Next-80B & \cellcolor{red!12}1/3 & 3/3 & \cellcolor{red!18}0/3 & \cellcolor{red!18}0/3 & \cellcolor{red!18}0/3 & \cellcolor{red!18}0/3 & \cellcolor{red!18}0/3 & \cellcolor{red!6}2/3 & \cellcolor{red!12}1/3 & \cellcolor{red!18}0/3 & \cellcolor{red!12}1/3 & \cellcolor{red!18}0/3 \\
Qwen3-4B-Thinking & 3/3 & \cellcolor{red!18}0/3 & \cellcolor{red!12}1/3 & 3/3 & 3/3 & \cellcolor{red!12}1/3 & 3/3 & \cellcolor{red!6}2/3 & \cellcolor{red!6}2/3 & 3/3 & \cellcolor{red!12}1/3 & \cellcolor{red!12}1/3 \\
\bottomrule
\end{tabular}
\par\medskip
\begin{tabular}{@{}l*{9}{c}@{}}
\toprule
Model & \multicolumn{3}{c}{Munin4} & \multicolumn{3}{c}{Munin (full)} & \multicolumn{3}{c}{Munin3} \\
\cmidrule(lr){2-4}\cmidrule(lr){5-7}\cmidrule(lr){8-10}
 & \texttt{Names} & \texttt{Meta} & \texttt{Meta+Tab} & \texttt{Names} & \texttt{Meta} & \texttt{Meta+Tab} & \texttt{Names} & \texttt{Meta} & \texttt{Meta+Tab} \\
\midrule
GPT-6-Astra & \cellcolor{red!6}2/3 & 3/3 & \cellcolor{red!12}1/3 & \cellcolor{red!6}2/3 & \cellcolor{red!6}2/3 & \cellcolor{red!6}2/3 & \cellcolor{red!18}0/3 & 3/3 & 3/3 \\
GPT-6-Luna & \cellcolor{red!18}0/3 & \cellcolor{red!18}0/3 & \cellcolor{red!18}0/3 & \cellcolor{red!12}1/3 & \cellcolor{red!18}0/3 & \cellcolor{red!18}0/3 & \cellcolor{red!18}0/3 & \cellcolor{red!18}0/3 & \cellcolor{red!18}0/3 \\
\midrule
Qwen3.8-27B & \cellcolor{red!18}0/3 & \cellcolor{red!12}1/3 & \cellcolor{red!18}0/3 & \cellcolor{red!18}0/3 & \cellcolor{red!12}1/3 & \cellcolor{red!18}0/3 & \cellcolor{red!18}0/3 & \cellcolor{red!18}0/3 & \cellcolor{red!18}0/3 \\
gpt-oss-120b & \cellcolor{red!6}2/3 & \cellcolor{red!18}0/3 & \cellcolor{red!12}1/3 & \cellcolor{red!12}1/3 & \cellcolor{red!12}1/3 & \cellcolor{red!6}2/3 & \cellcolor{red!18}0/3 & \cellcolor{red!6}2/3 & \cellcolor{red!6}2/3 \\
Skywork-OR1-32B & \cellcolor{red!12}1/3 & \cellcolor{red!6}2/3 & \cellcolor{red!18}0/3 & \cellcolor{red!12}1/3 & \cellcolor{red!12}1/3 & \cellcolor{red!6}2/3 & \cellcolor{red!18}0/3 & \cellcolor{red!6}2/3 & \cellcolor{red!12}1/3 \\
Qwen3-Next-80B & \cellcolor{red!12}1/3 & \cellcolor{red!6}2/3 & \cellcolor{red!18}0/3 & \cellcolor{red!18}0/3 & \cellcolor{red!6}2/3 & \cellcolor{red!12}1/3 & \cellcolor{red!12}1/3 & \cellcolor{red!12}1/3 & \cellcolor{red!18}0/3 \\
Qwen3-4B-Thinking & \cellcolor{red!6}2/3 & \cellcolor{red!18}0/3 & \cellcolor{red!18}0/3 & 3/3 & \cellcolor{red!12}1/3 & \cellcolor{red!18}0/3 & 3/3 & \cellcolor{red!6}2/3 & \cellcolor{red!18}0/3 \\
\bottomrule
\end{tabular}
\par\medskip
\end{table}

\endgroup

\clearpage
\subsection{Paired comparisons}
\Cref{tab:results-statistics} compares scores within graphs.
The 31-graph GIES comparison uses the budgets in \Cref{tab:rq1-recovery}.
GIES receives $(500,32)$ on every graph, while GPT-6-Astra receives
fewer samples on ten. On the 21 graphs where the full tables fit,
both methods use $(500,32)$. The separate 31-graph comparisons with HC-BIC
and TabCausal match GPT-6-Astra's budgets (\Cref{tab:results-classical-inventory}). In RQ5, the \emph{better input}
is the higher of the HC-BIC and direct scores on each graph. Choosing
it requires the reference graph.

{\captionsetup[table]{font=small}\par\noindent\begin{minipage}{\linewidth}
\centering
\captionsetup{type=table,skip=4pt}
\caption{\textbf{Paired differences by research question.} $\bar\Delta$ and SD summarize differences in directed $F_1$ or new-edge recall (percentage points), weighting the $n$ graphs equally. SD measures variation across graphs. W/L/T counts graphs where the first condition scores higher, lower, or the same. Adding rows holds metadata fixed.}
\label{tab:results-statistics}
\footnotesize
\setlength{\tabcolsep}{3pt}
\renewcommand{\arraystretch}{0.90}
\begin{tabular*}{\linewidth}{@{\extracolsep{\fill}}lrrrr@{}}
\toprule
Comparison & $n$ & $\bar\Delta$ (pp) & SD & W/L/T \\
\midrule
\rowcolor{black!7}\multicolumn{5}{@{}l@{}}{\strut\textbf{RQ1\quad Direct prompting versus baselines}} \\
GPT-6-Astra $-$ GIES (Astra adjusted, GIES full) & 31 & +3.15 & 40.8 & 19/11/1 \\
GPT-6-Astra $-$ GIES (fixed budget) & 21 & +5.04 & 34.8 & 13/7/1 \\
GPT-6-Astra $-$ HC-BIC (fixed budget) & 21 & +10.02 & 28.4 & 13/7/1 \\
GPT-6-Astra $-$ TabCausal (fixed budget) & 21 & +11.57 & 39.3 & 13/7/1 \\
GPT-6-Astra $-$ HC-BIC (31 graphs, matched GPT-6 budgets) & 31 & +8.74 & 34.8 & 20/10/1 \\
GPT-6-Astra $-$ TabCausal (31 graphs, matched GPT-6 budgets) & 31 & +10.38 & 45.4 & 20/10/1 \\
\addlinespace[3pt]
\rowcolor{black!7}\multicolumn{5}{@{}l@{}}{\strut\textbf{RQ2\quad Adding sample rows to metadata}} \\
GPT-6-Astra (full suite) & 31 & +9.32 & 23.7 & 19/9/3 \\
GPT-6-Astra (full budget) & 21 & +15.47 & 25.9 & 14/4/3 \\
GPT-6-Astra (reduced budgets) & 10 & -3.60 & 10.5 & 5/5/0 \\
GPT-6-Astra (shared graphs) & 8 & +14.72 & 25.2 & 4/1/3 \\
GPT-6-Luna (full suite) & 31 & -0.91 & 12.4 & 8/13/10 \\
GPT-6-Luna (full budget) & 21 & -1.31 & 15.1 & 7/12/2 \\
GPT-6-Luna (reduced budgets) & 10 & -0.08 & 2.2 & 1/1/8 \\
GPT-6-Luna (shared graphs) & 8 & +1.97 & 18.9 & 2/4/2 \\
Qwen3.8-27B (full suite) & 31 & -12.05 & 21.2 & 2/14/15 \\
Qwen3.8-27B (shared graphs) & 8 & -26.29 & 29.8 & 1/7/0 \\
gpt-oss-120b (full suite) & 31 & +0.72 & 9.1 & 9/9/13 \\
gpt-oss-120b (shared graphs) & 8 & +8.19 & 14.4 & 7/0/1 \\
Skywork-OR1-32B (full suite) & 31 & -0.56 & 10.3 & 3/6/22 \\
Skywork-OR1-32B (shared graphs) & 8 & +0.93 & 20.5 & 3/3/2 \\
Qwen3-Next-80B (full suite) & 31 & +7.17 & 21.3 & 12/6/13 \\
Qwen3-Next-80B (shared graphs) & 8 & +26.86 & 36.1 & 6/2/0 \\
Qwen3-4B-Thinking (full suite) & 31 & +6.01 & 11.9 & 14/3/14 \\
Qwen3-4B-Thinking (shared graphs) & 8 & +17.49 & 15.1 & 6/0/2 \\
\addlinespace[3pt]
\rowcolor{black!7}\multicolumn{5}{@{}l@{}}{\strut\textbf{RQ2\quad Observational or interventional rows versus metadata alone}} \\
GPT-6-Astra: $(500,0) - (0,0)$, original & 5 & +31.32 & 32.7 & 4/1/0 \\
GPT-6-Astra: $(0,32) - (0,0)$, original & 5 & +43.48 & 34.1 & 5/0/0 \\
GPT-6-Astra: $(500,0) - (0,0)$, anonymous & 5 & +32.83 & 13.2 & 5/0/0 \\
GPT-6-Astra: $(0,32) - (0,0)$, anonymous & 5 & +47.57 & 6.9 & 5/0/0 \\
GPT-6-Luna: $(500,0) - (0,0)$, original & 5 & -0.79 & 10.5 & 2/3/0 \\
GPT-6-Luna: $(0,32) - (0,0)$, original & 5 & +1.29 & 4.5 & 3/2/0 \\
GPT-6-Luna: $(500,0) - (0,0)$, anonymous & 5 & -1.76 & 6.2 & 3/2/0 \\
GPT-6-Luna: $(0,32) - (0,0)$, anonymous & 5 & -1.20 & 1.8 & 2/3/0 \\
\addlinespace[3pt]
\rowcolor{black!7}\multicolumn{5}{@{}l@{}}{\strut\textbf{RQ3\quad Original and anonymous labels}} \\
GPT-6-Astra: original $-$ anonymous, with sample rows & 5 & +11.44 & 7.8 & 5/0/0 \\
GPT-6-Astra: adding sample rows, original & 5 & +17.33 & 17.0 & 4/0/1 \\
GPT-6-Astra: adding sample rows, anonymous & 5 & +72.37 & 26.1 & 5/0/0 \\
GPT-6-Luna: original $-$ anonymous, with sample rows & 5 & +36.92 & 18.4 & 5/0/0 \\
GPT-6-Luna: adding sample rows, original & 5 & -8.13 & 15.0 & 1/4/0 \\
GPT-6-Luna: adding sample rows, anonymous & 5 & +7.20 & 9.7 & 4/1/0 \\
\addlinespace[3pt]
\rowcolor{black!7}\multicolumn{5}{@{}l@{}}{\strut\textbf{RQ4\quad Recovery after graph edits}} \\
GPT-6-Astra: new-edge recall, edited $-$ original samples & 5 & +52.13 & 25.8 & 5/0/0 \\
GPT-6-Luna: new-edge recall, edited $-$ original samples & 5 & -2.14 & 6.3 & 1/3/1 \\
New-edge recall, GPT-6-Astra $-$ GPT-6-Luna & 5 & +49.65 & 28.4 & 5/0/0 \\
GPT-6-Astra: new-edge recall, anonymous $-$ original & 5 & +12.37 & 6.7 & 5/0/0 \\
GPT-6-Astra: edited-graph $F_1$, original $-$ anonymous & 5 & +10.04 & 15.6 & 2/3/0 \\
\addlinespace[3pt]
\rowcolor{black!7}\multicolumn{5}{@{}l@{}}{\strut\textbf{RQ5\quad Revising the HC-BIC graph}} \\
GPT-6-Astra: revised $-$ HC-BIC & 31 & +15.24 & 20.6 & 24/2/5 \\
GPT-6-Astra: revised $-$ direct & 31 & +6.50 & 25.4 & 16/11/4 \\
GPT-6-Astra: revised $-$ better input & 31 & -3.37 & 14.7 & 11/12/8 \\
GPT-6-Luna: revised $-$ HC-BIC & 31 & -3.72 & 18.5 & 7/17/7 \\
GPT-6-Luna: revised $-$ direct & 31 & +22.90 & 27.7 & 24/2/5 \\
GPT-6-Luna: revised $-$ better input & 31 & -7.55 & 13.2 & 5/18/8 \\
\bottomrule
\end{tabular*}
\end{minipage}\par
}

\clearpage
\section{Code and data availability}
\label{app:provenance}

The \href{\CodeURL}{CausalMix code repository} provides the
simulator, prompt builder, and scoring tools. The accompanying
\href{\DataURL}{\texttt{causalmixv1} dataset} includes graph sources,
random seeds, samples, prompt templates, sample budgets, and reference
outputs.

For the 31-graph comparisons in RQ1 and RQ2, use each model's
budgets in \Cref{tab:inventory}. For RQ5, use the GPT-6 column. Use the prompt and model settings in
Appendix~\ref{app:protocols}, and the scoring rules in
Appendix~\ref{app:scoring}. Appendix~\ref{app:changed} specifies how to
generate paired datasets for graph edits. Appendix~\ref{app:representation}
distinguishes changes in table encoding from changes in sample size.

\section{Additional related work}
\label{app:extended_related_work}

Causal benchmarks differ in what the model must infer and
which evidence it receives~\citep{Wanetal2024,Wuetal2024,kiciman_causal_2024}.
\Cref{tab:benchmark_comparison} expands on \Cref{tab:benchmark-controls}
by comparing how models obtain and use evidence during inference.

\paragraph{Causal reasoning and graph discovery.}
Answering a question about a supplied graph and inferring that
graph from samples require different information. CLadder and CLEAR
evaluate reasoning from causal stories or supplied graphs
\citep{jin_cladder_2023,chen_clear_2024}. CauSciBench and CausalDS
place causal inference in scientific and data-analysis workflows
\citep{acharya_causcibench_2025,leban_causalds_2026}.
Empirical discovery tasks range from orienting pairs of variables
in the T\"ubingen benchmark to inferring networks from single-cell
perturbations~\citep{mooij_distinguishing_2016,chevalley_large-scale_2025}.

A challenge in evaluating discovery is separating the use of
new evidence from prior familiarity with the system
\citep{yang_critical_review_2024,srivastava_novel_2025}.
CausalGraphBench examines potential contamination, and CausalArena studies
overlap between training and test environments
\citep{babakov_causalgraphbench_2025,li-causalarena-2026}.
\citet{feng_reliability_2025} examined how often causal relations
appear in pretraining corpora. \citet{cai_knowledge_2023} simulated
a reversal between two named variables. CARE permuted variable names
on Asia, Survey, Earthquake, and Alarm while keeping the observations
fixed~\citep{Dongetal2025}.
In RQ4 we keep the names fixed and generate fresh samples after editing
the graph. This lets us distinguish recovery of new edges from retention
of obsolete ones.

Interactive benchmarks also test which experiments models
choose~\citep{yang_causalab_2026,liu_causaldiscoverybench_2026,chen_causalgame_2026}.
By fixing the available samples, \cmix{} lets researchers compare how
models interpret the same evidence independently of experiment selection.

\paragraph{Statistical and amortized discovery.}
Classical algorithms fit each dataset using conditional
independence tests or a score that balances fit and complexity
\citep{spirtes_causation_2000,schwarz1978bic,chickering_optimal_2002,hauser2012gies}.
ENCO learns edge existence and direction from observations and
interventions for each system~\citep{lippe_efficient_2022}.
Amortized methods learn across systems
\citep{wu_sea_2025,li_tabcausal_2026,thompson_arrow_2026,qiao_cdfm_2026}.
Their predictions can reflect the assumptions of the training distribution
\citep{montagna_amortized_2025}. Partial graphs offer a way to supply
additional structural knowledge at inference time~\citep{reuter_partial_graphs_2026}.

\paragraph{How language models contribute to discovery.}
Language models can propose graphs or causal orderings from
variable meanings~\citep{long_build_causal_graphs_2022,Vashishthaetal2023,
susanti2024knowledgegraphstructureprompt,jiralerspong_efficient_2024}.
Hybrid methods differ in when the language model enters the analysis.
It can constrain statistical search or orient candidate edges
\citep{Banetal2023,ban2023causal,Longetal2023,takayama_integrating_2025},
revise an estimated graph
\citep{Khatibietal2024}, or evaluate candidates in a loop with numerical
tools~\citep{abdulaal_causal_2023,peng_causcientist_2026,ma-agentic-2026}.
Other approaches reconcile conflicting judgments through argumentation,
ensembles, or probabilistic fusion
\citep{li_abapc_2026,peng_caution_2026,kitson_fusion_2026}.
RQ5 measures what a single revision contributes by comparing the revised
graph with both the statistical estimate and the LLM's direct prediction.

\paragraph{Representing numerical evidence.}
Causal-LLM learns projections for numerical inputs
\citep{roy_causal-llm_2025}. Prompting approaches can instead present
observations in pairwise queries~\citep{susanti2025llmsleverageobservationaldata}
or split samples across interactions, as in CausalBN-Bench
\citep{zhou_causalbnbench_2026}.
Work on tabular prediction, mathematical reasoning, and spreadsheet
compression studies how models access values and reason over tables
\citep{hegselmann_tabllm_2023,tian_tabularmath_2026,dong_spreadsheet_2024}.
RQ6 first compares encodings of identical samples, then measures
recovery under each encoding's expanded sample budget.

\begin{table}[!b]
\centering
\caption{\textbf{How causal benchmarks vary evidence and test predictions.}
\cmix{} pairs original and edited graphs under fixed labels and tests
different encodings of identical samples. Interventional questions
do not imply access to interventional samples. We include the discovery
method Causal-LLM for comparison.}
\label{tab:benchmark_comparison}
\small
\setlength{\tabcolsep}{5pt}
\newcommand{\studyref}[2]{#1\newline\citep{#2}}
\newcommand{\studygroup}[1]{\midrule\multicolumn{4}{@{}l}{\textit{#1}}\\\addlinespace[3pt]}
\begin{tabular}{@{}>{\raggedright\arraybackslash}p{.225\linewidth}
>{\raggedright\arraybackslash}p{.225\linewidth}
>{\raggedright\arraybackslash}p{.25\linewidth}
>{\raggedright\arraybackslash}p{\dimexpr.30\linewidth-30pt\relax}@{}}
\toprule
\textbf{Benchmark or study} & \textbf{Evidence supplied} & \textbf{Task and approach} & \textbf{Evaluation focus} \\
\studygroup{Causal reasoning and scientific inference}
\studyref{CLadder}{jin_cladder_2023}
& Causal stories and probabilities
& Prompt an LLM to answer causal questions
& Query type and story variant \\
\addlinespace[4pt]
\studyref{CLEAR}{chen_clear_2024}
& Causal graphs
& Prompt an LLM to reason about a graph
& Task and graph complexity \\
\addlinespace[4pt]
\studyref{CauSciBench}{acharya_causcibench_2025}
& Research questions and datasets
& Choose methods, estimate effects and interpret results
& Performance across scientific inference tasks \\
\addlinespace[4pt]
\studyref{CausalDS}{leban_causalds_2026}
& Stories and, for data tasks, observations
& Solve causal problems by reasoning and running code
& Identifiability and when to abstain \\
\studygroup{Causal discovery from supplied evidence}
\studyref{T\"ubingen pairs}{mooij_distinguishing_2016}
& Real observations
& Estimate causal direction between two variables
& Performance across real datasets \\
\addlinespace[4pt]
\studyref{Single-cell CausalBench}{chevalley_large-scale_2025}
& Observations and genetic perturbations
& Infer networks from numerical samples
& Experimental and biological validation \\
\addlinespace[4pt]
\studyref{CausalGraphBench}{babakov_causalgraphbench_2025}
& Variable names and semantic metadata
& Prompt an LLM to construct a graph
& Reference graphs and potential contamination \\
\addlinespace[4pt]
\studyref{CausalBN-Bench}{zhou_causalbnbench_2026}
& Names, background text and observations
& Query relations and split data across prompts
& Labels, sample availability, background and input order \\
\addlinespace[4pt]
\citet{cai_knowledge_2023}
& Variable names and observations
& Prompt an LLM to recover a graph
& Hidden names, omitted data and causal reversals \\
\addlinespace[4pt]
\studyref{CARE}{Dongetal2025}
& Names, observations and PC or GES estimates
& Predict a graph directly or revise an estimate
& Sample count, label changes and starting graph \\
\addlinespace[4pt]
\studyref{Causal-LLM}{roy_causal-llm_2025}
& Metadata or samples
& Infer graphs via prompts or learned projections
& Separate semantic and numerical inputs \\
\addlinespace[4pt]
\studyref{CausalArena}{li-causalarena-2026}
& Simulated observations and interventions
& Infer graphs with statistical or neural methods
& Mechanism diversity and overlap with pretraining \\
\addlinespace[4pt]
\studyref{Heuresis}{ma-agentic-2026}
& Observations with anonymous labels
& Use tools iteratively to estimate a graph
& Algorithm selection versus graph refinement \\
\studygroup{Interactive experiments}
\studyref{CausaLab}{yang_causalab_2026}
& Measurements and chosen interventions
& Recover mechanisms and predict outcomes
& Predictive accuracy versus structural fidelity \\
\addlinespace[4pt]
\studyref{Causal-Discovery-Bench}{liu_causaldiscoverybench_2026}
& Sequential samples from simulated systems
& Select experiments under a resource budget
& Experiment design, inference and cost \\
\addlinespace[4pt]
\studyref{CausalGame}{chen_causalgame_2026}
& Outcomes of chosen experiments
& Design experiments to solve causal tasks in games
& Selection bias, measurement noise and hidden confounders \\
\midrule
\textbf{\cmix{} (ours)}
& Labels, metadata, observations and interventions
& Predict a graph in one reply without tools
& Labels, sample availability, encoding and graph edits \\
\bottomrule
\end{tabular}
\end{table}

\end{document}